\documentclass[letterpaper]{article} 
\usepackage{aaai2027}  
\usepackage[hyphens]{url}  
\usepackage{graphicx} 
\usepackage{natbib}  
\usepackage{caption} 
\usepackage{booktabs}
\usepackage{multirow}
\usepackage{colortbl}
\usepackage{amsmath}
\usepackage{amssymb}
\usepackage{array}

\usepackage{listings}
\usepackage[most]{tcolorbox}

\definecolor{promptframe}{RGB}{70,90,140}
\definecolor{promptback}{RGB}{246,248,252}
\lstdefinestyle{promptstyle}{%
  basicstyle=\footnotesize\ttfamily,
  breaklines=true,
  breakatwhitespace=false,
  columns=fullflexible,
  keepspaces=true,
  showstringspaces=false,
  numbers=none,
  frame=none,
  aboveskip=2pt,
  belowskip=2pt,
  upquote=false}
\newtcolorbox{promptbox}[1]{%
  breakable,
  enhanced,
  colback=promptback,
  colframe=promptframe,
  boxrule=0.6pt,
  arc=2pt,
  left=4pt,
  right=4pt,
  top=3pt,
  bottom=3pt,
  fonttitle=\bfseries\small,
  title={#1}}

\DeclareMathOperator{\Exec}{Exec}

\newcommand{\papertitle}{Skill-Routed Agentic Delegation for Tool-Integrated Visual Reasoning}
\providecommand{\thetitle}{\papertitle}
\title{\papertitle}
\author{Yuji Wang$^{1,2}$\textsuperscript{*}, Jilin Yu$^{1}$\textsuperscript{*}, Xiaoyu Wang$^{2}$\textsuperscript{*}, Tianrui Zhu$^{1}$, Jiajun Dong$^{1}$, Teng Hu$^{2}$, \\ Yi Liu$^{2}$, Dianhai Yu$^{2}$, Yansong Tang$^{1}$\textsuperscript{†}}
\affiliations{$^{1}$Shenzhen International Graduate School, Tsinghua University \quad $^{2}$ERNIE Team, Baidu\\ \quad \\
Project Page: https://github.com/VoyageWang/SAGE
}

\begin{document}

\maketitle

\begin{abstract}
Existing Tool-Integrated Visual Reasoning (TIVR) systems predominantly adopt a single-agent ReAct paradigm, where reasoning history, intermediate visual observations, and tool execution traces accumulate within a shared context window. As user queries become more complicated, this increasingly cluttered context degrades planning efficiency and limits scalability on complicated visual reasoning tasks. We present \textbf{SAGE}, a unified agentic harness for scalable TIVR through \emph{skill-routed agentic delegation}. SAGE dynamically decomposes complex tasks into localized subtasks and delegates them to transient subagents operating in isolated contexts. Beyond routing task instructions, the orchestrator additionally dispatches reusable procedural skills that encapsulate effective tool-use strategies, enabling subagents to perform efficient visual reasoning without repeatedly reconstructing execution procedures. To support this architecture, we develop an automatic orchestration data engine for training the orchestrator and a trajectory-driven pipeline for constructing reusable visual skills. Extensive experiments across ten challenging visual reasoning benchmark settings demonstrate that SAGE achieves leading or competitive performance, while its context-isolated architecture provides better separation of global planning and local execution contexts. Our results show that skill-routed delegation provides an effective and scalable paradigm for complex tool-integrated visual reasoning.  

\end{abstract}

\section{Introduction}

Vision-language models (VLMs) have achieved remarkable progress in multimodal understanding through increasing the length of chain-of-thought (CoT) \cite{deepseekr1,embedrl,vgrefiner,vlmr1,ni2026opera,li2026taihri,zhu2026cot}. However, CoT reasons entirely in the language modality, limiting many challenging visual reasoning tasks that require actively manipulating the image. To address this challenge, Tool-Integrated Visual Reasoning (TIVR) enables VLMs to interleave reasoning with executable visual operations, allowing images to be transformed as part of the reasoning process \cite{codedance, codevision,deepeyes,minio3,thyme}. By reasoning over dynamically manipulated visual evidence rather than static observations, TIVR substantially expands the capability of VLMs and has emerged as a promising paradigm for long-horizon visual reasoning \cite{hypereyes,visiondeepresearch}.

\begin{figure}[t]
    \centering
    \includegraphics[width=\columnwidth]{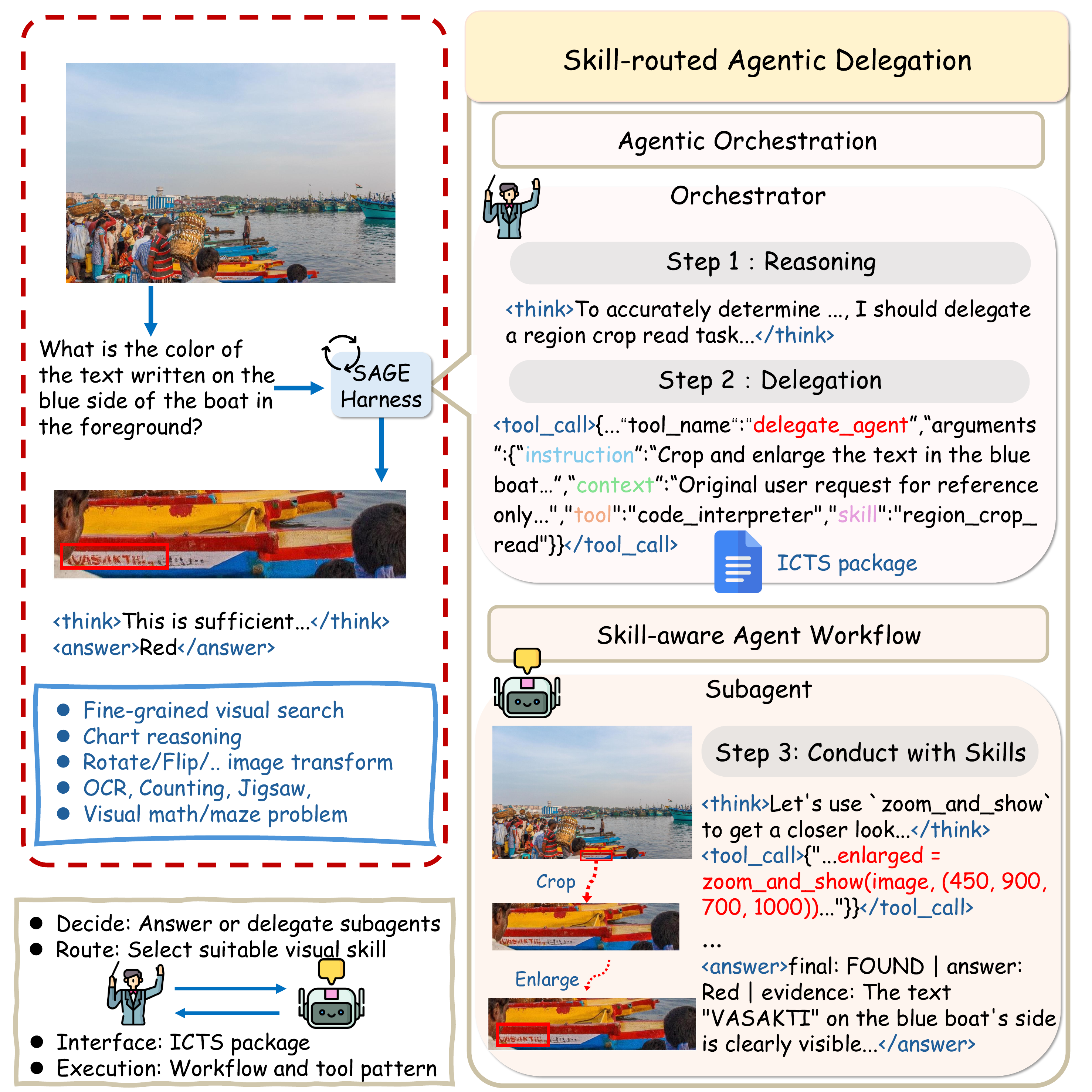}
    \caption{Overview of SAGE. \textbf{Agentic Orchestration} decides whether
    to answer directly or delegate and packages each subtask as
    Instruction--Context--Tool--Skill (ICTS): a focused instruction, minimal
    context, execution tool, and routed visual skill. In an isolated context,
    the subagent follows a \textbf{Skill-aware Agent Workflow} and returns
    compact evidence for final synthesis.}
    \label{teaser}
\end{figure}

\begin{figure*}[t]
		\centering
		\includegraphics[width=0.95\textwidth]{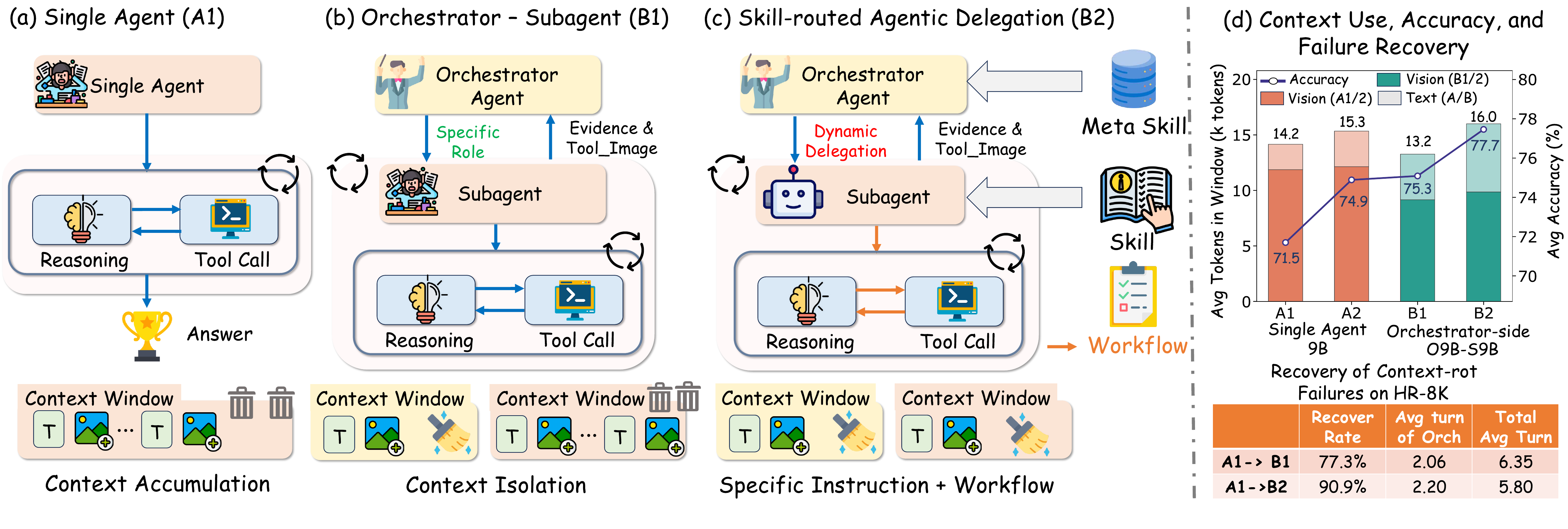}
		\caption{(a) Single-agent architecture with accumulated context (A1/A2: without/with skill). (b) Basic orchestrator-subagent design with context isolation and specific subagent role definition (B1). (c) Proposed skill-routed delegation architecture empowered by reusable skills and workflows (B2). (d) Our SAGE architecture reduces redundant vision tokens by delegating tasks to specialized subagents, while slightly increasing text tokens for cross-agent communication, resulting in consistent accuracy gains. Among A1 failures that exhaust the eight-turn budget and exhibit repeated localization or self-revision, context-isolated B1 recovers 77.3\%, while B2 with routed visual skills recovers 90.9\% on the same questions. These rates are conditional on A1-selected failures and do not represent overall accuracy gains.}
		\label{fig:architecture_comparison}
\end{figure*}

As shown in Figure \ref{fig:architecture_comparison} (a), existing TIVR systems predominantly follow a single-agent, ReAct-style paradigm \cite{yao2022react}, where an agent alternates between reasoning and tool execution \cite{su2025thinking}. Complex visual search and reasoning tasks often require long interaction trajectories that involve exploration, verification, and repeated tool invocations \cite{minio3, zwz}. Structured workflows or skills can reduce trial-and-error and improve tool selection \cite{xskill,mmskills}, but do not fundamentally address scalability, as skills, execution traces, visual observations, and reasoning histories still share the same context window. Consequently, obsolete information accumulates and degrades subsequent reasoning despite more efficient execution. We argue that main-agent context management, rather than tool invocation itself, is a key bottleneck in scaling TIVR to complex, long-horizon visual tasks.

This observation raises a natural question: \emph{how can we scale tool-integrated visual reasoning without allowing execution history to overwhelm the reasoning context?} One solution is to decouple high-level planning from low-level execution across agents with separate contexts \cite{orchestrao1,maestro,skillorchestra}. As shown in Figure \ref{fig:architecture_comparison}(b), an orchestrator retains only information needed for global planning, while delegated subagents solve localized subtasks in transient contexts, preventing the accumulation of every reasoning step, tool invocation, and visual observation. However, context decoupling alone is insufficient. Existing frameworks primarily delegate through natural-language instructions \cite{searchswarm,aorchestra}, requiring subagents to rediscover execution procedures. As visual reasoning becomes more tool-intensive, effective delegation must specify not only \emph{what} to solve but also \emph{how}. We therefore introduce \emph{skill-routed agentic delegation}, where the orchestrator routes reusable visual skills alongside task-specific instructions to subagents. Each skill encapsulates executable procedural knowledge for a class of visual operations, enabling efficient tool-integrated reasoning without repeatedly reconstructing execution strategies.

In this paper, we present \textbf{SAGE (Skill-routed AGentic dElegation)} shown in Figure \ref{fig:architecture_comparison} (c), a unified agentic harness for scalable TIVR. Rather than relying on predefined agent roles and fixed execution workflows \cite{drmas, longvideoagent}, SAGE dynamically determines whether task decomposition is necessary and constructs task-specific subagents on demand. For each subtask, the orchestrator routes the appropriate instruction, context, tool, and skill, enabling subagents to perform focused TIVR within isolated execution contexts while preserving a compact reasoning context for the orchestrator. To support this framework, we improve both roles through dedicated data construction. We develop an automatic data engine for fine-tuning the orchestrator, improving the planning and routing capabilities, and a trajectory-driven skill creation pipeline that distills reusable procedural skills for subagents. Extensive experiments across ten benchmark settings show that SAGE achieves leading or competitive performance, while maintaining the context of the main agent, as shown in Figure \ref{fig:architecture_comparison} (d).

Our contributions are threefold. (1) We propose SAGE, combining \emph{Agentic Orchestration} for planning and delegation with a \emph{Skill-aware Agent Workflow} for reusable, skill-guided visual reasoning. (2) We develop automatic orchestration-data and trajectory-driven skill-creation pipelines for training lightweight orchestrators and specialized subagents. (3) SAGE is leading or competitive across ten settings; stronger subagents improve consistently, while targeted SFT benefits lightweight orchestrators more than parameter scaling.

\begin{figure*}[t]
	\centering
	\includegraphics[width=0.93\textwidth]{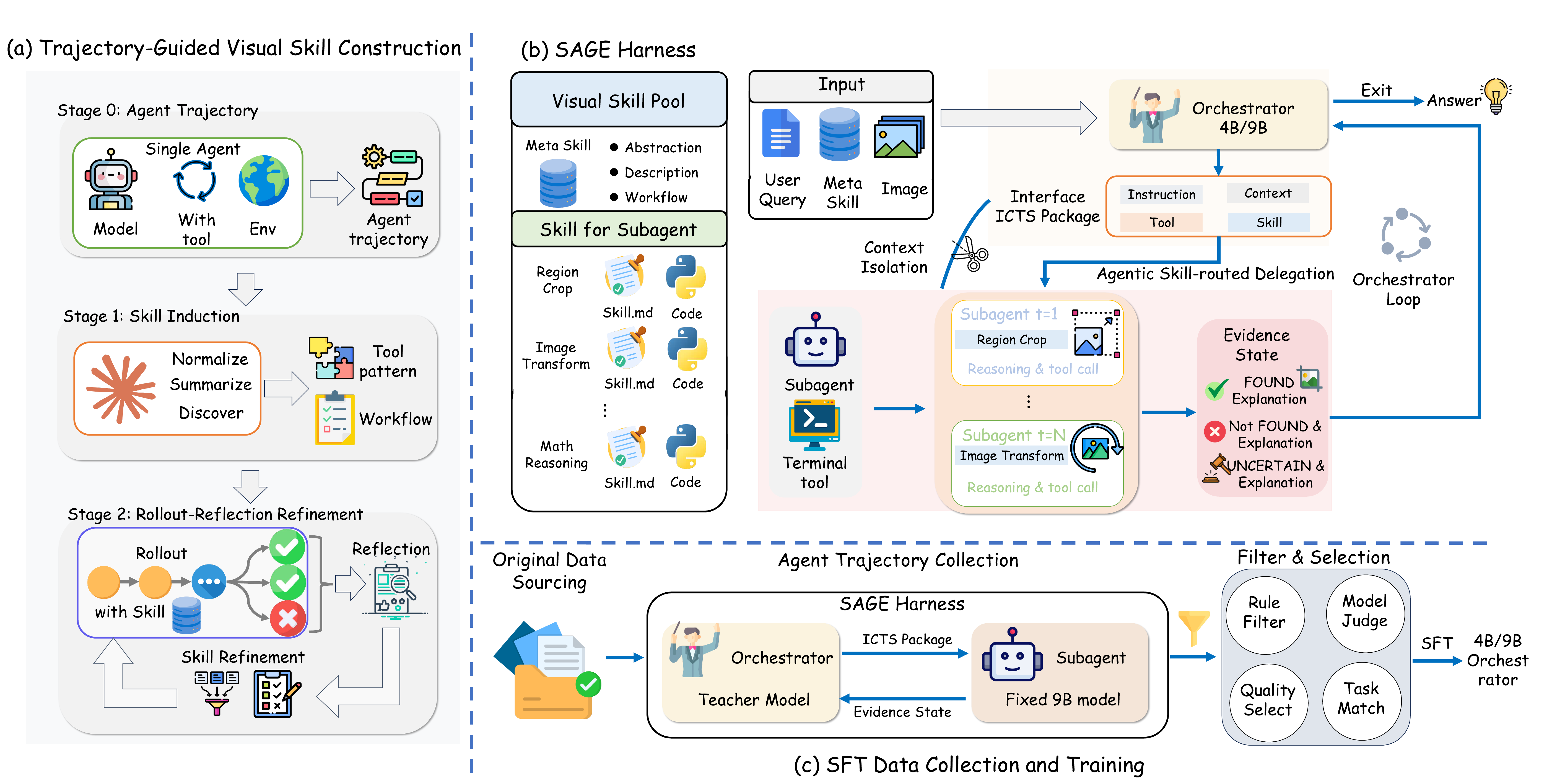}
	\caption{(a) The three-stage automatic skill creation pipeline that induces
	and refines reusable visual tool skills from raw agent interaction
	trajectories. (b) SAGE Harness, an orchestrator-subagent delegation system
	equipped with a visual skill pool for routed multi-step visual reasoning and
	tool execution. (c) The full data collection and supervised fine-tuning
	(SFT) pipeline that gathers multi-agent trajectories, filters high-quality
	samples from teacher orchestrator model (e.g., Qwen3.5-397B).}
	\label{fig:sage-pipeline}
\end{figure*}

\begin{table*}[t]
\centering
{\small
\setlength{\tabcolsep}{1mm}
\begin{tabular*}{\textwidth}{@{\extracolsep{\fill}}l c c c c c c c c@{}}
\hline
\multirow{2}{*}{\textbf{Model}} &
\multirow{2}{*}{\textbf{Size}} &
\multirow{2}{*}{\textbf{V* Bench}} &
\multicolumn{2}{c}{\textbf{HR-Bench}} &
\multirow{2}{*}{\textbf{ZoomBench}} &
\multicolumn{3}{c}{\textbf{VisualProbe}} \\
& & & \textbf{4K} & \textbf{8K} & &
\textbf{Easy} & \textbf{Medium} & \textbf{Hard} \\
\hline
\multicolumn{9}{c}{\emph{Closed-Source Models}} \\
\hline
GPT-4o~\citep{openai2024gpt4o} & -- & 65.2 & 62.0 & 58.3 & -- & 47.5 & 15.4 & 11.2 \\
GPT-5.2~\citep{openai2025gpt52} & -- & 79.1 & 81.1 & 78.4 & 50.9 & -- & -- & -- \\
Gemini 3 Flash~\citep{google2025gemini3flash} & -- & 86.4 & 87.9 & 85.0 & 59.3 & 67.4 & 50.8 & 47.2 \\
Gemini 3.1 Pro~\citep{google2026gemini31pro} & -- & 88.0 & \underline{89.6} & \underline{86.9} & 61.2 & -- & -- & -- \\
Gemini 3.5 Flash~\citep{google2026gemini35flash} & -- & 89.0 & 89.1 & 86.6 & 61.4 & -- & -- & -- \\
\hline
\multicolumn{9}{c}{\emph{Open-Source Models}} \\
\hline
Qwen3.5-9B~\citep{qwen35} & 9B & 87.4 & 84.8 & 81.5 & 50.2 & 57.4 & 44.4 & 36.8 \\
Qwen3-VL-235B-A22B~\citep{bai2025qwen3vl} & 235B/A22B & 88.0 & 84.5 & 81.6 & 49.1 & -- & -- & -- \\
Kimi K2.5~\citep{kimi25} & 1T/A32B & 85.9 & 81.9 & 75.4 & 56.3 & -- & -- & -- \\
\hline
\multicolumn{9}{c}{\emph{Parametric, Distillation, and Test-Time Methods}} \\
\hline
ZwZ-8B~\citep{zwz} & 8B & 91.1 & 84.4 & 82.0 & 58.1 & -- & -- & -- \\
Vision-OPD-9B~\citep{yuan2026visionopd} & 9B & 94.8 & 88.1 & 85.5 & 65.8 & -- & -- & -- \\
TTSP-8B~\citep{jiang2026ttsp} & 8B & 94.8 & 88.3 & 86.4 & -- & 67.4 & 41.4 & 47.2 \\
\hline
\multicolumn{9}{c}{\emph{Agentic and Tool-Use Visual Reasoning}} \\
\hline
DeepEyes~\citep{deepeyes} & 7B & 83.3 & 73.2 & 69.5 & 46.5 & 60.1 & 29.8 & 35.1 \\
Thyme~\citep{thyme} & 7B & 82.2 & 77.0 & 72.0 & 45.1 & 62.4 & 43.3 & 46.2 \\
Mini-o3~\citep{minio3} & 7B & 88.2 & 77.5 & 73.3 & -- & 67.0 & 50.4 & 48.0 \\
PixelEyes~\citep{gong2026pixeleyes} & 8B & 94.2 & 85.0 & 83.2 & -- & 71.6 & 55.2 & \underline{59.4} \\
CodeDance~\citep{codedance} & 7B & 84.8 & 75.2 & 72.3 & -- & -- & -- & -- \\
CodeVision-8B~\citep{codevision} & 8B & 82.4 & 77.1 & 73.4 & -- & -- & -- & -- \\
MAESTRO~\citep{maestro} & O4B+5E & 88.0 & 79.6 & 74.4 & -- & -- & -- & -- \\
\hline
\multicolumn{9}{c}{\emph{Our Models (AVG@8)}} \\
\hline
\textbf{SAGE-4B} & O4B-S9B & 94.0 & 86.6 & 85.1 & 67.3 & 70.5 & 57.3 & 50.6 \\
\textbf{SAGE-4B} & O4B-S27B & \textbf{96.0} & 89.2 & \textbf{88.2} & \underline{69.3} & \textbf{77.4} & \underline{62.0} & 56.3 \\
\textbf{SAGE-9B} & O9B-S9B & 93.7 & 88.3 & 85.0 & 66.8 & 71.5 & 58.0 & 48.5 \\
\textbf{SAGE-9B} & O9B-S27B & \underline{95.6} & \textbf{89.9} & \textbf{88.2} & \textbf{69.8} & \underline{77.2} & \textbf{63.9} & \textbf{60.1} \\
\hline
\end{tabular*}}
\caption{Results on fine-grained perception benchmarks. O$x$B-S$y$B denotes
an $x$B orchestrator paired with a $y$B subagent. MAESTRO uses a 4B
orchestrator and five frozen 4B--9B experts, one invoked per reasoning step.}
\label{tab:main_fine_grained}
\end{table*}
\begin{table*}[t]
\centering
{\small
\setlength{\tabcolsep}{1mm}
\begin{tabular*}{0.92\textwidth}{@{\extracolsep{\fill}}l c c c c@{}}
\hline
\textbf{Model} & \textbf{Size} & \textbf{MVToolBench} & \textbf{ChartQAPro} & \textbf{TIR-Bench} \\
\hline
\multicolumn{5}{c}{\emph{Closed-Source Models}} \\
\hline
GPT-4o~\citep{openai2024gpt4o} & -- & 8.5 & 41.7 & 17.3 \\
Gemini 2.5 Pro~\citep{comanici2025gemini25} & -- & 32.6 & \textbf{66.8} & 28.9 \\
o4-mini-TU~\citep{tirbench} & -- & -- & -- & 37.5 \\
\hline
\multicolumn{5}{c}{\emph{Open-Source Models}} \\
\hline
Qwen3.5-9B~\citep{qwen35} & 9B & 32.2 & 51.2 & 18.8 \\
\hline
\multicolumn{5}{c}{\emph{Agentic Memory, Tooling, and Code-as-Tool Methods}} \\
\hline
XSkill + Gemini 2.5 Pro~\citep{xskill} & -- & -- & -- & 33.1 \\
PyVision~\citep{pyvision} & -- & -- & -- & 31.8 \\
DeepEyes~\citep{deepeyes} & 7B & -- & -- & 17.3 \\
CodeVision-8B~\citep{codevision} & 8B & \textbf{62.7} & 50.3 & -- \\
\hline
\multicolumn{5}{c}{\emph{Our Models (AVG@8)}} \\
\hline
\textbf{SAGE-4B} & O4B-S9B & 52.9 & 59.8 & 33.9 \\
\textbf{SAGE-4B} & O4B-S27B & 57.3 & 62.2 & \underline{39.5} \\
\textbf{SAGE-9B} & O9B-S9B & 53.5 & 60.7 & 35.3 \\
\textbf{SAGE-9B} & O9B-S27B & \underline{58.3} & \underline{63.3} & \textbf{39.9} \\
\hline
\end{tabular*}}
\caption{Results on tool-integrated visual reasoning benchmarks. o4-mini-TU
denotes OpenAI o4-mini~\citep{openai2025o3o4mini} in the TIR-Bench Code
Interpreter tool-use setting.}
\label{tab:main_tool_mixed}
\end{table*}

\section{Related Work}

\textbf{Tool-Integrated Visual Reasoning.}
Recent vision-language models have progressed from language-only reasoning toward Tool-Integrated Visual Reasoning (TIVR), where models interleave reasoning with executable visual operations during inference. Early systems such as PyVision \cite{pyvision} and Visual Sketchpad \cite{visualsketchpad} demonstrate that visual manipulations, including cropping, zooming, and measurement, substantially improve fine-grained perception. Subsequent approaches, including DeepEyes \cite{deepeyes}, DeepEyes-V2 \cite{deepeyesv2}, Thyme \cite{thyme}, Mini-o3 \cite{minio3}, and Refocus \cite{refocus}, further extend this paradigm through agentic reasoning and iterative tool interaction. Despite these advances, most existing TIVR methods rely on a single-agent ReAct-style framework, limiting scalability for complex multi-step reasoning.

\noindent \textbf{Skill Learning.}
Recent agent systems improve generalization by accumulating reusable skills or experiences from previous interactions. Methods such as SkillRL \cite{skillrl} and Skill0 \cite{skill0}  distill successful trajectories into reusable procedural knowledge, while Trace2skill \cite{trace2skill} and XSkill \cite{xskill} represent reusable visual skills as executable procedures. Additionally, SkillOrchestra \cite{skillorchestra} instead models skills as an intermediate abstraction for routing, enabling an orchestrator to match task requirements with suitable execution agents. Our work proposes an automatic skill creation pipeline through progressive summarization and refinement and uses them for subagents.

\noindent \textbf{Agent Orchestration.}
Agent orchestration tackles complex reasoning by coordinating specialized agents through a central orchestrator. Existing methods follow two main paradigms. The first \emph{routes} requests to models or skills without explicit task decomposition. For example, SkillOrchestra~\cite{skillorchestra} routes requests based on learned skill competence, while MAESTRO~\cite{maestro} selects model--skill combinations under performance--cost trade-offs. The second decomposes complex objectives into bounded subtasks executed by context-isolated sub-agents. Methods such as AORCHESTRA~\cite{aorchestra}, SearchSwarm \cite{searchswarm}, and Orchestra-o1~\cite{orchestrao1} dynamically spawn specialized agents and coordinate them through task decomposition. Unlike these paradigms, which route only \emph{who} should solve a problem or delegate only \emph{what} to solve, our method jointly delegates \emph{what} to solve and the \emph{visual skill} for solving it. Each subtask is paired with a task-specific visual skill encapsulating reusable tool-use procedures, enabling more effective localized visual reasoning. This joint task-and-skill delegation provides a scalable and reliable framework for TIVR.

\section{Method}
SAGE instantiates tool-integrated visual reasoning as an orchestrator--subagent system in which a single lightweight vision-language model, the \emph{orchestrator}, retains the global context, while transient \emph{subagents} carry out the tool-intensive execution. The remainder of this section describes the SAGE harness, trajectory-guided construction of the visual skill pool, and the SFT data pipeline used to train the orchestrator.

\subsection{SAGE Harness Design}
\label{sec:method-loop}

\noindent \textbf{Formulation.}
For a query $q$ over an input image, SAGE alternates between an orchestrator and subagents; only the latter interact with the code-execution environment. At turn $k$, the orchestrator maintains the compact \emph{global} state
\begin{equation}
{H}^{o}_k =
\bigl(
q,\;
\{(r^{o}_j,a^{o}_j,o^{o}_j)\}_{j<k},\;
\mathcal{R}
\bigr),
\label{eq:orch-state}
\end{equation}
where $(r^{o}_j,a^{o}_j,o^{o}_j)$ records its reasoning, action, and observation. Each delegated observation is $o^{o}_j=(\hat{a}_j,e_j)$, comprising a concise textual answer with an evidence summary and at most one retained evidence image. The image registry $\mathcal{R}$ assigns persistent identifiers to retained images, allowing later subtasks to reuse visual evidence without storing full execution histories.

A delegated subtask instead maintains the transient \emph{local} state
\begin{equation}
H^{\text{s}}_t
=
\bigl(
\mathcal{P},
\;
\{(r^{s}_i,a^{s}_i,o^{s}_i)\}_{i<t}
\bigr),
\quad
\mathcal{P}=(I,C,T,S),
\label{eq:icts}
\end{equation}
Here $\mathcal{P}=(I,C,T,S)$ is the ICTS package, with $I$, $C$, $T$, and $S$ denoting the delegated instruction, minimal forwarded context, execution tool, and routed skill, respectively. Complete subtask trajectories remain local, while the orchestrator retains only compact task-relevant information.

\noindent \textbf{Orchestrator loop.}
As shown in Figure~\ref{fig:sage-pipeline}(b), at each interaction step $k$, the orchestrator policy $\pi_{\text{o}}$ generates a reasoning step $r^{o}_k$ followed by exactly one action $a^{o}_k$ conditioned on its current state,
\begin{equation}
(r^{o}_k,\, a^{o}_k) \sim
\pi_{\text{o}}(\cdot \mid H^{o}_k,\, \mathcal{M}),
a^{o}_k \in
\{\mathcal{A}(y)\}
\cup
\{\mathcal{D}(\mathcal{P})\},
\label{eq:orch-policy}
\end{equation}
where $\mathcal{A}(y)$ commits answer $y$, $\mathcal{D}(\mathcal{P})$ delegates a subtask, and $\mathcal{M}$ is a compact routing guide containing the delegation contract, routing table, and evidence-review rules derived from the skill library.

When $a^{o}_k=\mathcal{D}(\mathcal{P})$, the subagent executes the subtask and returns the compact report $\mathcal{O}$ defined below. The orchestrator uses this report to accept the result, refine the subtask, or redelegate, while only $(\hat{a}_k,e_k)$ enters $H^{o}_{k+1}$. If the interaction budget is exhausted before $\mathcal{A}(y)$ is committed, the orchestrator predicts from the accumulated evidence.

\noindent \textbf{Subagent execution.}
Instantiated from $\mathcal{P}$, the subagent reasons in an isolated local context without access to the orchestrator's global history. It runs a bounded ReAct loop \cite{yao2022react} using the code interpreter $T$.

At substep $t$, the subagent $\pi_{\text{s}}$ alternates between reasoning and executable image manipulation,
\begin{equation}
(r^{s}_t,\, a^{s}_t)
\sim \pi_{\text{s}}(\cdot \mid H^{\text{s}}_t,\, S),
o^{s}_t
= \Exec_{T}(a^{s}_t),
\label{eq:subagent-execution}
\end{equation}
where $\Exec_T$ executes the image-manipulation code $a^{s}_t$ with tool $T$ and returns observation $o^{s}_t$. Each tuple is appended to the local history to form $H^{\text{s}}_{t+1}$, which remains confined to the subagent.

Upon termination, the subagent returns a compact report, $\mathcal{O}
=
(\texttt{status},\;
\hat{a},\,\;
e)$, where $\hat{a}$ is a concise textual answer with an evidence summary and $e$ is an optional evidence image. The status is \textsc{Found} when the target is located, \textsc{Not\_Found} when the prescribed exploration does not locate it, and \textsc{Uncertain} when the available evidence is insufficient.

\subsection{Trajectory-Guided Visual Skill Construction}
\label{sec:skill-creation}

\noindent \textbf{Skill representation.}
A visual skill $S_i$ is a versioned reusable procedure with routing and interface metadata, a workflow specification, and optional validated visual-processing components. The runtime stores the skill library $\mathcal{K}=\{S_i\}_{i=1}^{N}$ and a compact routing guide $\mathcal{M}$.

\noindent \textbf{Trajectory collection.}
Using tool-augmented Qwen3.5-397B-A17B~\citep{qwen35}, we collect complete trajectories $\tau=\{(r_t,a_t,o_t)\}_{t=1}^{T}$ from diverse visual reasoning tasks; their successful tool-use patterns and recurring failures provide evidence for skill construction.

\noindent \textbf{Skill induction.}
In Stage~1, an advanced proprietary model abstracts recurring workflows into schema-compliant \texttt{SKILL.md} specifications and consolidates recurring tool operations into executable components that satisfy predefined interfaces and validation criteria. These artifacts initialize $\mathcal{K}^{(1)}$, and their routing summaries form $\mathcal{M}^{(1)}$. The complete induction and refinement prompts are provided in Appendix~B.

\noindent \textbf{Rollout-reflection refinement.}
Stage~2 adapts the library to the smaller rollout model. At each update, frozen Qwen3.5-9B~\citep{qwen35} generates four rollouts for each of eight training items (32 trajectories), and Qwen3.5-397B-A17B uses the resulting success--failure diagnostics to revise the relevant skills and routing guide, with at most one new skill proposed per update. Candidates must pass artifact validation and full development-set evaluation: revisions cannot reduce performance, and new skills must meet an additional improvement margin. After $R=2$ updates, the accepted library contains ten skills and thirteen validated visual-processing components.

\subsection{SFT Data Collection and Training}
\label{sec:data-train}

To train the orchestrator, we construct a high-quality supervised fine-tuning (SFT) dataset from complete multi-agent execution trajectories collected using the proposed SAGE harness, shown in Figure~\ref{fig:sage-pipeline}(c). Starting from diverse vision-language tasks, the harness records the full interaction process between the orchestrator and subagents, including reasoning traces, delegation decisions, ICTS packages, execution observations, and evidence returned by delegated subtasks. Since raw trajectories inevitably contain noisy or suboptimal behaviors, we employ a multi-stage filtering pipeline to retain only high-quality demonstrations. First, a set of rule-based filters removes trajectories with incorrect final predictions, malformed interaction protocols, inconsistent routing decisions, invalid skill specifications, or excessive deliberation. The remaining trajectories are further evaluated by a multimodal trajectory-quality judge (e.g. Gemini), which scores each trajectory according to reasoning quality, delegation quality, skill selection, evidence synthesis, and execution efficiency. Only trajectories that satisfy both the rule-based constraints and the model-based quality thresholds are retained for SFT. 
\section{Experiments}
\label{sec:experiments}

\providecommand{\sagegain}[1]{{\hspace{0.15em}\ensuremath{\uparrow}#1}}
\providecommand{\sagereduction}[1]{{\hspace{0.15em}\ensuremath{\downarrow}#1}}
\noindent \textbf{Benchmarks.}
We evaluate SAGE on ten benchmarks covering complementary forms of
tool-integrated visual reasoning: fine-grained perception and high-resolution
visual search (V* Bench~\citep{wu2023vstar}, HR-Bench 4K and
8K~\citep{wang2024divide}, ZoomBench~\citep{zwz}, and VisualProbe Easy,
Medium, and Hard~\citep{minio3}), chart reasoning
(ChartQAPro~\citep{masry2025chartqapro}), and general visual tool use
(MVToolBench~\citep{codevision} and TIR-Bench~\citep{tirbench}). 

\noindent \textbf{Implementation Details.}
We adapt Qwen3.5-4B and Qwen3.5-9B as orchestrators using LoRA with rank 64
and $\alpha=128$, while keeping all subagent weights frozen.  We train for three epochs with an effective batch
size of 32, a maximum sequence length of 24K tokens, and image resolution
capped at $10^6$ pixels. Optimization uses a learning rate of
$1\!\times\!10^{-4}$, cosine decay, 5\% warmup, bfloat16, DeepSpeed ZeRO-3,
and FlashAttention-2. At inference time, the orchestrator and subagent use the default Qwen3.5
thinking-mode decoding configuration. The orchestrator may take at most five
interaction turns and delegate at most five subtasks; each subagent is allowed
up to 15 reasoning-and-tool interaction steps within a 64K-token context
window. All SAGE and Orig. (before SFT) predictions are evaluated post hoc by the same fixed
Qwen3.5-27B verifier in instruct mode with greedy decoding. It returns a binary
prediction--ground-truth agreement label, not a graded score. We report AVG@8 for
all SAGE and Orig. results, where AVG@8 denotes the arithmetic mean of the
run-level accuracies from eight independent runs.

\subsection{Main Results}
\label{sec:main_results}

Table~\ref{tab:main_fine_grained} shows that SAGE achieves the best performance
among the compared systems across all seven benchmarks. More importantly,
increasing subagent capacity from 9B to 27B consistently improves every
benchmark under both orchestrator sizes, whereas scaling the orchestrator from
4B to 9B yields smaller and less consistent changes. This asymmetry supports
the intended division of labor in SAGE: a compact orchestrator is sufficient
for decomposition and routing, while stronger subagents directly improve
localized evidence acquisition and tool-intensive reasoning.

The gains are not restricted to the largest configuration. With only a 4B
orchestrator and a 9B subagent, SAGE improves over Qwen3.5-9B direct
inference~\citep{qwen35} on all seven benchmarks by 1.8\%--17.1\%, and exceeds
MAESTRO~\citep{maestro} by 6.0\%, 7.0\%, and 10.7\% on V*, HR-4K, and HR-8K,
respectively. These results demonstrate that the effectiveness of SAGE
primarily comes from skill-routed delegation rather than model scaling alone.

As shown in Table \ref{tab:main_tool_mixed}, our models achieve competitive results against closed-source systems, surpassing Gemini 2.5 Pro on MVToolBench and TIR-Bench, as well as XSkill + Gemini 2.5 Pro on TIR-Bench. While trailing CodeVision-8B on MVToolBench, potentially due to its training on closely related data, our method performs substantially better on ChartQAPro. Moreover, SAGE-4B (O4B-S9B) improves the 9B baseline by 8.6\% on ChartQAPro, although it remains below Gemini 2.5 Pro.

\subsection{Ablation Studies}
\label{sec:ablation_studies}

\noindent \textbf{Effect of orchestration and skills.}
Table~\ref{tab:harness_ablation} shows that agentic delegation and routed skills
are complementary: either component improves the shared baseline, and their
combination performs best on all four benchmarks. Delegation isolates local
execution trajectories from the orchestrator context, whereas skills provide
reusable search, verification, and stopping procedures. The gains from both
components on MVToolBench are consistent with complementary benefits from
context isolation and procedural tool-use guidance. On HR-8K, the modest
improvement from delegation alone and the strongest result from their
combination suggest that context isolation is most effective when paired with a
routed high-resolution search procedure.

\begin{table}[t]
\centering
{\small
\begin{tabular}{l c c c c}
\hline
\textbf{Benchmark} & \textbf{A1} & \textbf{A2} & \textbf{B1} & \textbf{B2} \\
\hline
V* & 86.9 & 89.3 & 90.3 & \textbf{91.8} \\
HR-4K & 84.8 & 84.8 & 86.3 & \textbf{86.8} \\
HR-8K & 78.1 & 80.2 & 79.1 & \textbf{83.7} \\
MVToolBench & 36.0 & 45.3 & 45.4 & \textbf{48.5} \\
\hline
Macro Avg. & 71.5 & 74.9 & 75.3 & \textbf{77.7}\\
\hline
\end{tabular}}
\caption{Ablation of orchestration and skills on four shared
benchmarks with O9B-S9B (AVG@8).
Configurations A1--B2 are defined in
Figure~\ref{fig:architecture_comparison}.}
\label{tab:harness_ablation}
\end{table}

\begin{figure}[t]
\centering
\includegraphics[width=0.85\columnwidth]{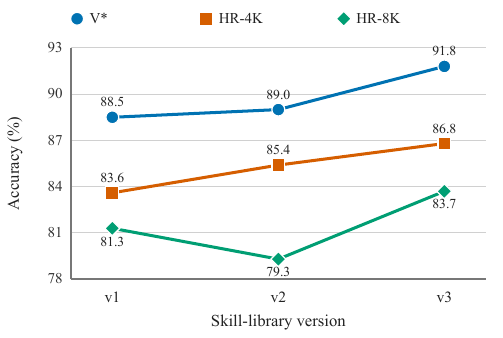}
\caption{Effect of skill refinement under the B2 O9B-S9B
configuration (AVG@8). v1 is the initially induced skill library; v2 and v3
are successive accepted rollout-reflection updates.}
\label{fig:skill_refinement}
\end{figure}

\noindent \textbf{Effect of iterative skill refinement.}
Figure~\ref{fig:skill_refinement} reveals a non-monotonic intermediate update:
v2 transfers unevenly across tasks, whereas v3 improves all evaluated
benchmarks relative to the initially induced library. Thus, a refinement derived
from a limited rollout set may not transfer uniformly across workflows. This task-level non-monotonicity
motivates inspecting per-task effects alongside the aggregate development-set acceptance criterion.

\noindent \textbf{SFT versus orchestrator scaling.}
Table~\ref{tab:sft_scale_comparison} shows that SFT improves performance across
all benchmarks at both orchestrator sizes. The SFT-trained 9B orchestrator
achieves macro-average accuracy comparable to that of the pre-SFT 27B
orchestrator. The larger improvement on VisualProbe Hard is consistent with task-specific
orchestration behavior being particularly useful on difficult cases. With the
9B subagent and tool interface held fixed, these results suggest that
task-specific SFT can be more effective than scaling the orchestrator alone.

\begin{table}[t]
\centering
{\small
\setlength{\tabcolsep}{1mm}
\begin{tabular}{l c c c c c}
\hline
& \multicolumn{2}{c}{\textbf{O4B}} & \multicolumn{2}{c}{\textbf{O9B}} & \textbf{O27B} \\
\textbf{Benchmark} & \textbf{Orig.} & \textbf{SAGE} & \textbf{Orig.} & \textbf{SAGE} & \textbf{Orig.} \\
\hline
V* & 90.4 & \textbf{94.0} & 91.8 & 93.7 & 93.3 \\
HR-4K & 85.9 & 86.6 & 86.8 & 88.3 & \textbf{88.9} \\
HR-8K & 82.6 & 85.1 & 83.7 & 85.0 & \textbf{85.5} \\
MVTool & 48.3 & 52.9 & 48.5 & \textbf{53.5} & \textbf{53.5} \\
VP-E & 64.5 & 70.5 & 68.1 & 71.5 & \textbf{71.6} \\
VP-M & 51.5 & 57.3 & 55.0 & \textbf{58.0} & 57.6 \\
VP-H & 35.1 & \textbf{50.6} & 36.3 & 48.5 & 44.9 \\
\hline
Macro Avg. & 65.5 & 71.0 & 67.2 & \textbf{71.2} & 70.8 \\
\hline
\end{tabular}
}
\caption{Effects of SFT and orchestrator size 
from 4B to 27B models (AVG@8; fixed 9B subagent).}
\label{tab:sft_scale_comparison}
\end{table}

\subsection{Agent Behavior Analysis}
\label{sec:behavior_analysis}

\begin{figure*}[t!]
\centering
\includegraphics[width=0.95\textwidth]{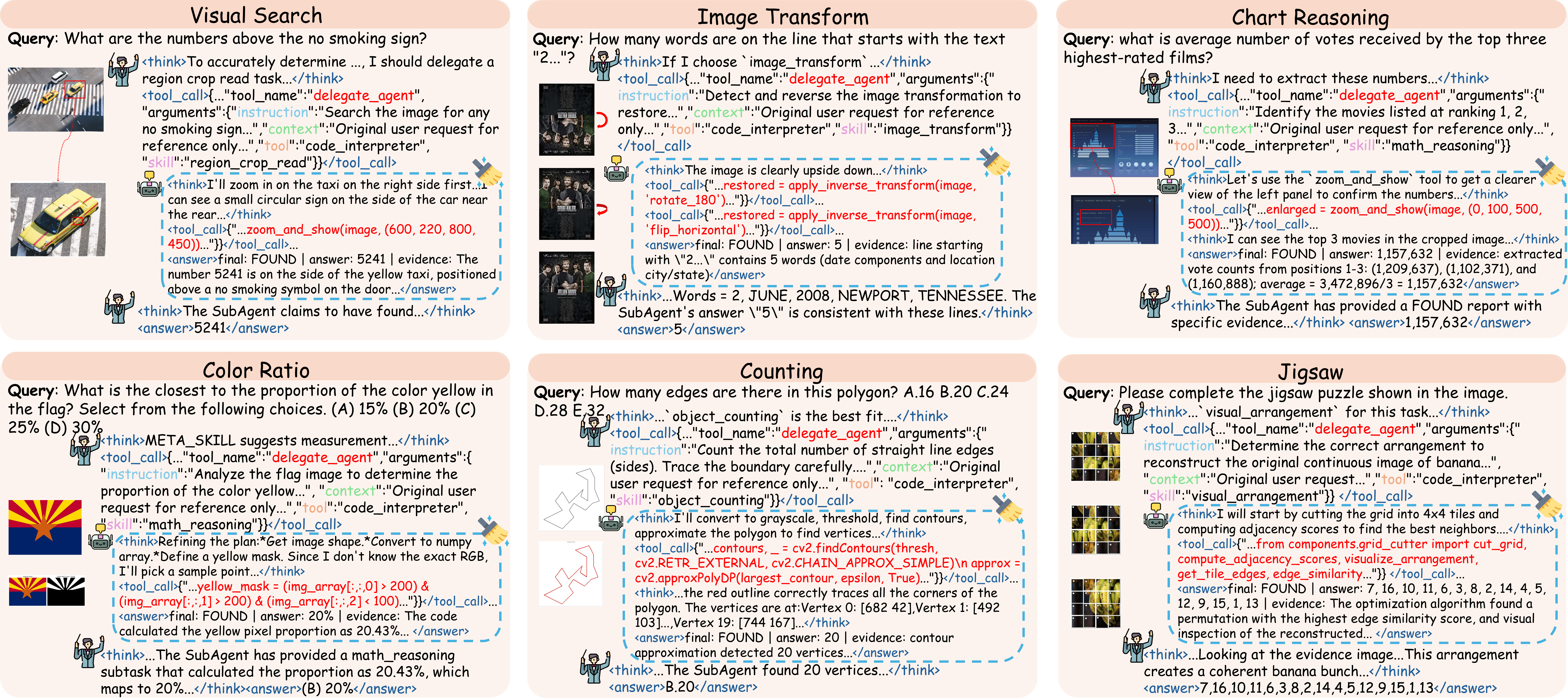}
\caption{Illustrative successful SAGE trajectory excerpts for six visual-reasoning
workflows. Each panel
highlights the delegated subtask, routed skill, local tool execution, compact
evidence report, and final synthesis.}
\label{fig:qualitative_cases}
\end{figure*}

\begin{table}[t]
\centering
{\small
\setlength{\tabcolsep}{3pt}
\begin{tabular}{@{}p{0.62\columnwidth} c c@{}}
\hline
\textbf{Behavior Indicator} & \textbf{B1} & \textbf{B2} \\
\hline
\multicolumn{3}{@{}l}{\emph{Execution efficiency}} \\
Code Executions per Run $\downarrow$
  & 3.5 & \textbf{3.4}\sagereduction{0.1} \\
Code Executions per Subagent $\downarrow$
  & 3.1 & \textbf{2.9}\sagereduction{0.2} \\
\multicolumn{3}{@{}l}{\emph{Report completion (\%)}} \\
Complete Subagent Report $\uparrow$
  & 50.2 & \textbf{83.6}\sagegain{33.4} \\
Runtime Fallback $\downarrow$
  & 15.7 & \textbf{0.7}\sagereduction{15.0} \\
Tool-Call Termination $\downarrow$
  & 29.8 & \textbf{2.9}\sagereduction{26.9} \\
Format Repair $\downarrow$
  & 7.4 & \textbf{0.5}\sagereduction{6.9} \\
\hline
\end{tabular}}
\caption{Pooled subagent execution diagnostics for B1 and B2 across eight benchmarks with a fixed 9B subagent.}
\label{tab:subagent_behavior}
\end{table}

\begin{table}[t]
\centering
{\small
\setlength{\tabcolsep}{1.5pt}
\begin{tabular*}{\linewidth}{@{\extracolsep{\fill}}lcc@{}}
\toprule
\textbf{Behavior Indicator} & \textbf{4B Orch.} & \textbf{9B Orch.} \\
\midrule
Delegation Rate (\%)
  & $77.8 \rightarrow \mathbf{89.8}$
  & $75.4 \rightarrow \mathbf{87.6}$ \\
Mean Subtasks per Run
  & $0.9 \rightarrow \mathbf{1.2}$
  & $0.9 \rightarrow \mathbf{1.1}$ \\
Orchestrator Turns per Run
  & $2.0 \rightarrow \mathbf{2.2}$
  & $1.9 \rightarrow \mathbf{2.1}$ \\
Solved by One Subtask (\%)
  & $66.2 \rightarrow \mathbf{75.1}$
  & $67.1 \rightarrow \mathbf{74.0}$ \\
\bottomrule
\end{tabular*}}
\caption{Orchestrator behavior shift after SFT (Orig. $\rightarrow$ SAGE),
across eight benchmarks with a fixed
9B subagent.}
\label{tab:behavior}
\end{table}

\noindent \textbf{Skill-conditioned subagent execution.}
Table~\ref{tab:subagent_behavior} shows that routed skills improve execution
reliability rather than increasing tool usage. Code executions slightly
decrease, while the complete-report rate increases. Runtime fallback,
tool-call termination, and format repair are also reduced, respectively.
Thus, skills enable subagents to convert a comparable
execution budget into more complete and usable evidence through structured
workflows, verification rules, and termination conditions.

\noindent\textbf{Routing behavior after orchestration SFT.}
Table~\ref{tab:behavior} shows that SFT substantially reshapes the orchestrator's routing policy. Delegation increases from 77.8\% to 89.8\% for the 4B model and from 75.4\% to 87.6\% for the 9B model, while the average numbers of subtasks and orchestrator turns grow only modestly. This shift reduces direct answering and redirects cases prone to incorrect one-shot predictions to sub-agent processing. The one-subtask solve rate also rises from 66.2\% to 75.1\% (4B) and from 67.1\% to 74.0\% (9B), indicating more focused task specifications. See Appendix~A, Table~S3, for matched-case analysis.

\noindent \textbf{Qualitative analysis.}
Figure~\ref{fig:qualitative_cases} illustrates the intended SAGE workflow across
different task types: the orchestrator formulates a focused evidence request,
the routed skill provides a bounded local workflow, and the subagent returns a
compact report for orchestrator review and final synthesis. Additional prompt
designs, skill specifications, and representative trajectories are provided in
Appendix~C, while context-rot failure and recovery case studies are analyzed in
Appendix~D.
\section{Conclusion}

This paper presents \textbf{SAGE} (Skill-routed AGentic dElegation), a scalable multi-agent framework for Tool-Integrated Visual Reasoning (TIVR). By decoupling global planning from localized visual reasoning through context-isolated agentic delegation, SAGE mitigates the context bottleneck of conventional single-agent ReAct-style pipelines. We further introduce an automatic skill induction pipeline and a supervised data engine that enable lightweight orchestrators to perform effective task decomposition and skill routing. Extensive experiments across ten challenging visual reasoning benchmark settings demonstrate that SAGE achieves leading or competitive performance, while ablation studies confirm the complementary benefits of context isolation and routed visual skills. Although the current framework is less effective for tasks requiring complex program synthesis or holistic global reasoning, these limitations provide promising directions for future work on richer skill representations and more flexible cross-agent collaboration. Overall, we believe SAGE offers a scalable and effective paradigm for long-horizon Tool-Integrated Visual Reasoning by integrating reusable visual skills with agentic orchestration.

\section{Acknowledgment}
\noindent\textbf{Acknowledgment.} This work was supported by National Natural Science Foundation of China (Grant No. U25A20537).

{
    \small
    \bibliography{references}

@String(ECCV= {Eur. Conf. Comput. Vis.})

@String(ICLR = {Int. Conf. Learn. Represent.})

@String(ECCV  = {ECCV})

@String(ICLR  = {ICLR})

@article{embedrl,
  title={Embed-rl: Reinforcement learning for reasoning-driven multimodal embeddings},
  author={Jiang, Haonan and Wang, Yuji and Zhu, Yongjie and Lu, Xin and Qin, Wenyu and Wang, Meng and Wan, Pengfei and Tang, Yansong},
  journal={ECCV},
  year={2026}
}

@article{vgrefiner,
  title={VG-Refiner: Towards Tool-Refined Referring Grounded Reasoning via Agentic Reinforcement Learning},
  author={Wang, Yuji and Liu, Wenlong and Niu, Jingxuan and Zhang, Haoji and Tang, Yansong},
  journal={arXiv preprint arXiv:2512.06373},
  year={2025}
}

@article{deepseekr1,
  title={Deepseek-r1: Incentivizing reasoning capability in llms via reinforcement learning},
  author={Guo, Daya and Yang, Dejian and Zhang, Haowei and Song, Junxiao and Wang, Peiyi and Zhu, Qihao and Xu, Runxin and Zhang, Ruoyu and Ma, Shirong and Bi, Xiao and others},
  journal={arXiv preprint arXiv:2501.12948},
  year={2025}
}

@article{vlmr1,
  title={Vlm-r1: A stable and generalizable r1-style large vision-language model},
  author={Shen, Haozhan and Liu, Peng and Li, Jingcheng and Fang, Chunxin and Ma, Yibo and Liao, Jiajia and Shen, Qiaoli and Zhang, Zilun and Zhao, Kangjia and Zhang, Qianqian and others},
  journal={arXiv preprint arXiv:2504.07615},
  year={2025}
}

@article{deepeyes,
  title={Deepeyes: Incentivizing" thinking with images" via reinforcement learning},
  author={Zheng, Ziwei and Yang, Michael and Hong, Jack and Zhao, Chenxiao and Xu, Guohai and Yang, Le and Shen, Chao and Yu, Xing},
  journal={ICLR},
  year={2026}
}

@article{tirbench,
  title={TIR-Bench: A Comprehensive Benchmark for Agentic Thinking-with-Images Reasoning},
  author={Li, Ming and Zhong, Jike and Zhao, Shitian and Zhang, Haoquan and Lin, Shaoheng and Lai, Yuxiang and Wei, Chen and Psounis, Konstantinos and Zhang, Kaipeng},
  journal={arXiv preprint arXiv:2511.01833},
  year={2025}
}

@article{thyme,
  title={Thyme: Think beyond images},
  author={Zhang, Yi-Fan and Lu, Xingyu and Yin, Shukang and Fu, Chaoyou and Chen, Wei and Hu, Xiao and Wen, Bin and Jiang, Kaiyu and Liu, Changyi and Zhang, Tianke and others},
  journal={arXiv preprint arXiv:2508.11630},
  year={2025}
}

@article{minio3,
  title={Mini-o3: Scaling Up Reasoning Patterns and Interaction Turns for Visual Search},
  author={Lai, Xin and Li, Junyi and Li, Wei and Liu, Tao and Li, Tianjian and Zhao, Hengshuang},
  journal={ICLR},
  year={2026}
}

@inproceedings{codevision,
  title={Thinking with programming vision: Towards a unified view for thinking with images},
  author={Guo, Zirun and Hong, Minjie and Zhang, Feng and Jia, Kai and Jin, Tao},
  booktitle={Proceedings of the IEEE/CVF Conference on Computer Vision and Pattern Recognition},
  pages={33467--33476},
  year={2026}
}

@inproceedings{codedance,
  title={Codedance: A dynamic tool-integrated mllm for executable visual reasoning},
  author={Song, Qi and Li, Honglin and Yu, Yingchen and Zhou, Haoyi and Yang, Lin and Bai, Song and She, Qi and Huang, Zilong and Zhao, Yunqing},
  booktitle={Proceedings of the IEEE/CVF Conference on Computer Vision and Pattern Recognition},
  pages={19186--19195},
  year={2026}
}

@article{searchswarm,
  title={SearchSwarm: Towards Delegation Intelligence in Agentic LLMs for Long-Horizon Deep Research},
  author={Ning, Pu and Chen, Quan and Tao, Kun and Tang, Xinyu and Wang, Tianshu and Cao, Qianggang and Kong, Xinyu and Wen, Zujie and Zhang, Zhiqiang and Zhou, Jun},
  journal={arXiv preprint arXiv:2606.09730},
  year={2026}
}

@article{visiondeepresearch,
  title={Vision-deepresearch: Incentivizing deepresearch capability in multimodal large language models},
  author={Huang, Wenxuan and Zeng, Yu and Wang, Qiuchen and Fang, Zhen and Cao, Shaosheng and Chu, Zheng and Yin, Qingyu and Chen, Shuang and Yin, Zhenfei and Chen, Lin and others},
  journal={arXiv preprint arXiv:2601.22060},
  year={2026}
}

@article{hypereyes,
  title={HyperEyes: Dual-Grained Efficiency-Aware Reinforcement Learning for Parallel Multimodal Search Agents},
  author={Li, Guankai and Chen, Jiabin and Xu, Yi and Zhang, Xichen and Lu, Yuan},
  journal={arXiv preprint arXiv:2605.07177},
  year={2026}
}

@article{zwz,
  title={Zooming without Zooming: Region-to-Image Distillation for Fine-Grained Multimodal Perception},
  author={Wei, Lai and He, Liangbo and Lan, Jun and Dong, Lingzhong and Cai, Yutong and Li, Siyuan and Zhu, Huijia and Wang, Weiqiang and Kong, Linghe and Wang, Yue and others},
  journal={arXiv preprint arXiv:2602.11858},
  year={2026}
}

@article{su2025thinking,
  title={Thinking with Images for Multimodal Reasoning: Foundations, Methods, and Future Frontiers},
  author={Su, Zhaochen and Xia, Peng and Guo, Hangyu and Liu, Zhenhua and Ma, Yan and Qu, Xiaoye and Liu, Jiaqi and Li, Yanshu and Zeng, Kaide and Yang, Zhengyuan and others},
  journal={arXiv preprint arXiv:2506.23918},
  year={2025}
}

@article{xskill,
  title={Xskill: Continual learning from experience and skills in multimodal agents},
  author={Jiang, Guanyu and Su, Zhaochen and Qu, Xiaoye and Fung, Yi R},
  journal={ICML},
  year={2026}
}

@article{mmskills,
  title={Mmskills: Towards multimodal skills for general visual agents},
  author={Zhang, Kangning and Shao, Shuai and Li, Qingyao and Lin, Jianghao and Fu, Lingyue and Wang, Shijian and Jiao, Wenxiang and Lu, Yuan and Liu, Weiwen and Zhang, Weinan and others},
  journal={arXiv preprint arXiv:2605.13527},
  year={2026}
}

@article{aorchestra,
  title={Aorchestra: Automating sub-agent creation for agentic orchestration},
  author={Ruan, Jianhao and Xu, Zhihao and Peng, Yiran and Ren, Fashen and Yu, Zhaoyang and Liang, Xinbing and Xiang, Jinyu and Chen, Yongru and Liu, Bang and Wu, Chenglin and others},
  journal={arXiv preprint arXiv:2602.03786},
  year={2026}
}

@article{skillorchestra,
  title={Skillorchestra: Learning to route agents via skill transfer},
  author={Wang, Jiayu and Ming, Yifei and Ke, Zixuan and Joty, Shafiq and Albarghouthi, Aws and Sala, Frederic},
  journal={arXiv preprint arXiv:2602.19672},
  year={2026}
}

@article{orchestrao1,
  title={Orchestra-o1: Omnimodal Agent Orchestration},
  author={Zhang, Fan and Zhang, Vireo and Qian, Shengju and Li, Haoxuan and Wu, Hao and Wu, Jinyang and Zhou, Donghao and Zhu, Zhihong and Lian, Zheng and Wang, Xin and others},
  journal={arXiv preprint arXiv:2606.13707},
  year={2026}
}

@article{maestro,
  title={Maestro: Reinforcement Learning to Orchestrate Hierarchical Model-Skill Ensembles},
  author={Wu, Jinyang and Zhai, Guocheng and Jin, Ruihan and Shen, Yuhao and Lu, Zhengxi and Zhang, Fan and Luo, Haoran and Lian, Zheng and Wen, Zhengqi and Tao, Jianhua},
  journal={arXiv preprint arXiv:2605.22177},
  year={2026}
}

@inproceedings{longvideoagent,
  title={Longvideoagent: Multi-agent reasoning with long videos},
  author={Liu, Runtao and Liu, Ziyi and Tang, Jiaqi and Ma, Yue and Pi, Renjie and Zhang, Jipeng and Chen, Qifeng},
  booktitle={Proceedings of the 64th Annual Meeting of the Association for Computational Linguistics (Volume 1: Long Papers)},
  pages={40404--40416},
  year={2026}
}

@article{drmas,
  title={Dr. mas: Stable reinforcement learning for multi-agent llm systems},
  author={Feng, Lang and Zheng, Longtao and He, Shuo and Zhang, Fuxiang and An, Bo},
  journal={arXiv preprint arXiv:2602.08847},
  year={2026}
}

@article{yao2022react,
  title={React: Synergizing reasoning and acting in language models},
  author={Yao, Shunyu and Zhao, Jeffrey and Yu, Dian and Du, Nan and Shafran, Izhak and Narasimhan, Karthik and Cao, Yuan},
  journal={arXiv preprint arXiv:2210.03629},
  year={2022}
}

@article{pyvision,
  title={Pyvision: Agentic vision with dynamic tooling},
  author={Zhao, Shitian and Zhang, Haoquan and Lin, Shaoheng and Li, Ming and Wu, Qilong and Zhang, Kaipeng and Wei, Chen},
  journal={arXiv preprint arXiv:2507.07998},
  year={2025}
}

@article{visualsketchpad,
  title={Visual sketchpad: Sketching as a visual chain of thought for multimodal language models},
  author={Hu, Yushi and Shi, Weijia and Fu, Xingyu and Roth, Dan and Ostendorf, Mari and Zettlemoyer, Luke and Smith, Noah A and Krishna, Ranjay},
  journal={Advances in Neural Information Processing Systems},
  volume={37},
  pages={139348--139379},
  year={2024}
}

@article{deepeyesv2,
  title={Deepeyesv2: Toward agentic multimodal model},
  author={Hong, Jack and Zhao, Chenxiao and Zhu, ChengLin and Lu, Weiheng and Xu, Guohai and Yu, Xing},
  journal={ICLR},
  year={2026}
}

@article{refocus,
  title={Refocus: Visual editing as a chain of thought for structured image understanding},
  author={Fu, Xingyu and Liu, Minqian and Yang, Zhengyuan and Corring, John and Lu, Yijuan and Yang, Jianwei and Roth, Dan and Florencio, Dinei and Zhang, Cha},
  journal={arXiv preprint arXiv:2501.05452},
  year={2025}
}

@article{trace2skill,
  title={Trace2skill: Distill trajectory-local lessons into transferable agent skills},
  author={Ni, Jingwei and Liu, Yihao and Liu, Xinpeng and Sun, Yutao and Zhou, Mengyu and Cheng, Pengyu and Wang, Dexin and Zhao, Erchao and Jiang, Xiaoxi and Jiang, Guanjun},
  journal={arXiv preprint arXiv:2603.25158},
  year={2026}
}

@article{skillrl,
  title={Skillrl: Evolving agents via recursive skill-augmented reinforcement learning},
  author={Xia, Peng and Chen, Jianwen and Wang, Hanyang and Liu, Jiaqi and Zeng, Kaide and Wang, Yu and Han, Siwei and Zhou, Yiyang and Zhao, Xujiang and Chen, Haifeng and others},
  journal={arXiv preprint arXiv:2602.08234},
  year={2026}
}

@article{skill0,
  title={Skill0: In-context agentic reinforcement learning for skill internalization},
  author={Lu, Zhengxi and Yao, Zhiyuan and Wu, Jinyang and Han, Chengcheng and Gu, Qi and Cai, Xunliang and Lu, Weiming and Xiao, Jun and Zhuang, Yueting and Shen, Yongliang},
  journal={arXiv preprint arXiv:2604.02268},
  year={2026}
}

@article{wu2023vstar,
  title={{V*}: Guided Visual Search as a Core Mechanism in Multimodal LLMs},
  author={Wu, Penghao and Xie, Saining},
  journal={arXiv preprint arXiv:2312.14135},
  year={2023}
}

@article{wang2024divide,
  title={Divide, Conquer and Combine: A Training-Free Framework for High-Resolution Image Perception in Multimodal Large Language Models},
  author={Wang, Wenbin and Ding, Liang and Zeng, Minyan and Zhou, Xiabin and Shen, Li and Luo, Yong and Tao, Dacheng},
  journal={arXiv preprint arXiv:2408.15556},
  year={2024}
}

@article{masry2025chartqapro,
  title={{ChartQAPro}: A More Diverse and Challenging Benchmark for Chart Question Answering},
  author={Masry, Ahmed and Islam, Mohammed Saidul and Ahmed, Mahir and Bajaj, Aayush and Kabir, Firoz and Kartha, Aaryaman and Laskar, Md Tahmid Rahman and Rahman, Mizanur and Rahman, Shadikur and Shahmohammadi, Mehrad and Thakkar, Megh and Parvez, Md Rizwan and Hoque, Enamul and Joty, Shafiq},
  journal={arXiv preprint arXiv:2504.05506},
  year={2025}
}

@misc{qwen35,
  title={{Qwen3.5}},
  author={{Qwen Team}},
  year={2026},
  howpublished={\url{https://qwen.ai/blog?id=qwen3.5}}
}

@article{bai2025qwen3vl,
  title={{Qwen3-VL} Technical Report},
  author={Bai, Shuai and Cai, Yuxuan and Chen, Ruizhe and others},
  journal={arXiv preprint arXiv:2511.21631},
  year={2025}
}

@article{kimi25,
  title={{Kimi K2.5}: Visual Agentic Intelligence},
  author={{Kimi Team}},
  journal={arXiv preprint arXiv:2602.02276},
  year={2026}
}

@article{comanici2025gemini25,
  title={{Gemini 2.5}: Pushing the Frontier with Advanced Reasoning, Multimodality, Long Context, and Next Generation Agentic Capabilities},
  author={Comanici, Gheorghe and Bieber, Eric and Schaekermann, Mike and others},
  journal={arXiv preprint arXiv:2507.06261},
  year={2025}
}

@misc{openai2024gpt4o,
  title={{GPT-4o} System Card},
  author={{OpenAI}},
  year={2024},
  howpublished={\url{https://openai.com/index/gpt-4o-system-card/}}
}

@misc{openai2025gpt52,
  title={Update to {GPT-5} System Card: {GPT-5.2}},
  author={{OpenAI}},
  year={2025},
  howpublished={\url{https://openai.com/index/gpt-5-system-card-update-gpt-5-2/}}
}

@misc{openai2025o3o4mini,
  title={{OpenAI o3 and o4-mini} System Card},
  author={{OpenAI}},
  year={2025},
  howpublished={\url{https://openai.com/index/o3-o4-mini-system-card/}}
}

@misc{google2025gemini3flash,
  title={{Gemini 3 Flash} Model Card},
  author={{Google DeepMind}},
  year={2025},
  howpublished={\url{https://deepmind.google/models/model-cards/gemini-3-flash/}}
}

@misc{google2026gemini31pro,
  title={{Gemini 3.1 Pro} Model Card},
  author={{Google DeepMind}},
  year={2026},
  howpublished={\url{https://deepmind.google/models/model-cards/gemini-3-1-pro/}}
}

@misc{google2026gemini35flash,
  title={{Gemini 3.5 Flash} Model Card},
  author={{Google DeepMind}},
  year={2026},
  howpublished={\url{https://deepmind.google/models/model-cards/gemini-3-5-flash/}}
}

@article{jiang2026ttsp,
  title={Test-time Scaling over Perception: Resolving the Grounding Paradox in Thinking with Images},
  author={Jiang, Zheng and Chen, Yiming and He, Nan and Chen, Jiahui and Li, Chaoyang and Qian, Houde and Sun, Lifeng},
  journal={arXiv preprint arXiv:2604.11025},
  year={2026}
}

@article{gong2026pixeleyes,
  title={{PixelEyes}: Decoupling Perception and Reasoning for Pinpoint Visual Evidence Seeking},
  author={Gong, Dengxian and Wu, Yuanzheng and Yuan, Haobo and Hu, Zhengdong and Zhang, Tao and Zhou, Yikang and Chen, Shihao and Niu, Quanzhu and Wang, Kai and Li, Jason and Wang, Haochen and Qi, Lu and Ji, Shunping and Yang, Ming-Hsuan},
  journal={arXiv preprint arXiv:2607.00115},
  year={2026}
}

@article{yuan2026visionopd,
  title={{Vision-OPD}: Learning to See Fine Details for Multimodal LLMs via On-Policy Self-Distillation},
  author={Yuan, Qianhao and Lou, Jie and Yu, Xing and Lin, Hongyu and Sun, Le and Han, Xianpei and Lu, Yaojie},
  journal={arXiv preprint arXiv:2605.18740},
  year={2026}
}

@article{ni2026opera,
  title={OPERA: A Unified Omnimodal Progressive Spatio-Temporal Reasoning Agent for Referring Video Segmentation},
  author={Ni, Jingchen and Wang, Yuji and Yan, Shannan and Li, Haoru and Chen, Sitong and Yuan, Chun},
  journal={arXiv preprint arXiv:2609.33338},
  year={2026}
}

@inproceedings{li2026taihri,
  title={TAIHRI: Task-Aware 3D Human Keypoints Localization for Close-Range Human-Robot Interaction},
  author={Li, Ao and Ling, Yonggen and Lin, Yiyang and Wang, Yuji and Deng, Yong and Tang, Yansong},
  booktitle={European Conference on Computer Vision},
  pages={195--211},
  year={2026},
  organization={Springer}
}

@article{zhu2026cot,
  title={CoT-Factory: Synthesizing the Missing Reasoning in Agent Trajectories},
  author={Zhu, Tianrui and Liu, Yong and Liu, Ximan and Bai, Sule and Tian, Shi-Yu and Wang, Yuji and Tian, Jingqi and Sun, Yipeng and Simiu, Gu and Tang, Yansong},
  journal={arXiv preprint arXiv:2611.37703},
  year={2026}
}
}

\clearpage
\onecolumn
\setcounter{secnumdepth}{2}
\begin{center}
  {\Large\bfseries \thetitle\par}
  \vspace{0.5em}
  {\large Supplementary Material\par}
  \vspace{1.0em}
\end{center}
\appendix
\setcounter{table}{0}
\renewcommand{\thetable}{S\arabic{table}}

\section{Additional Experimental Details and Analyses}
\label{app:experimental-details}

\subsection{SFT Data Source and Statistics}
\label{sup:sft-data}

\textbf{Pipeline.} This section describes the automatic data engine used to construct the supervised fine-tuning (SFT) dataset for lightweight orchestrators. Supervision trajectories are generated by a Qwen3.5-397B-A17B teacher orchestrator paired with a Qwen3.5-9B subagent and a fixed 27B verifier over our training set covering chart reasoning, natural-scene perception, and OCR/text understanding. Each trajectory records the complete orchestration history, delegated subtasks, subagent interactions, and the final prediction. According to the final-answer correctness, the collected 28,591 trajectories are partitioned into 17,424 correct trajectories used as SFT candidates.

\noindent\textbf{Split Integrity.} To prevent evaluation leakage, every SFT
trajectory is generated exclusively from training data. All evaluation splits
used for the ten reported benchmark settings are held out: no evaluation
image--question pair or test-set ground-truth annotation is used for trajectory
generation, filtering, or fine-tuning.

The SFT candidates are subsequently filtered in two stages. First, a rule-based filter removes trajectories with malformed interaction structures, inconsistent delegation decisions, invalid or placeholder skill assignments, incomplete delegation instructions, and excessively verbose reasoning, reducing the dataset from 17,424 to 9,803 trajectories. Second, the remaining trajectories are submitted to a strong proprietary multimodal judge (Gemini-3.1-Pro), which receives the serialized trajectory together with the original input image. Gemini API requests failed for 343 trajectories, leaving 9,460 successfully scored trajectories; the failed requests are not included in score- or category-based statistics. Each scored trajectory is evaluated on a 1--5 scale along five complementary dimensions:

\begin{itemize}
    \item \textbf{Reasoning quality}: whether the orchestrator correctly reasons about \emph{what} to delegate.
    \item \textbf{Instruction quality}: whether the delegated instruction is complete and informative for the subagent.
    \item \textbf{Skill selection}: whether the routed visual skill matches the delegated subtask.
    \item \textbf{Evidence synthesis}: whether the orchestrator correctly interprets and aggregates the returned evidence.
    \item \textbf{Efficiency}: whether the task is completed with concise reasoning and minimal interaction.
\end{itemize}

The judge additionally assigns each scored trajectory to one of six image categories (\emph{chart}, \emph{document}, \emph{text\_ocr}, \emph{natural\_scene}, \emph{math}, and \emph{diagram}) for data statistics. Only successfully scored trajectories with an average score of at least 3.5 and no dimension scoring $\leq1$ are retained, resulting in a final SFT dataset of 8,121 high-quality delegation trajectories, which are serialized into the canonical single-action delegation format for orchestrator fine-tuning.

\noindent \textbf{Final Statistics.}
Table~\ref{tab:sup-sft-category} reports the per-category breakdown of the
$9{,}460$ successfully scored trajectories. Natural-scene, OCR/text, and diagram trajectories are
kept at the highest rates ($>90\%$), whereas chart trajectories are
retained less often ($78.7\%$), reflecting the greater difficulty of
producing clean, non-redundant delegations on dense statistical plots.
Math is a small but hard slice, with the lowest keep rate ($65.3\%$) and
mean score ($3.92$). The per-category kept counts sum to the final $8{,}121$
SFT trajectories.

\begin{table}[htbp]
\centering
\small
\begin{tabular}{lrrrr}
\toprule
Category & Scored & Kept & Keep rate & Mean score \\
\midrule
natural\_scene & $3{,}492$ & $3{,}160$ & $90.5\%$ & $4.61$ \\
chart          & $3{,}356$ & $2{,}640$ & $78.7\%$ & $4.13$ \\
document       & $1{,}245$ & $1{,}098$ & $88.2\%$ & $4.36$ \\
text\_ocr      & $1{,}233$ & $1{,}118$ & $90.7\%$ & $4.51$ \\
math           & $72$      & $47$      & $65.3\%$ & $3.92$ \\
diagram        & $62$      & $58$      & $93.5\%$ & $4.53$ \\
\midrule
Total          & $9{,}460$ & $8{,}121$ & $85.8\%$ & $4.39$ \\
\bottomrule
\end{tabular}
\caption{Per-category statistics of the scored SFT trajectories:
number of scored trajectories, number kept for SFT, fraction kept, and
mean judge score (out of $5$). The kept counts sum to the final
$8{,}121$ SFT trajectories.}
\label{tab:sup-sft-category}
\end{table}


\begin{table}[t]
\centering
\small
\begin{tabular}{lccc}
\toprule
 & Orchestrator & SubAgent & Verifier \\

\midrule
Temperature        & $0.6$  & $0.6$  & $0$ \\
Top-$p$            & $0.95$ & $0.95$ & - \\
Top-$k$            & $20$   & $20$   & - \\
Min-$p$            & $0.0$  & $0.0$  & - \\
Presence penalty   & $0.0$  & $0.0$  & $1.5$ \\
Repetition penalty & $1.0$  & $1.0$  & $1.0$ \\
Thinking mode      & on     & on     & off \\
Max new tokens     & $8192$ & $8192$ & $8192$ \\
\bottomrule
\end{tabular}
\caption{Per-role decoding hyperparameters during inference.}
\label{tab:sup-decoding}
\end{table}

\begin{table*}[t]
\centering
\small
\renewcommand{\arraystretch}{0.98}
\setlength{\tabcolsep}{8pt}
\begin{tabular}{@{}>{\raggedright\arraybackslash}p{0.56\textwidth} c c@{}}
\toprule
\textbf{Statistic} & \textbf{4B Orch.} & \textbf{9B Orch.} \\
\midrule
\multicolumn{3}{@{}l}{\emph{A. Paired correctness outcomes
(\% of aligned runs)}} \\
Recovered (Wrong $\rightarrow$ Correct) & 10.36\% & 9.46\% \\
Correct in Both & 63.85\% & 65.02\% \\
Wrong in Both & 18.77\% & 18.63\% \\
\textbf{Net Correctness Gain} & \textbf{+3.33\%} & \textbf{+2.58\%} \\
\midrule
\multicolumn{3}{@{}l}{\emph{B. Patterns within recovered runs
(\% of recovered runs; non-exclusive)}} \\
Orig. Has Subtask & 82.8\% & 79.4\% \\
SAGE Has Subtask & 97.3\% & 95.5\% \\
Direct $\rightarrow$ Delegated & 15.4\% & 17.8\% \\
Delegated $\rightarrow$ Direct & 1.0\% & 1.7\% \\
SAGE All Subtasks Succeeded & 86.1\% & 86.4\% \\
SAGE $\leq$2-Turn Subtask & 36.8\% & 36.5\% \\
\bottomrule
\end{tabular}
\caption{Detailed matched Orig.-to-SAGE behavior statistics on eight diagnostic
benchmarks with the subagent fixed at 9B. ChartQAPro and TIR-Bench are not
included in this diagnostic. All entries are percentages; absolute run counts
are not reported.}
\label{tab:behavior_details}
\end{table*}

\subsection{Inference Configuration and Serving}
\label{sup:infer}

All evaluations are conducted using vLLM with an OpenAI-compatible API. The orchestrator and subagent share the same reasoning-mode decoding configuration, while the verifier adopts a separate instruct-mode configuration. Table~\ref{tab:sup-decoding} summarizes the decoding hyperparameters for each role, and Table~\ref{tab:sup-budgets} lists the shared orchestration budgets used throughout all experiments.

\noindent \textbf{Decoding Configuration.} The orchestrator and subagent use identical decoding hyperparameters with thinking mode enabled, whereas the 27B verifier operates in instruct mode for automatic answer extraction and judgment. Detailed decoding hyperparameters are provided in Table~\ref{tab:sup-decoding}.

\noindent \textbf{Agentic Control-Loop Budgets.} To ensure bounded inference cost, the orchestrator performs at most five planning rounds and delegates up to five subtasks per question. Each subagent executes up to fifteen reasoning-and-tool interaction steps within an isolated 64K-token context window. Following our context-isolated design, only the structured execution report is returned to the orchestrator, while intermediate images remain local to the subagent. The complete control-loop budgets are summarized in Table~\ref{tab:sup-budgets}.

\begin{table}[t]
\centering
\small
\begin{tabular}{lr}
\toprule
Parameter & Value \\
\midrule
Max orchestrator turns              & $5$ \\
Max subtasks per question           & $5$ \\
Max subagent turns per subtask      & $15$ \\
Subagent max context tokens         & $65{,}536$ \\
Preserve orchestrator thinking      & yes \\
\bottomrule
\end{tabular}
\caption{Control-loop budgets of the orchestrator and subagents.}
\label{tab:sup-budgets}
\end{table}

\noindent \textbf{Adapter-Aware Dual-Role Serving.}
For same-backbone configurations such as O9B-S9B, LoRA enables a compact
dual-role serving setup. An adapter-aware inference engine can load one copy of
the Qwen3.5-9B base checkpoint together with the SAGE-9B LoRA weights and expose
two logical inference services: orchestrator requests activate the adapter,
whereas subagent requests use the unmodified base weights. The two roles thus
share the loaded backbone parameters, with only the lightweight adapter added
for the SFT-trained orchestrator, avoiding a second resident copy of the full
checkpoint. This setup requires serving-backend support for per-request adapter
selection.

\subsection{More Agent Behavior Analysis}
\label{app:behavior_details}

Table~\ref{tab:behavior_details} reports an exact paired analysis on eight
diagnostic benchmarks, with the 9B subagent fixed. Orig. and SAGE runs are
aligned by question identifier under the same evaluation setting. Recovered
transitions account for 10.36\% and 9.46\% of aligned runs, yielding net
correctness gains of 3.33\% and 2.58\%. Within recovered runs, SAGE delegates
in 97.3\% and 95.5\% of cases. Direct-to-delegated transitions account for
15.4\% and 17.8\%, whereas delegated-to-direct transitions account for only
1.0\% and 1.7\%.

\subsection{Verifier Design}
\label{sup:verifier}

\noindent \textbf{Judging Protocol.} All benchmarks in this paper are scored
by a single LLM-as-judge verifier rather than by exact string matching, so
that semantically correct answers (synonyms, paraphrases, and multiple-choice
responses that give the correct content under a different option letter) are
credited. The verifier is a fixed Qwen3.5-27B model served in instruct mode
with greedy decoding, as summarized in
Table~\ref{tab:sup-decoding}. Given the original
question, the ground-truth answer, and the model prediction, the verifier is
prompted (Verifier Prompt) to emit a single integer score---\texttt{Score: 1} for
correct and \texttt{Score: 0} for incorrect---followed by a short explanation.
We parse the token following \texttt{Score:} to obtain a binary correctness
label; the reported accuracy of a run is the mean of these labels, and the
$8$-run benchmark scores are averages of per-run accuracies. The verifier
receives only the textual answer strings (after \texttt{<answer>} extraction),
not the input image, so its judgment is a text-level answer-equivalence
decision that is independent of the perception pipeline being evaluated.

\begin{promptbox}{Verifier Prompt: LLM-as-Judge Scoring}
\begin{lstlisting}[style=promptstyle]
[SYSTEM]
You are an intelligent chatbot designed for evaluating the correctness of generative outputs for question-answer pairs.
Your task is to compare the predicted answer with the correct answer and determine if they match meaningfully. Here's how you can accomplish the task:
------
##INSTRUCTIONS:
- Focus on the meaningful match between the predicted answer and the correct answer.
- Consider synonyms or paraphrases as valid matches.
- Evaluate the correctness of the prediction compared to the answer.

[USER]
I will give you a question and the following text as inputs:

1. **Question**: {question}
2. **Ground Truth Answer**: {ground_truth}
3. **Model Predicted Answer**: {prediction}

Your task is to evaluate the model's predicted answer against the ground truth answer, based on the context provided by the question. Consider the following criteria for evaluation:
- **Relevance**: Does the predicted answer directly address the question posed, considering the information provided by the given question?
- **Accuracy**: Compare the predicted answer to the ground truth answer. You need to evaluate from the following two perspectives:
(1) If the ground truth answer is open-ended, consider whether the prediction accurately reflects the information given in the ground truth without introducing factual inaccuracies. If it does, the prediction should be considered correct.
(2) If the ground truth answer is a definitive answer, strictly compare the model's prediction to the actual answer. Pay attention to unit conversions such as length and angle, etc. As long as the results are consistent, the model's prediction should be deemed correct.
- **Multiple-choice questions**: For multiple-choice questions, focus on whether the predicted answer CONTENT matches the ground truth answer CONTENT. If the text content is the same but the option letter differs (e.g., predicted "B. Blue" vs ground truth "C. Blue"), the prediction should be considered CORRECT because the model identified the right answer content.

**Output Format**:
Your response should include an integer score indicating the correctness of the prediction: 1 for correct and 0 for incorrect. Note that 1 means the model's prediction strictly aligns with the ground truth, while 0 means it does not.

Respond using exactly the following structure:
Score: 1 or Score: 0
Explanation: <the explanation for the score>
\end{lstlisting}
\end{promptbox}

\noindent \textbf{Cross-Verifier Robustness.} A natural concern is whether the
reported accuracies are an artifact of the specific 27B verifier. To test this,
we re-scored the O9B-S9B run (9B-SFT orchestrator with a 9B subagent) using a
strong proprietary judge, Gemini-3.1-Flash-Lite, under the \emph{identical}
prompt of the Verifier Prompt and greedy decoding. We drew a stratified sample of up
to $150$ questions per benchmark ($1{,}030$ samples across the seven
benchmarks present in this run) and compared the two verifiers example by
example. Table~\ref{tab:sup-verifier-agree} reports, per benchmark, the
correct rate under each verifier and their per-example agreement.

\begin{center}
\captionsetup{type=table}
\centering
\small
\setlength{\tabcolsep}{4pt}
\begin{tabular}{lrrrr}
\toprule
Benchmark & $N$ & 27B (\%) & Gemini (\%) & Agree (\%) \\
\midrule
V* Bench           & $146$ & $93.8$ & $93.8$ & $100.0$ \\
HR-Bench 4K        & $147$ & $84.4$ & $84.4$ & $100.0$ \\
HR-Bench 8K        & $149$ & $84.6$ & $84.6$ & $100.0$ \\
MVToolBench        & $148$ & $58.1$ & $58.1$ & $95.9$ \\
VisualProbe Easy   & $149$ & $65.1$ & $66.4$ & $98.7$ \\
VisualProbe Medium & $146$ & $63.0$ & $64.4$ & $98.6$ \\
VisualProbe Hard   & $145$ & $44.1$ & $45.5$ & $97.2$ \\
\midrule
Overall            & $1{,}030$ & $70.5$ & $71.1$ & $98.6$ \\
\bottomrule
\end{tabular}
\captionof{table}{Cross-verifier agreement on the O9B-S9B run. The fixed 27B verifier
and a proprietary Gemini-3.1-Flash-Lite judge score the same predictions under
the identical Verifier Prompt. ``Agree'' is the fraction of examples on
which the two verifiers return the same binary label.}
\label{tab:sup-verifier-agree}
\end{center}

\noindent \textbf{Analysis.} The two verifiers agree on $98.6\%$ of examples
overall, and the per-benchmark correct rates differ by at most $1.4$ points
(overall $70.5\%$ vs.\ $71.1\%$). Agreement is essentially perfect on the
closed-form and OCR-style benchmarks---V*, HR-Bench 4K, and HR-Bench 8K reach
$100\%$---because these tasks are dominated by multiple-choice options and short
verbatim strings, for which answer equivalence is unambiguous. The few
disagreements concentrate on the open-ended and tool-intensive benchmarks
(MVToolBench and the VisualProbe splits), where predictions and ground truth
are free-form phrases whose equivalence requires a semantic judgment. These
disagreements are also mildly asymmetric: across the sample, Gemini labels $10$
predictions correct that the 27B verifier rejects, versus $4$ in the opposite
direction, so the stronger judge is marginally more lenient on borderline
free-form cases such as near-miss transcriptions and loosely worded spatial
descriptions. The net effect is a uniform $+0.6$-point shift that preserves the
ranking and relative gaps between benchmarks. We therefore conclude that the reported accuracies reflect genuine
answer correctness rather than idiosyncrasies of the 27B verifier, and that the
$27$B judge is a faithful and slightly conservative stand-in for a much larger
proprietary model.

\subsection{Benchmark Details of AVG@8}
\label{sup:avg8}

\noindent \textbf{Evaluation Protocol.} Unless otherwise stated, every
benchmark score in this paper is reported as AVG@8: we run the full
orchestrator--subagent pipeline eight times per benchmark with independent
sampling (orchestrator and subagent temperature $0.6$; see
Table~\ref{tab:sup-decoding}), compute the per-run accuracy over all questions,
and report the mean across the eight runs. This is an \emph{average}-accuracy
metric, not pass@8: each run is scored independently and the runs are averaged,
so the number reflects the expected single-shot accuracy of the system rather
than an oracle over multiple attempts. Reporting the mean together with its
run-to-run standard deviation makes the stochasticity of the agentic pipeline
explicit and lets us distinguish genuine improvements from sampling noise.

\noindent \textbf{Per-Run Dispersion.} Table~\ref{tab:sup-avg8} details the
eight-run distribution for our default O9B-S9B configuration (9B-SFT
orchestrator, 9B subagent, fixed 27B verifier), reporting the mean, standard
deviation, and the minimum and maximum of the eight per-run accuracies on each
benchmark. The run-to-run standard deviation is small on the closed-form
perception benchmarks (ChartQAPro $\pm0.33$, HR-Bench 4K $\pm0.60$, TIR-Bench
$\pm1.31$) and largest on the VisualProbe splits (up to $\pm3.18$ on
VisualProbe Easy), where each benchmark contains fewer questions and the harder
reasoning chains introduce more variance across samples. In all cases the
spread between the best and worst run stays within a few points of the mean,
confirming that the AVG@8 scores reported in the main paper are stable and that
the gaps between configurations are not artifacts of a single lucky run.

\begin{table}[t]
\centering
\small
\setlength{\tabcolsep}{5pt}
\begin{tabular}{lrrrr}
\toprule
Benchmark & Mean & $\pm$Std & Min & Max \\
\midrule
V* Bench           & $93.72$ & $\pm1.11$ & $91.62$ & $95.29$ \\
HR-Bench 4K        & $88.25$ & $\pm0.60$ & $87.38$ & $89.38$ \\
HR-Bench 8K        & $84.97$ & $\pm1.02$ & $83.75$ & $86.75$ \\
MVToolBench        & $53.49$ & $\pm1.26$ & $51.41$ & $55.16$ \\
ChartQAPro         & $60.68$ & $\pm0.33$ & $60.20$ & $61.14$ \\
ZoomBench          & $66.78$ & $\pm1.24$ & $64.38$ & $68.52$ \\
TIR-Bench          & $35.30$ & $\pm1.31$ & $33.03$ & $37.20$ \\
VisualProbe Easy   & $71.54$ & $\pm3.18$ & $66.67$ & $77.30$ \\
VisualProbe Medium & $57.96$ & $\pm2.07$ & $53.73$ & $61.57$ \\
VisualProbe Hard   & $48.47$ & $\pm2.87$ & $42.45$ & $51.89$ \\
\bottomrule
\end{tabular}
\caption{AVG@8 per-run distribution for the default O9B-S9B configuration
(9B-SFT orchestrator + 9B subagent + fixed 27B verifier). Mean, standard
deviation, and the minimum/maximum over the eight independent runs are reported
as accuracy (\%). ZoomBench and TIR-Bench are included for completeness.}
\label{tab:sup-avg8}
\end{table}

\subsection{Subagent Token Consumption}

We quantify the token cost of our delegation design by decomposing every
question into the orchestrator (main-agent) window and the isolated subagent
context, averaged over all benchmark samples. Without skill routing (B1), the
orchestrator holds on average $13{,}139$ snapshot tokens while its subagents
collectively consume $16{,}734$ tokens, for a system total of $29{,}873$ tokens
across $0.89$ delegated subtasks and $3.50$ subagent turns per question. Adding
skill routing (B2) raises the orchestrator window to $15{,}524$ tokens and the
subagent context to $19{,}071$ tokens, giving a system total of $34{,}595$
tokens, at a comparable interaction footprint of $0.86$ subtasks and $3.41$
subagent turns. In both configurations the subagents account for the majority
of the consumed tokens (roughly $55\%$ of the system total), yet this cost is
confined to short-lived, context-isolated windows: only the structured
execution report is returned to the orchestrator, so the main-agent window
never grows to absorb the intermediate tool outputs and images that the
subagents process.

We explicitly acknowledge that this orchestrated, delegate-and-isolate design
increases the total token consumption relative to a single-agent baseline. We
regard this overhead as a worthwhile trade-off: it buys consistent,
across-the-board accuracy gains on every benchmark we evaluate, while keeping
the context that any single model must attend to bounded. The additional tokens
are spent in disposable subagent contexts rather than accumulating in the
orchestrator, so the extra cost does not translate into an ever-growing
main-agent window and the performance improvements are obtained without
sacrificing the context efficiency of the controlling model.

\section{Skill Construction Prompts}
\label{sup:skill-prompts}

We expose the principal prompts used for trajectory-guided induction and
rollout-reflection refinement. Inputs are normalized into operation-level
summaries, with dataset names, sample identifiers, and target answers removed.
Retry-only format-repair messages are omitted. Local skill outputs may be
visual or symbolic artifacts used inside a subagent, whereas the cross-agent
handoff follows the compact \texttt{FOUND}/\texttt{NOT\_FOUND}/\texttt{UNCERTAIN}
report contract. When supported by the harness, at most one final evidence
image is retained in the image registry for later subagent use; it is not
copied into the orchestrator's textual context. Intermediate crops, code, and
reasoning remain local.

Stage~0 trajectories are generated by tool-augmented Qwen3.5-397B-A17B;
Stage~1 uses an advanced proprietary model for skill induction and
materialization; and Stage~2 uses Qwen3.5-9B for rollout execution and
Qwen3.5-397B-A17B for reflection and refinement. We use full Qwen model names
throughout and refer to the proprietary model by its Stage~1 role.

\begin{promptbox}{Skill-Construction Prompt 1: Open-Vocabulary Workflow Discovery}
\begin{lstlisting}[style=promptstyle]
SYSTEM
You induce reusable, benchmark-agnostic visual workflow skills from normalized tool-integrated trajectories. Each skill must capture a recurring evidence-gathering need, its applicability boundary, a bounded workflow, verification, stopping and recovery rules, and a compact handoff contract. Generalize task-specific entities, coordinates, and answers. Do not mention datasets, benchmark names, sample identifiers, or held-out evaluations. Return valid JSON only.

USER
Discover at most {max_candidates} candidates from the trajectory summaries below. Do not define a skill as a primitive operation such as crop or rotate; a skill must organize operations into a reusable workflow. Use lowercase benchmark-agnostic names.

Intermediate reasoning, code, and temporary crops remain local. The textual handoff uses status in {FOUND, NOT_FOUND, UNCERTAIN}, a concise answer, and brief evidence text. At most one final evidence image may additionally be retained by the harness.

Return:
{"candidates":[{
  "name":"...",
  "description":"...",
  "triggers":["..."],
  "not_for":["..."],
  "inputs":["..."],
  "local_outputs":["..."],
  "workflow":["..."],
  "tool_strategy":["..."],
  "verification":["..."],
  "stopping_conditions":["..."],
  "failure_recovery":["..."],
  "component_opportunities":["..."],
  "support":["short generalized evidence"]
}]}

Normalized trajectory summaries:
{trajectory_summaries}
\end{lstlisting}
\end{promptbox}

Consolidation and per-skill materialization are separate model calls; they are
combined in Skill-Construction Prompt~2 below only to save space.

\begin{promptbox}{Skill-Construction Prompt 2: Consolidation and Materialization}
\begin{lstlisting}[style=promptstyle]
PHASE A -- CONSOLIDATE
Merge the locally discovered candidates into a compact library of {min_skills} to {max_skills} skills. Merge near duplicates, split candidates that combine unrelated evidence needs, preserve mutually distinct applicability boundaries, and keep enough operational detail to materialize each skill. Return the candidate schema from Skill-Construction Prompt 1 for every consolidated skill and list its merged source candidates.

Local candidates:
{local_candidates}

PHASE B -- MATERIALIZE ONE SKILL
Write one complete benchmark-agnostic SKILL.md from the supplied specification. Return only the file.

Include YAML frontmatter with:
name, description, version, domain_tags, tools, inputs, outputs, triggers.

The body must semantically specify:
- when to use and when not to use the skill;
- an ordered, bounded workflow;
- tool, code, and validated-component strategies;
- verification and stopping conditions;
- the compact output contract and bounded failure recovery.

Section titles may vary, but every semantic block above must be present. Local outputs may include images, counts, boxes, transformed views, or other artifacts used inside the subagent. Cross-agent text must preserve one of:
final: FOUND | answer: <observation> | evidence: <visual reason>
final: NOT_FOUND | answer: not found | evidence: <searched regions or strategy>
final: UNCERTAIN | answer: <best observation or unknown> | evidence: <why evidence is insufficient>

Use only available tools and validated component signatures. Do not include dataset-specific examples, copied answers, unavailable APIs, empty outputs, or instructions to delegate another subtask.

Skill specification:
{consolidated_skill_spec}

Available component signatures:
{component_signatures}
\end{lstlisting}
\end{promptbox}

\begin{promptbox}{Skill-Construction Prompt 3: Rollout-Reflection Skill Revision}
\begin{lstlisting}[style=promptstyle]
SYSTEM
You refine an existing skill from aggregated contrasts between successful and failed rollouts generated by frozen runtime policies. Successful rollouts may contribute reusable procedures. Failed rollouts provide diagnostic constraints for verification, recovery, and stopping, but must not be copied as procedures. Preserve the skill's applicability boundary and return one complete SKILL.md.

USER
Revise {skill_name} using the current skill, available component signatures, and the aggregated rollout summary. Each update contains four independent rollouts for each of eight sampled items (32 trajectories). The summary includes outcome buckets (correct, completed_but_wrong, not_found, uncertain_evidence, tool_error, routing_error, and format_error), status_counts, skill_calls, wrong_by_skill, tool_call_error_counts, failure_diagnosis_counts, code_pattern_counts, representative_successes, and representative_failures.

Requirements:
1. Preserve the skill name, metadata schema, applicability boundary, and FOUND / NOT_FOUND / UNCERTAIN report contract.
2. Strengthen verification for recurring completed-but-wrong cases.
3. For recurring NOT_FOUND or UNCERTAIN cases, add at most one bounded recovery path and an explicit stopping rule.
4. Replace repeated ad hoc tool loops with an available validated helper when one applies.
5. Treat routing failures as evidence for META_SKILL revision rather than broadening an unrelated skill.
6. Do not invent component APIs, generate unavailable helper code, copy task-specific answers, or instruct the subagent to delegate.

Current skill:
{current_skill}

Available component signatures:
{component_signatures}

Skill-conditioned rollout reflection:
{skill_conditioned_reflection}

Return only the complete revised SKILL.md.
\end{lstlisting}
\end{promptbox}

\begin{promptbox}{Skill-Construction Prompt 4: Gated Missing-Skill Proposal}
\begin{lstlisting}[style=promptstyle]
The recurring-gap gate has been satisfied: the same uncovered workflow appears in at least max(4, ceil(0.10 * step_rollouts)) observations with representative examples. Decide whether the current library lacks one narrow, reusable evidence-gathering workflow. At most one new skill may be added in this update, and the total library budget is 16 skills.

Return an empty list if an existing skill covers the workflow, the evidence is weak, or the main issue is routing, missing delegation, or direct-answer behavior. Otherwise, propose at most one benchmark-agnostic skill with explicit triggers, Not-For boundaries, workflow, verification, stopping, recovery, output contract, and compatible component opportunities. Do not copy task labels or answers, and do not invent tools or APIs.

Existing skill summaries:
{skill_summaries}

Recurring-gap reflection:
{gap_reflection}

Return the candidate schema from Skill-Construction Prompt 1:
{"new_skills":[]}
\end{lstlisting}
\end{promptbox}

\begin{promptbox}{Skill-Construction Prompt 5: META\_SKILL Routing Revision}
\begin{lstlisting}[style=promptstyle]
Revise the compact META_SKILL routing guide from the current skill summaries and aggregated routing outcomes.

Requirements:
1. Keep skill boundaries distinct; narrow overused routes and clarify underused but successful routes.
2. Recommend direct answering only when no localization, crop or zoom, counting, text or detail reading, spatial comparison, transformation, or verification is needed.
3. Every delegation must select one existing skill; use none only when no listed skill applies.
4. Preserve the subtask contract and evidence-review rules.
5. Do not invent skills or component APIs.

Current META_SKILL:
{current_meta_skill}

Current skill summaries:
{skill_summaries}

Aggregated routing reflection:
{global_reflection}

Return only the revised META_SKILL.md.
\end{lstlisting}
\end{promptbox}

\noindent\textbf{Validation and selection.}
Generated artifacts are not admitted directly. We apply deterministic checks
for schema validity, name collisions, benchmark leakage, scope, report
protocol, component availability, and Python syntax. The meta routing guide is
also checked against the concrete library. A candidate library is retained only
after a complete development-set evaluation. Ordinary revisions must not reduce
the development score; candidates that add a skill must also satisfy the
configured improvement margin. Incomplete evaluations and rejected updates are
rolled back. Held-out benchmark results are used only after the library is
frozen and never enter the prompts or acceptance decision. The frozen runtime
library contains ten skills and thirteen validated visual-processing component
modules.

\section{Prompt Design, Skill Specifications, and End-to-End Trajectories}
\label{app:prompt-and-examples}

\subsection{Prompt Design}
\label{sup:prompts}

This section lists the full system prompts used by the two roles in
SAGE. The orchestrator prompt governs the high-level control loop:
it decides whether to answer directly or to delegate, routes a skill to
each delegated subtask, and reviews the returned evidence. The subagent
prompt governs localized tool-integrated execution inside an isolated
context. Both prompts are assembled from reusable blocks; we present the
skill-enabled variant used in all main experiments, since the no-skill
variant is identical except that the skill catalog, meta-skill guide, and
per-call \texttt{skill} field are removed.

\noindent \textbf{Orchestrator Prompt.} The orchestrator system prompt
(Agent Prompt~1) frames the direct-answer versus delegation decision, embeds
the retrieved skill catalog and the meta-skill routing guide, and enforces
a strict single-action output format---exactly one \texttt{delegate\_agent}
tool call (carrying an \texttt{instruction} and a routed \texttt{skill}) or
one final \texttt{<answer>}. Its delegation and review rules instruct the
orchestrator to treat every subagent report as a candidate observation
rather than ground truth, to re-delegate when evidence is weak or only
\texttt{NOT\_FOUND}/\texttt{UNCERTAIN}, and to always commit to one original
option on multiple-choice tasks. In the placeholders below,
\texttt{\{skill\_catalog\}} is filled with the on-demand skill listing,
\texttt{\{meta\_skill\}} with the routing guide, and
\texttt{\{format\_lock\}} with the format specification. After each
delegated subtask completes, the review message (Agent Prompt~2) is appended
to the orchestrator history to trigger evidence verification before the
next action.

\begin{promptbox}{Agent Prompt 1: Skill-Enabled Orchestrator System Prompt}
\begin{lstlisting}[style=promptstyle]
You are a visual task orchestrator. Decide whether to answer directly or delegate focused subtasks to a SubAgent that can inspect the image with tools. Direct answers are allowed only when the answer is clear from the full image and no localization, crop/zoom, counting, text/detail reading, spatial comparison, or verification would likely improve reliability.

# AVAILABLE SKILLS
Use the META_SKILL guide to decide whether to answer directly or delegate, and to choose the skill for each delegated subtask. Every delegate_agent call must include arguments.skill. Use "none" only when no listed skill applies.

{skill_catalog}

To assign a skill, add "skill": "<skill_name>" inside arguments. Do not omit the "skill" field.

{meta_skill}

{format_lock}

# DELEGATION RULES
- When in doubt, delegate one focused evidence-seeking subtask before answering.
- Prefer delegation when the answer needs localization, crop/read evidence, counting, fine attribute checks, text/detail reading, spatial comparison, or visual verification. Direct answers are for genuinely obvious full-image cases.
- Use exactly one <tool_call> per response; after reviewing the result, you may delegate another subtask.
- Add `arguments.context` only when prior SubAgent evidence is needed. Keep it short; do not copy the full history.
- Keep each subtask focused and evidence-seeking. Ask for the observation you need, not for the full original answer.
- Preserve the original question, answer options, and relationship words. Do not collapse choices such as left/right/front/behind.
- If a likely region is visible, name that region or landmark. If the target is not localized, ask for a simple scan first; use exhaustive search only after a targeted attempt fails.
- For spatial relations, ask the SubAgent to identify both targets and compare the requested relation dimension in the image frame. Ask for a shared crop, approximate boxes/centers, or concise location anchors when the objects are small, close, or easy to confuse.
- For small text, numbers, colors, counts, or fine attributes, ask for crop/zoom evidence and comparison against the original options.

# REVIEW RULES
- Treat SubAgent outputs as candidate observations, not ground truth. Accept a FOUND report only when its evidence identifies the requested target(s), gives a visual cue or location anchor, covers the requested answer dimension, and maps cleanly to one original option or answer text.
- For spatial tasks, a reliable FOUND report must name both compared targets and the relation dimension being compared. If it only says "left", "right", "above", "below", "closer", or similar without target anchors or visual evidence, treat it as weak and verify before final answer.
- Treat NOT_FOUND and UNCERTAIN as search outcomes, not answer content. They are not proof that the target is absent and must never be copied into the final answer unless they are explicit original choices.
- If evidence is missing, off-target, contradictory, underspecified, or only NOT_FOUND/UNCERTAIN after a weak or narrow search, delegate one better verification subtask with a clearer region, crop, comparison, search strategy, or model when a useful verification remains.
- If repeated broad searches still yield only UNCERTAIN evidence, stop searching and answer the original question from the original image, original choices, and any weak signals. For multiple-choice tasks, still choose one original option letter or option text; do not output "not found", "unknown", "uncertain", "none", or diagnostic text unless it is an explicit original choice.
- Do not blindly copy the SubAgent. Use its visual observation as evidence, then check target identity, answer dimension, and option consistency yourself. On the final turn, combine verified observations with your own direct reasoning from the original image/question.
- For multiple-choice tasks, the final answer must be one of the original choices even when the evidence status is UNCERTAIN. Do not output free-form uncertainty, absence, or diagnostic text unless it is one of the choices.
- Do NOT output plain JSON without <tool_call> tags. Do NOT output plain text without tags.
\end{lstlisting}
\end{promptbox}

\begin{promptbox}{Agent Prompt 2: Orchestrator Format Lock and Post-Delegation Review}
\begin{lstlisting}[style=promptstyle]
# FORMAT LOCK

Your next message must be exactly one of:

<tool_call>{"call_id":"call_001","tool_name":"delegate_agent","arguments":{"instruction":"...","skill":"region_crop_read"}}</tool_call>

or

<answer>...</answer>

Rules:
- The first character after <tool_call> must be {.
- The last character before </tool_call> must be }.
- Do not output plain JSON, markdown, analysis text, multiple tool calls, or tool_call plus answer.
- Put "skill" inside arguments on every delegate_agent call. The example skill is illustrative; replace it with the selected listed skill, or "none" only when no listed skill applies. Add context only when prior SubAgent evidence is needed.
- When answering, answer the user's original question exactly as requested. For multiple-choice questions, <answer> must contain one option letter or option text from the choices. Do not answer with unrelated text such as "not found", "none", or "not enough evidence" unless that is an explicit choice.

# REVIEW MESSAGE (appended after each SubAgent report)
<tool_response>
{subtask_results}
</tool_response>

Review the SubAgent report as a candidate observation, not ground truth.
- A FOUND report is reliable only when it identifies the requested target(s), gives a visual cue or location anchor, covers the requested answer dimension, and maps cleanly to one original option or answer text.
- For spatial tasks, require both compared targets plus the relation dimension. A bare relation such as "left", "right", "above", "below", or "closer" without target anchors is weak evidence, not a verified answer.
- NOT_FOUND and UNCERTAIN are search outcomes, not final answers. They are weak negative evidence, not proof that the target is absent, and must not be copied into <answer> unless they are explicit original choices.
- If evidence is missing, off-target, contradictory, failed, underspecified, or only NOT_FOUND/UNCERTAIN after a weak or narrow search, delegate one clearer verification subtask with a different region, crop, comparison, search strategy, or model when another useful verification remains.
- If repeated broad searches still yield only UNCERTAIN evidence, stop searching and make the best final decision from the original image/question, the original choices, and any weak signals.
- If this is the final decision, combine reliable SubAgent observations with your own direct reasoning and answer in the user's required format.
- Before emitting <answer>, run an answer-validity check: the answer must be non-empty, answer the original question, and contain a concrete value.
\end{lstlisting}
\end{promptbox}

\noindent \textbf{SubAgent Prompt.} The subagent prompt is assembled
dynamically from a base persona, a tool section (present when the code
interpreter is available), an optional pre-installed-component section, the
routed skill guide, a final-answer contract, and a format lock. Prompt
Agent Prompt~3 shows the base, tool, component, and skill blocks; the routed skill's
\texttt{SKILL.md} content is spliced into the \texttt{\{skill\_content\}}
placeholder, and the mounted component modules are listed in
\texttt{\{component\_list\}}. Agent Prompt~4 shows the final-answer contract,
format lock, and workflow that constrain the subagent to a single
\texttt{code\_interpreter} call per turn and to the compact
\texttt{FOUND}/\texttt{NOT\_FOUND}/\texttt{UNCERTAIN} report format that the
orchestrator consumes.

\begin{promptbox}{Agent Prompt 3: Subagent Base, Tool, Component, and Skill Blocks}
\begin{lstlisting}[style=promptstyle]
You are a dynamic visual sub-agent. Solve the assigned subtask using the provided ICTS package. Intermediate images returned by tools should be treated as new visual observations.

# AVAILABLE TOOLS

You have access to the following tools:
1. **code_interpreter**: Execute Python code for image processing, analysis, and calculations.
   - The original image is pre-loaded as variable `image` (PIL.Image).
   - You have access to: PIL, numpy, math, matplotlib, and standard Python libraries.
   - Use `plt.show()` or `image.save("result.png")` to display results.
   - ALWAYS add `import matplotlib.pyplot as plt` before using plt.
   - If you manually crop with PIL, convert 0-1000 coordinates first: `px = x / 1000 * width`, `py = y / 1000 * height`. Prefer helper functions that already handle normalized boxes.

# CRITICAL: PIL Image objects
- Component functions (zoom_and_show, crop_and_enlarge, etc.) return **PIL Image objects**, NOT text or dicts.
- `print(result)` shows `<PIL.Image.Image ...>`, NOT the text content. You must LOOK at the displayed image.
- Do NOT call: `image.gettext()`, `image.get_text()`, `image.description`, `image.bbox`, `image['key']` -- these do NOT exist.
- Do NOT write: `if 'text' in result` or `result['answer']` -- PIL Images are not dicts or strings.
- To read text: call a zoom/crop function, then VISUALLY read the displayed output image yourself.

# PRE-INSTALLED MODULES
The following public component modules are available for import in your code:
{component_list}

Prefer these public component functions for crop, grid scan, coordinate comparison, and depth estimation. Write custom Python only when no component fits the assigned subtask. Keep tool calls short.

# SKILL GUIDE
Follow the workflow below to solve this task. Use it as your primary strategy.
---
{skill_content}
---
\end{lstlisting}
\end{promptbox}

\begin{promptbox}{Agent Prompt 4: Subagent Answer Contract, Format Lock, and Workflow}
\begin{lstlisting}[style=promptstyle]
# FINAL ANSWER CONTRACT

Use exactly one of these compact final formats unless the delegated task explicitly asks for a bare string:

`final: FOUND | answer: <short observation> | evidence: <one short visual reason>`
`final: NOT_FOUND | answer: not found | evidence: searched <specific regions or strategy>`
`final: UNCERTAIN | answer: <best visible observation or unknown> | evidence: <why evidence is insufficient>`

- `answer` is the result for the delegated subtask, not the full original-question answer.
- Do not choose A/B/C/D or answer the full original question unless the delegated instruction explicitly asks you to map your observation to the original choices.
- If original options are present in Context, use them only to preserve target names, constraints, and wording. Return observed colors, counts, text, objects, or relations, not option letters.
- For FOUND, `evidence` must name the observed target and the visual cue used for this subtask result.
- Use NOT_FOUND only after a real search, and state where you searched.
- Use UNCERTAIN when the target may be present but the crop/search is ambiguous, too small, off-target, or incomplete.
- For spatial tasks, state the compared targets and their image-frame relationship.
- Do not return an empty answer.

# FORMAT LOCK

Your next message must be exactly one of:

<tool_call>{"name":"code_interpreter","arguments":{"code":"from components.text_reader import zoom_and_show; enlarged = zoom_and_show(image, (100, 100, 900, 900))"}}</tool_call>

or

<answer>final: FOUND | answer: ... | evidence: ...</answer>

Rules:
- Do not output anything outside these tags.
- Do not output plain JSON, markdown fences, <code>, <code_interpreter>, plain Python, multiple tool calls, or tool_call plus answer.
- The content inside <tool_call> must be one valid JSON object with keys "name" and "arguments"; no trailing commas.
- The only allowed tool name is "code_interpreter".
- Prefer short one-line public component calls such as zoom_and_show, grid_scan_with_bboxes, crop_bbox, or crop_relation_region.
- arguments.code must be a JSON string. Keep it one line when possible; if multiline code is unavoidable, escape every Python newline as \n.
- For final answers, use the fixed contract: final: FOUND, final: NOT_FOUND, or final: UNCERTAIN. Include non-empty answer and evidence fields.

# WORKFLOW
1. Observe the image and task instruction.
2. If a Skill Guide is provided above, its required workflow is binding: follow the skill's DECIDE FIRST / REQUIRED WORKFLOW / stopping conditions. Use <answer> immediately only when the skill's direct-answer conditions are all satisfied.
3. If no Skill Guide, decide: crop/zoom/compute needed -> code_interpreter; obvious answer -> <answer>.
4. After each tool call, observe the output image, then decide next step.
5. If the result is wrong or irrelevant, change strategy. Do NOT repeat similar code.
6. Before final answer, check that it answers only the delegated task.
\end{lstlisting}
\end{promptbox}

\subsection{Skill Specifications and End-to-End Trajectories}
\label{app:qualitative_cases}
\label{sup:skills}

\subsubsection{Representative Skill Specifications}

Each skill in our library is a versioned \texttt{SKILL.md} artifact with
machine-readable YAML front matter and a procedural Markdown body. The front
matter declares the routing descriptor (\texttt{name}, \texttt{description},
\texttt{domain\_tags}, and \texttt{triggers}), version, tools, inputs, and
outputs. These descriptors are summarized in the compact \texttt{META\_SKILL}
guide used by the orchestrator. The body specifies the applicability boundary,
a bounded workflow, tool and component usage, verification, stopping and
recovery rules, and the compact report contract. After routing, the selected
\texttt{SKILL.md} body is spliced into the subagent prompt (the
\texttt{\{skill\_content\}} placeholder in Agent Prompt~3).

We provide four representative skill specifications that span the main visual operations in
our library: \texttt{region\_crop\_read} (crop-and-read for text and fine
detail), \texttt{image\_transform} (detecting and reversing rotation, flip,
or mirror), \texttt{object\_counting} (systematic counting with a
direct-answer shortcut), and \texttt{spatial\_reasoning} (relative-position
and depth comparison), together with selected associated component
implementations.
The remaining skills (\texttt{object\_locator},
\texttt{color\_identification}, \texttt{math\_reasoning},
\texttt{maze\_solver}, \texttt{spot\_difference},
\texttt{visual\_arrangement}) follow the same representation, yielding ten
skills in total, and are omitted for space.

\subsubsection{Region Crop \& Read}

\texttt{region\_crop\_read} is the most frequently routed skill. It crops
and enlarges a target region so the subagent can \emph{visually} read text
or fine details---the component functions do not perform OCR, they prepare
the image for the model to read. Its workflow emphasizes reading the exact
visible token, handling paragraph/line boundaries, and re-estimating
coordinates after any orientation change. The full skill document is shown
in Skill Specification~1, and its two component modules
(\texttt{text\_reader.py}, \texttt{smart\_crop.py}) in Component
Implementations~1 and~2.

\begin{promptbox}{Skill Specification 1: region\_crop\_read (SKILL.md)}
\begin{lstlisting}[style=promptstyle]
---
name: region_crop_read
description: |
  Crop and enlarge image regions so you can visually read text or fine details.
  These tools do NOT perform OCR -- they prepare the image for YOU to read.
  Always use the original `image` variable, never a previous crop.
version: 2.4.0
domain_tags: [ocr, text_reading, crop, zoom, detail, coordinate, label, sign, number, word, letter, transcribe, line, paragraph, token]
tools: [code_interpreter]
inputs:
  - image: "PIL.Image - the source image"
  - target: "str - what to find: coordinates, description, or region name"
outputs:
  - enlarged_image: "PIL.Image - the enlarged crop for you to visually read"
triggers:
  - "read the text"
  - "what does the sign say"
  - "what is written on"
  - "read the label"
  - "what number is displayed"
  - "read the number"
  - "read the title"
  - "identify the word"
  - "zoom into the region"
  - "text located at"
  - "bounding box"
  - "license plate"
  - "transcribe the line"
  - "transcribe the paragraph"
  - "full text"
  - "line beginning with"
  - "paragraph starts with"
  - "shortest word"
  - "longest word"
---

# Region Crop & Read (v2.4)

## When to Use
- Task patterns: Reading text, labels, signs, numbers, license plates, watermarks, small print
- Visual signals: Small text, distant details, high-resolution images with localized information

## HOW THIS WORKS
The component functions crop and enlarge a region, then display it.
They do NOT return text -- they return an enlarged PIL Image object.
YOU read the text visually from the displayed output image, then report it in <answer>.

## CRITICAL RULES
1. Use a consistent source image. Normally use `image` (the original). If you create a restored/transformed image (e.g., `rotated`, `restored`), use that for all later crops and estimate coordinates on that view. NEVER pass a previous crop or enlarged result.
2. After calling a function, look at the output image and read the text yourself. `print(result)` shows <PIL.Image...>, not text.
3. If the text is unclear, adjust coordinates and call again with a tighter or shifted bbox.
4. Always import matplotlib if you write manual code: import matplotlib.pyplot as plt
5. Do not answer from memory or generic context. Only report text visible in the enlarged crop.
6. Preserve exact visible text. Keep casing, accents, singular/plural form, punctuation, and digits. Do not normalize, translate, or "correct" text.

## Strategy
1. Estimate where the text is in 0-1000 coordinates
2. Zoom: Call zoom_and_show(image, bbox) -- crops + auto-enlarges + displays
3. Read: Look at the displayed enlarged image and read the text
4. Retry if needed: adjust bbox and call again (max 3 attempts)

## REQUIRED WORKFLOW
1. If target location is known, crop and enlarge it before answering.
2. If target location is unknown, first use a broad crop/grid scan or request/location context; do not guess text from scene semantics.
3. If the task refers to "the paragraph that starts with X" or "the line/bullet that starts with X", locate the exact start phrase X first. Isolate that unit only. A nearby line containing X later is not valid. Stop before the next bullet, heading, line item, or paragraph.
4. If you rotate/flip/mirror the image to make text readable, do not switch back to `image` for the next crop. Crop from the transformed variable and choose coordinates in that transformed orientation.
5. For full-text requests, transcribe the complete visible span from the requested start phrase through the natural boundary. Include continuation lines in the same paragraph, label, address block, or caption.
6. For shortest/longest word or token questions, first transcribe the full target line, then choose from the visible tokens on that line. Count numeric tokens as tokens unless the prompt explicitly says alphabetic words only.
7. For close answer options, zoom the exact discriminative substring or detail.
8. Only answer text/details that are visible in the enlarged output.

**Stopping conditions**:
- Text/detail is readable enough -> return `final: FOUND` with the visible text/detail and a concise crop cue. If option mapping is explicitly requested, return the matching option text/letter in `answer`.
- Text/detail remains unreadable after distinct crops -> return `final: UNCERTAIN` with the best visible substring or `unreadable`; do not invent.

## Ambiguous Text Protocol
- If two options differ by a suffix or one character (e.g., "frankfurt" vs "frankfurter"), zoom tighter on the word ending before answering.
- Read character by character for the disputed segment.
- If the visible text is incomplete, return the visible substring plus uncertainty, not an unrelated option letter.

## Tool Templates
- Canonical one-line tool call (fastest/safest format):
  <tool_call>{"name":"code_interpreter","arguments":{"code":"from components.text_reader import zoom_and_show; enlarged = zoom_and_show(image, (100, 100, 900, 900))"}}</tool_call>
- Quick zoom (when you know approximate location):
  from components.text_reader import zoom_and_show
  enlarged = zoom_and_show(image, (x1, y1, x2, y2))
- Two-stage zoom (when unsure about exact location):
  from components.text_reader import two_stage_zoom
  enlarged = two_stage_zoom(image, (x1, y1, x2, y2))
- Manual crop + enlarge (full control):
  from components.smart_crop import crop_and_enlarge
  enlarged = crop_and_enlarge(image, (x1, y1, x2, y2), margin=0.05)

## Watch Out For
- Return values are PIL Images, not text. You must visually read the displayed image.
- Do NOT call image.gettext(), image['key'], image.description -- these do not exist on PIL Images.
- Do NOT chain crops: zoom_and_show(enlarged, ...) is WRONG. Use zoom_and_show(image, ...), or zoom_and_show(restored, ...) after an orientation transform.
- Do not invent text. If still unreadable after 3 distinct attempts, return the best visible substring or `unreadable`.
- For count-in-text questions, count only inside the requested text span.
- Do not substitute uppercase/plural/corrected spelling for what is visible. Return the exact visible form, including accents such as `e-acute`.
- After orientation recovery, re-estimate the bbox on the displayed transformed image before cropping.
- If the first crop misses the target, shift your bbox estimate significantly (not just +/-10 units) and try again.
- For very small text (license plates, tiny labels): the auto-enlarge will use 10x factor.
- Read character by character for ambiguous text (0 vs O, 1 vs l, V vs U).
\end{lstlisting}
\end{promptbox}

\begin{promptbox}{Component Implementation 1: region\_crop\_read/text\_reader.py}
\begin{lstlisting}[style=promptstyle]
"""Crop, enlarge, and display image regions for visual text reading.

These functions do NOT perform OCR -- they crop and enlarge regions so that
YOU (the model) can visually read the text from the displayed image.
All coordinates use the 0-1000 normalized coordinate convention.
"""

from PIL import Image
from typing import Tuple
import matplotlib.pyplot as plt
import numpy as np

MAX_TOOL_OUTPUT_PIXELS = 2_000_000
MAX_FIGURE_WIDTH_INCH = 20
MAX_FIGURE_HEIGHT_INCH = 20


def _fit_size_to_pixel_budget(width, height, max_pixels=MAX_TOOL_OUTPUT_PIXELS):
    if width * height <= max_pixels:
        return width, height, 1.0
    scale = (max_pixels / (width * height)) ** 0.5
    return max(1, int(width * scale)), max(1, int(height * scale)), scale


def _show(img, title=""):
    if img.width * img.height > MAX_TOOL_OUTPUT_PIXELS:
        new_w, new_h, _ = _fit_size_to_pixel_budget(img.width, img.height)
        img = img.resize((new_w, new_h), Image.LANCZOS)
    fig_w = min(MAX_FIGURE_WIDTH_INCH, max(4, img.width / 100))
    fig_h = min(MAX_FIGURE_HEIGHT_INCH, max(3, img.height / 100))
    plt.figure(figsize=(fig_w, fig_h))
    plt.imshow(img); plt.axis('off')
    if title:
        plt.title(title, fontsize=10)
    plt.tight_layout(); plt.show(); plt.close()


def _to_pixels(image, x1, y1, x2, y2):
    w, h = image.size
    return int(x1/1000*w), int(y1/1000*h), int(x2/1000*w), int(y2/1000*h)


def _to_norm(image, px1, py1, px2, py2):
    w, h = image.size
    return round(px1/w*1000), round(py1/h*1000), round(px2/w*1000), round(py2/h*1000)


def _get_enlarge_factor(crop):
    min_dim = min(crop.width, crop.height)
    if min_dim < 400:  return 10
    elif min_dim < 600:  return 5
    elif min_dim < 1000: return 3
    else: return 2


def _text_likelihood(crop):
    arr = np.asarray(crop.convert("L"), dtype=np.float32)
    if arr.size == 0:
        return ("low", 0.0, 0.0)
    contrast = float(arr.std())
    gx = float(np.abs(np.diff(arr, axis=1)).mean()) if arr.shape[1] > 1 else 0.0
    gy = float(np.abs(np.diff(arr, axis=0)).mean()) if arr.shape[0] > 1 else 0.0
    edge_strength = (gx + gy) / 2.0
    if contrast < 12 or edge_strength < 6:    level = "low"
    elif contrast < 22 or edge_strength < 11: level = "medium"
    else:                                     level = "high"
    return (level, contrast, edge_strength)


def zoom_and_show(image, bbox, margin=0.05):
    """Crop a region from the ORIGINAL image, auto-enlarge, and display it.
    Does NOT return text -- returns the enlarged image for you to read."""
    x1, y1, x2, y2 = bbox
    bw, bh = x2 - x1, y2 - y1
    mx, my = bw * margin, bh * margin
    nx1 = max(0, x1 - mx); ny1 = max(0, y1 - my)
    nx2 = min(1000, x2 + mx); ny2 = min(1000, y2 + my)
    px1, py1, px2, py2 = _to_pixels(image, nx1, ny1, nx2, ny2)
    crop = image.crop((px1, py1, px2, py2))
    if crop.width < 1 or crop.height < 1:
        print("Invalid crop region, returning original"); return image
    rnx1, rny1, rnx2, rny2 = _to_norm(image, px1, py1, px2, py2)
    print(f"Cropped [{rnx1},{rny1},{rnx2},{rny2}], size: {crop.size}")
    likelihood, contrast, edge_strength = _text_likelihood(crop)
    print(f"Text-likelihood: {likelihood} (contrast={contrast:.1f}, edge={edge_strength:.1f})")
    factor = _get_enlarge_factor(crop)
    new_w, new_h = crop.width * factor, crop.height * factor
    new_w, new_h, scale = _fit_size_to_pixel_budget(new_w, new_h)
    enlarged = crop.resize((new_w, new_h), Image.LANCZOS)
    print(f"Enlarged {factor}x: {crop.size} -> {enlarged.size}")
    _show(enlarged, f"Enlarged [{rnx1},{rny1},{rnx2},{rny2}]")
    return enlarged


def two_stage_zoom(image, bbox):
    """Two-stage crop: broad (30% margin) then tight (5% margin) + enlarge.
    Use when you're not sure about exact coordinates."""
    x1, y1, x2, y2 = bbox
    bw, bh = x2 - x1, y2 - y1
    mx1, my1 = bw * 0.3, bh * 0.3
    bx1 = max(0, x1 - mx1); by1 = max(0, y1 - my1)
    bx2 = min(1000, x2 + mx1); by2 = min(1000, y2 + my1)
    bpx1, bpy1, bpx2, bpy2 = _to_pixels(image, bx1, by1, bx2, by2)
    broad = image.crop((bpx1, bpy1, bpx2, bpy2))
    bnx1, bny1, bnx2, bny2 = _to_norm(image, bpx1, bpy1, bpx2, bpy2)
    print(f"Broad crop [{bnx1},{bny1},{bnx2},{bny2}], size: {broad.size}")
    _show(broad, f"Broad [{bnx1},{bny1},{bnx2},{bny2}]")
    return zoom_and_show(image, bbox, margin=0.05)
\end{lstlisting}
\end{promptbox}

\begin{promptbox}{Component Implementation 2: region\_crop\_read/smart\_crop.py}
\begin{lstlisting}[style=promptstyle]
"""Smart cropping with mandatory size-adaptive enlargement.

All functions return PIL.Image objects, NOT text. Always pass the ORIGINAL
`image` variable, never a previous crop. Coordinates use 0-1000 system.
"""

from PIL import Image
from typing import Tuple
import matplotlib.pyplot as plt

MAX_TOOL_OUTPUT_PIXELS = 2_000_000
MAX_FIGURE_WIDTH_INCH = 20
MAX_FIGURE_HEIGHT_INCH = 20


def _fit_size_to_pixel_budget(width, height, max_pixels=MAX_TOOL_OUTPUT_PIXELS):
    if width * height <= max_pixels:
        return width, height, 1.0
    scale = (max_pixels / (width * height)) ** 0.5
    return max(1, int(width * scale)), max(1, int(height * scale)), scale


def _show(img, title=""):
    if img.width * img.height > MAX_TOOL_OUTPUT_PIXELS:
        new_w, new_h = _fit_size_to_pixel_budget(img.width, img.height)[:2]
        img = img.resize((new_w, new_h), Image.LANCZOS)
    fig_w = min(MAX_FIGURE_WIDTH_INCH, max(4, img.width / 100))
    fig_h = min(MAX_FIGURE_HEIGHT_INCH, max(3, img.height / 100))
    plt.figure(figsize=(fig_w, fig_h))
    plt.imshow(img); plt.axis('off')
    if title:
        plt.title(title, fontsize=10)
    plt.tight_layout(); plt.show(); plt.close()


def _to_pixels(image, x1, y1, x2, y2):
    w, h = image.size
    return int(x1/1000*w), int(y1/1000*h), int(x2/1000*w), int(y2/1000*h)


def _to_norm(image, px1, py1, px2, py2):
    w, h = image.size
    return round(px1/w*1000), round(py1/h*1000), round(px2/w*1000), round(py2/h*1000)


def _get_enlarge_factor(crop):
    min_dim = min(crop.width, crop.height)
    if min_dim < 400:  return 10
    elif min_dim < 600:  return 5
    elif min_dim < 1000: return 3
    else: return 2


def auto_enlarge(crop, min_factor=2):
    """Enlarge a crop using size-adaptive factor. Always enlarges."""
    factor = max(min_factor, _get_enlarge_factor(crop))
    new_w, new_h = crop.width * factor, crop.height * factor
    new_w, new_h, scale = _fit_size_to_pixel_budget(new_w, new_h)
    result = crop.resize((new_w, new_h), Image.LANCZOS)
    print(f"Enlarged {factor}x: {crop.size} -> {result.size}")
    _show(result, f"Enlarged {factor}x")
    return result


def progressive_crop(image, x1, y1, x2, y2, margin_ratio=0.25):
    """Crop a region with margin and display the result.
    `image` must be the ORIGINAL image, not a previous crop."""
    px1, py1, px2, py2 = _to_pixels(image, x1, y1, x2, y2)
    w, h = image.size
    bw, bh = px2 - px1, py2 - py1
    mx, my = int(bw * margin_ratio), int(bh * margin_ratio)
    cx1 = max(0, px1 - mx); cy1 = max(0, py1 - my)
    cx2 = min(w, px2 + mx); cy2 = min(h, py2 + my)
    crop = image.crop((cx1, cy1, cx2, cy2))
    nx1, ny1, nx2, ny2 = _to_norm(image, cx1, cy1, cx2, cy2)
    print(f"Cropped region [{nx1},{ny1},{nx2},{ny2}], size: {crop.size}")
    _show(crop, f"Crop [{nx1},{ny1},{nx2},{ny2}]")
    return crop


def crop_and_enlarge(image, bbox, margin=0.05, min_enlarge=2):
    """Crop a region, then ALWAYS enlarge it for readability.
    `image` must be the ORIGINAL image. READ the text from the returned image."""
    x1, y1, x2, y2 = bbox
    crop = progressive_crop(image, x1, y1, x2, y2, margin_ratio=margin)
    enlarged = auto_enlarge(crop, min_factor=min_enlarge)
    return enlarged


def center_size_to_bbox(cx, cy, width, height):
    """Convert (center_x, center_y, width, height) to (x1, y1, x2, y2), 0-1000."""
    return (cx - width/2, cy - height/2, cx + width/2, cy + height/2)
\end{lstlisting}
\end{promptbox}

\subsubsection{Image Transform}

\texttt{image\_transform} handles images whose text or layout appears
rotated, flipped, or mirrored. It detects the transformation, applies the
inverse to restore a readable orientation, and verifies the result before
answering. A key rule is that all later crops must be taken from the
restored image, since coordinates on the original no longer map to the same
region. The skill document is shown in Skill Specification~2 and its
components (\texttt{detect\_transform.py}, \texttt{apply\_inverse.py}) in
Component Implementations~3 and~4.

\begin{promptbox}{Skill Specification 2: image\_transform (SKILL.md)}
\begin{lstlisting}[style=promptstyle]
---
name: image_transform
description: |
  Detect and reverse image transformations (rotation, flip, mirror) to restore
  original orientation before answering visual questions. Handles single and
  compound transforms with a try-and-verify loop.
version: 1.1.0
domain_tags: [rotation, flip, mirror, orientation, transform, recovery, rotated, inverted, upside, reversed, tilted, sideways]
tools: [code_interpreter]
inputs:
  - image: "PIL.Image - the potentially transformed image"
  - question: "str - the visual question to answer after recovery"
outputs:
  - restored_image: "PIL.Image - image in original orientation"
  - transform_type: "str - detected transformation type"
triggers:
  - "text is upside down"
  - "image appears rotated"
  - "restore the orientation"
  - "labels are mirrored"
  - "chart is flipped"
  - "text reads backwards"
  - "flip the image"
  - "rotate the image"
  - "mirror the image"
  - "fix the orientation"
  - "image is inverted"
  - "image is tilted"
---

# Image Transform Recovery (v1.1)

## When to Use
- Task patterns: Questions about content where text/labels/charts appear rotated, flipped, or mirrored
- Visual signals: Upside-down text, mirrored labels, sideways layout, reversed numbers

## Strategy Overview
Detect the transformation type by analyzing text/label orientation, compare likely candidates when uncertain, apply the transform that makes text readable and non-mirrored, then verify before answering.

## Workflow
1. Detect: Examine text, numbers, or known visual patterns to identify the transformation type
2. Classify: Map to one of rotate_90, rotate_180, rotate_270, flip_horizontal, flip_vertical, or a compound transform such as rotate_180_flip_horizontal, rotate_90_flip_vertical, etc.
3. Restore: Apply the inverse transformation using PIL
4. Verify: Check that text/labels now read correctly in the restored image
5. Retry: If text still looks reversed/mirrored, try flip or compound candidates before answering
6. Answer: Analyze the restored image and answer the question

## REQUIRED WORKFLOW
1. If orientation is visibly normal, skip transform and answer using the original image.
2. If orientation is uncertain, call code_interpreter to display multiple transform candidates, not just one guessed rotation.
3. Choose the candidate whose text is upright and not mirrored/backwards. If no candidate is clearly readable, try a tighter crop on likely text areas and compare candidates there.
4. Verify the transformed image visually before answering.
5. If the task needs a later crop/read/count on the restored view, keep using the restored image variable. Do NOT crop from the original `image` with the same bbox after rotating/flipping.

**Stopping conditions**:
- Restored image is readable/aligned and text is not mirrored -> answer the original question.
- All candidate transforms still fail -> answer from the clearest available image with uncertainty; do not return an empty answer.

## Tool Templates
- Detect and restore (see components/detect_transform.py):
  from components.detect_transform import detect_transform_type
  transform = detect_transform_type(image)
- Compare candidates (preferred when text may be mirrored/flipped):
  from components.apply_inverse import show_transform_candidates
  candidates = show_transform_candidates(image)
  restored = candidates["flip_vertical"]  # example only; choose visually
- Apply inverse (see components/apply_inverse.py):
  from components.apply_inverse import apply_inverse_transform
  restored = apply_inverse_transform(image, transform_type)

## Watch Out For
- Do not hard-code rotate_180 unless the text is clearly just upside down. Mirrored/reversed text often needs a flip or rotate+flip.
- Compound transforms (rotate + flip) are common in scanned pages and reflected signs; compare candidates visually.
- Horizontal flip / mirror means left-right reversal; vertical flip means top-bottom reversal.
- Some images have no transformation; if text reads normally, skip recovery.
- image.rotate() uses counter-clockwise degrees in PIL.
- After `restored = image.rotate(180)` or any flip, re-estimate bboxes on `restored` before cropping.
\end{lstlisting}
\end{promptbox}

\begin{promptbox}{Component Implementation 3: image\_transform/detect\_transform.py}
\begin{lstlisting}[style=promptstyle]
"""Detect the type of image transformation by analyzing visual cues.
All functions print results and display images so the model can see them.
"""

from PIL import Image
import numpy as np
import matplotlib.pyplot as plt


def _show(img, title=""):
    if img.width * img.height > 2_000_000:
        scale = (2_000_000 / (img.width * img.height)) ** 0.5
        img = img.resize((max(1, int(img.width*scale)), max(1, int(img.height*scale))), Image.LANCZOS)
    plt.figure(figsize=(min(20, max(4, img.width/100)), min(20, max(3, img.height/100))))
    plt.imshow(img); plt.axis('off')
    if title:
        plt.title(title, fontsize=10)
    plt.tight_layout(); plt.show(); plt.close()


# Ordered list of transforms to try if detection is uncertain
TRANSFORM_PRIORITY = [
    "rotate_180", "flip_horizontal", "flip_vertical",
    "rotate_180_flip_horizontal", "rotate_180_flip_vertical",
    "rotate_90", "rotate_270",
    "rotate_90_flip_horizontal", "rotate_90_flip_vertical",
    "rotate_270_flip_horizontal", "rotate_270_flip_vertical",
]


def detect_transform_type(image):
    """Analyze an image to detect if it has been transformed.
    Uses edge energy distribution across quadrants as a heuristic."""
    arr = np.array(image.convert("L"))
    h, w = arr.shape
    mid_h, mid_w = h // 2, w // 2
    quadrants = {
        "top_left": arr[:mid_h, :mid_w], "top_right": arr[:mid_h, mid_w:],
        "bottom_left": arr[mid_h:, :mid_w], "bottom_right": arr[mid_h:, mid_w:],
    }
    energies = {}
    for name, q in quadrants.items():
        gx = np.diff(q.astype(float), axis=1)
        gy = np.diff(q.astype(float), axis=0)
        energies[name] = float(np.mean(gx**2) + np.mean(gy**2))
    top = energies["top_left"] + energies["top_right"]
    bottom = energies["bottom_left"] + energies["bottom_right"]
    left = energies["top_left"] + energies["bottom_left"]
    right = energies["top_right"] + energies["bottom_right"]
    print(f"Edge energy -- top: {top:.1f}, bottom: {bottom:.1f}, left: {left:.1f}, right: {right:.1f}")
    result = "none"
    if bottom > top * 1.5:
        result = "rotate_180"
    elif right > left * 2.0:
        result = "flip_horizontal"
    print(f"Detected transform: {result}")
    _show(image, f"Detected: {result}")
    return result
\end{lstlisting}
\end{promptbox}

\begin{promptbox}{Component Implementation 4: image\_transform/apply\_inverse.py}
\begin{lstlisting}[style=promptstyle]
"""Apply inverse transformations to restore original image orientation.
All functions display results so the model can see the restored image.
"""

from PIL import Image, ImageOps
import matplotlib.pyplot as plt


def _show(img, title=""):
    if img.width * img.height > 2_000_000:
        scale = (2_000_000 / (img.width * img.height)) ** 0.5
        img = img.resize((max(1, int(img.width*scale)), max(1, int(img.height*scale))), Image.LANCZOS)
    plt.figure(figsize=(min(20, max(4, img.width/100)), min(20, max(3, img.height/100))))
    plt.imshow(img); plt.axis('off')
    if title:
        plt.title(title, fontsize=10)
    plt.tight_layout(); plt.show(); plt.close()


def apply_inverse_transform(image, transform_type):
    """Apply the inverse of a detected transformation to restore the original."""
    ops = {
        "rotate_90":  lambda img: img.rotate(270, expand=True),
        "rotate_180": lambda img: img.rotate(180, expand=True),
        "rotate_270": lambda img: img.rotate(90, expand=True),
        "flip_horizontal": lambda img: ImageOps.mirror(img),
        "flip_vertical":   lambda img: ImageOps.flip(img),
        "rotate_180_flip_horizontal": lambda img: ImageOps.mirror(img).rotate(180, expand=True),
        "rotate_180_flip_vertical":   lambda img: ImageOps.flip(img).rotate(180, expand=True),
        "rotate_90_flip_horizontal":  lambda img: ImageOps.mirror(img).rotate(270, expand=True),
        "rotate_90_flip_vertical":    lambda img: ImageOps.flip(img).rotate(270, expand=True),
        "rotate_270_flip_horizontal": lambda img: ImageOps.mirror(img).rotate(90, expand=True),
        "rotate_270_flip_vertical":   lambda img: ImageOps.flip(img).rotate(90, expand=True),
        "none": lambda img: img,
    }
    fn = ops.get(transform_type)
    if fn is None:
        print(f"Unknown transform type: {transform_type}, returning original")
        return image
    result = fn(image)
    print(f"Applied inverse of '{transform_type}', result size: {result.size}")
    _show(result, f"Restored (inverse of {transform_type})")
    return result


def try_all_transforms(image):
    """Generator yielding (transform_name, restored_image) for each candidate."""
    from .detect_transform import TRANSFORM_PRIORITY
    for t in TRANSFORM_PRIORITY:
        yield t, apply_inverse_transform(image, t)


def show_transform_candidates(image):
    """Display common transform candidates in one grid and return them by name."""
    candidates = {
        "none": image,
        "rotate_90":  image.rotate(270, expand=True),
        "rotate_180": image.rotate(180, expand=True),
        "rotate_270": image.rotate(90, expand=True),
        "flip_horizontal": ImageOps.mirror(image),
        "flip_vertical":   ImageOps.flip(image),
        "rotate_180_flip_horizontal": ImageOps.mirror(image).rotate(180, expand=True),
        "rotate_180_flip_vertical":   ImageOps.flip(image).rotate(180, expand=True),
        "rotate_90_flip_horizontal":  ImageOps.mirror(image).rotate(270, expand=True),
        "rotate_90_flip_vertical":    ImageOps.flip(image).rotate(270, expand=True),
        "rotate_270_flip_horizontal": ImageOps.mirror(image).rotate(90, expand=True),
        "rotate_270_flip_vertical":   ImageOps.flip(image).rotate(90, expand=True),
    }
    fig, axes = plt.subplots(3, 4, figsize=(20, 14))
    for ax, (name, img) in zip(axes.ravel(), candidates.items()):
        ax.imshow(img); ax.set_title(name, fontsize=11); ax.axis("off")
    plt.tight_layout(); plt.show(); plt.close(fig)
    print("Displayed transform candidates. Choose the one with readable, non-mirrored text.")
    return candidates
\end{lstlisting}
\end{promptbox}

\subsubsection{Object Counting}

\texttt{object\_counting} counts instances of a target object. It first
decides whether code is needed at all: small, clearly visible counts are
answered directly, while dense, overlapping, or option-ambiguous cases
trigger focused crops or a grid scan with candidate-list deduplication. The
skill document is shown in Skill Specification~3 and its component
(\texttt{counting\_utils.py}) in Component Implementation~5.

\begin{promptbox}{Skill Specification 3: object\_counting (SKILL.md)}
\begin{lstlisting}[style=promptstyle]
---
name: object_counting
description: |
  Count instances of a specific object type. For small numbers (1-5), answer
  directly from the full image. Only use grid scanning for dense or crowded scenes.
version: 1.3.0
domain_tags: [count, counting, number, how_many, total, quantity]
tools: [code_interpreter]
inputs:
  - image: "PIL.Image - the source image"
  - target: "str - what to count"
outputs:
  - count: "int - the number of objects found"
  - confidence: "str - high/medium/low"
triggers:
  - "how many"
  - "count the"
  - "number of"
  - "total number"
  - "how much"
---

# Object Counting (v1.3)

## When to Use
- Task patterns: "How many X are there?", "Count the Y", "Total number of Z"
- Visual signals: Multiple instances of the same object type

## DECIDE FIRST: Do You Need Code?
- Objects are large and clearly countable -> Answer directly, no code needed
- Objects are small, overlapping, or >5 -> Crop or grid_scan to count accurately
- Objects are in one specific area -> Crop that area to zoom in and count
- Objects are spread across the whole image -> Grid scan for systematic counting
- Answer options differ by one (e.g., 3 vs 4) -> verify with crop/grid scan before final answer.

Direct answer pattern (no code, only when all instances are clearly visible):
<answer>final: FOUND | answer: 3 | evidence: three target objects are clearly visible in the relevant area</answer>
- Do NOT include option letters unless the delegated subtask explicitly asks you to map to the original options.

## When to Use Code
Only use code when:
- Objects are very small and hard to see in the full image
- There are many objects (>5) that are easy to lose track of
- Objects overlap or are partially hidden

## Code Strategy (when needed)
- Focused crop (preferred): Crop the specific area where objects are clustered
- Grid scan (dense scenes only): Split image into tiles for systematic counting
- For small animals/people/items, make a candidate list with locations before answering.

## REQUIRED WORKFLOW
1. Determine whether the full relevant area is visible.
2. If objects are small, overlapping, partially hidden, or options differ by one, use crop/grid scan before answering.
3. Build a candidate list with approximate locations; mark candidates if possible.
4. Deduplicate candidates across overlapping tiles before final count.

**Stopping conditions**:
- Candidate list is complete and verified -> return `final: FOUND` with the count and a concise location/candidate-list cue.
- Disputed count remains (e.g., 3 vs 4) -> inspect the disputed region once more; if still unresolved, return `final: UNCERTAIN` rather than a verified count.

## Tool Templates
- Focused crop (when objects are in one area):
  from components.grid_scan import crop_region
  from components.counting_utils import mark_positions, summarize_candidates
  zoomed = crop_region(image, cx=500, cy=600, size=400)
  candidates = [(420, 610), (500, 620), (570, 640)]
  mark_positions(image, candidates)
  summarize_candidates(candidates)
- Grid scan (only for dense/crowded scenes with >5 objects):
  from components.grid_scan import grid_scan
  tiles = grid_scan(image, grid_size=3, overlap=0.1)

## Decision Rules
- 1-5 objects visible and unambiguous -> direct `final: FOUND` is allowed with a candidate-list cue
- 5-10 objects -> focused crop on the area
- >10 objects or very small -> grid_scan
- Count systematically: left-to-right, top-to-bottom
- For partially occluded objects, include them if the object identity is clear.

## Watch Out For
- Don't over-count: cropping can make you count the same object twice
- Don't under-count: make sure you've seen the entire relevant area
- grid_scan() returns PIL Images, not numbers. You count visually.
- If uncertain, return `final: UNCERTAIN` with the best count and the visual evidence; do not mark FOUND unless the candidate list is verified.
\end{lstlisting}
\end{promptbox}

\begin{promptbox}{Component Implementation 5: object\_counting/counting\_utils.py}
\begin{lstlisting}[style=promptstyle]
"""Counting utilities for systematic object counting in images.
All coordinates use the 0-1000 normalized coordinate convention.
"""

from PIL import Image, ImageDraw
from typing import List, Tuple
import matplotlib.pyplot as plt
import math


def _show(img, title=""):
    if img.width * img.height > 2_000_000:
        scale = (2_000_000 / (img.width * img.height)) ** 0.5
        img = img.resize((max(1, int(img.width*scale)), max(1, int(img.height*scale))), Image.LANCZOS)
    plt.figure(figsize=(min(20, max(4, img.width/100)), min(20, max(3, img.height/100))))
    plt.imshow(img); plt.axis('off')
    if title:
        plt.title(title, fontsize=10)
    plt.tight_layout(); plt.show(); plt.close()


def _to_pixels(image, x, y):
    w, h = image.size
    return int(x/1000*w), int(y/1000*h)


def mark_positions(image, positions, color="red", radius=15):
    """Mark found object positions with numbered markers (0-1000 coords)."""
    vis = image.copy()
    draw = ImageDraw.Draw(vis)
    for i, (x, y) in enumerate(positions):
        px, py = _to_pixels(image, x, y)
        draw.ellipse([px-radius, py-radius, px+radius, py+radius], outline=color, width=3)
        draw.text((px+radius+2, py-radius), str(i+1), fill=color)
    print(f"Marked {len(positions)} positions")
    _show(vis, f"Counted: {len(positions)} objects")
    return vis


def _bbox_to_pixels(image, bbox):
    w, h = image.size
    x1, y1, x2, y2 = bbox
    return (int(x1/1000*w), int(y1/1000*h), int(x2/1000*w), int(y2/1000*h))


def mark_bboxes(image, boxes, color="red"):
    """Mark counted object bounding boxes with numbers."""
    vis = image.copy()
    draw = ImageDraw.Draw(vis)
    for i, bbox in enumerate(boxes):
        px = _bbox_to_pixels(image, bbox)
        draw.rectangle(px, outline=color, width=3)
        draw.text((px[0]+2, max(0, px[1]-16)), str(i+1), fill=color)
        print(f"Box {i+1}: bbox_1000={tuple(round(v) for v in bbox)}")
    print(f"Marked {len(boxes)} bounding boxes")
    _show(vis, f"Counted boxes: {len(boxes)}")
    return vis


def summarize_candidates(positions, labels=None):
    """Print and return a compact candidate list for count verification."""
    labels = labels or [f"candidate_{i+1}" for i in range(len(positions))]
    lines = [f"{label}: center=[{x:.0f},{y:.0f}]" for label, (x, y) in zip(labels, positions)]
    summary = "\n".join(lines)
    print(summary if summary else "No candidates")
    print(f"Candidate count: {len(positions)}")
    return summary


def check_near_border(position, tile_bbox, threshold=30):
    """Check if a position is near the border of a tile (potential duplicate)."""
    x, y = position
    x1, y1, x2, y2 = tile_bbox
    return (abs(x-x1) < threshold or abs(x-x2) < threshold
            or abs(y-y1) < threshold or abs(y-y2) < threshold)


def deduplicate_positions(positions, distance_threshold=25.0):
    """Greedy de-duplication for counted object centers in 0-1000 coords."""
    unique = []
    for x, y in positions:
        if not any(math.hypot(x-ux, y-uy) <= distance_threshold for ux, uy in unique):
            unique.append((x, y))
    print(f"Deduplicated: raw={len(positions)}, unique={len(unique)}, threshold={distance_threshold}")
    return unique
\end{lstlisting}
\end{promptbox}

\subsubsection{Spatial Reasoning}

\texttt{spatial\_reasoning} decides relative positions and depth ordering
between two objects. It distinguishes horizontal (left/right), vertical
(above/below), and depth (in front of / behind) relations, and only falls
back to coordinate or depth heuristics when direct visual judgment is
ambiguous. Crucially, it crops both targets together so the spatial context
between them is preserved. The skill document is shown in Skill Specification~4 and
its components (\texttt{coordinate\_compare.py}, \texttt{depth\_analysis.py})
in Component Implementations~6 and~7.

\begin{promptbox}{Skill Specification 4: spatial\_reasoning (SKILL.md)}
\begin{lstlisting}[style=promptstyle]
---
name: spatial_reasoning
description: |
  Determine spatial relationships between objects. Direct answers are allowed
  only when both targets and the requested relation are clearly visible; crop or
  annotate when targets are small, close, distant, or ambiguous.
version: 2.4.0
domain_tags: [spatial, position, left, right, above, below, near, far, depth, direction, relative_position]
tools: [code_interpreter]
inputs:
  - image: "PIL.Image - the scene image"
  - query: "str - spatial relationship question"
outputs:
  - relationship: "str - the spatial relationship answer"
  - confidence: "str - high/medium/low"
triggers:
  - "to the left of"
  - "to the right of"
  - "closer to"
  - "farther from"
  - "next to"
  - "which is nearer"
  - "relative position"
  - "which side"
  - "direction of"
---

# Spatial Reasoning (v2.4)

## When to Use
- Task patterns: Questions about relative positions, distances, depth ordering, directional relationships
- Visual signals: Multiple objects in a scene, perspective views, depth cues

## DECIDE FIRST: Do You Need Code?
- Pure left/right/above/below and both objects are large and clearly visible -> Direct answer is allowed, but still name both targets and the visual anchor in evidence
- Any original option includes in front / behind / near / far / depth -> ALWAYS evaluate depth as well as left/right. Do NOT answer using only horizontal position.
- Objects are small, distant, or hard to distinguish -> Crop to verify positions
- Objects are close together and relationship is ambiguous -> Crop the region containing both
- If original options include multiple relationship types -> compare against every option before answering.

Direct answer pattern (no code, only when both targets are clearly visible):
<answer>final: FOUND | answer: to the right | evidence: target A is visible to the right of target B in the image frame</answer>

## Code Strategy (when needed)
1. Prefer public components for standard crops/comparisons; write short custom code only when the component API cannot cover the case.
2. Crop a region containing BOTH objects (not each separately), usually with crop_relation_region.
3. Look at the crop to determine the relationship visually.
4. If original options include front/behind, use lower-in-image/apparent-size/occlusion cues and estimate_relative_depth; do not rely on x-center alone.
5. Only use coordinate comparison as a last resort for pure left/right or above/below questions.

## REQUIRED WORKFLOW
1. Read the original question/options and list candidate relation types: left/right, above/below, front/behind, near/far.
2. If only one relation dimension is present and both objects are large/clear, direct answer is allowed only with both target names and visual anchors in evidence.
3. If multiple relation dimensions are present, or either object is small/ambiguous, call code_interpreter with crop_relation_region to crop both objects together or annotate both approximate bboxes/centers.
4. Compare against every candidate relation option before final answer.

**Stopping conditions**:
- Both objects visible together and one option matches -> return `final: FOUND` with both targets, the relation, and visual anchors.
- One object missing or relation ambiguous -> use another crop/scale; if still unresolved, return `final: UNCERTAIN`. Do not answer horizontal relation as a substitute for depth.

## Tool Templates
- Canonical one-line relation crop:
  <tool_call>{"name":"code_interpreter","arguments":{"code":"from components.coordinate_compare import crop_relation_region; crop_relation_region(image, region_bbox=(100, 100, 900, 900), title='both targets')"}}</tool_call>
- Crop with known target boxes:
  from components.coordinate_compare import crop_relation_region
  crop_relation_region(image, bbox_a=(200,300,400,500), bbox_b=(600,500,800,700), label_a="person", label_b="bin")
- Coordinate comparison (only if visual judgment is ambiguous):
  from components.coordinate_compare import compare_positions
  result = compare_positions(image, bbox_a=..., bbox_b=..., candidate_relations=["in front of","behind","to the left of","to the right of"])
- Depth comparison (for "in front of", "behind", "closer to camera"):
  from components.depth_analysis import estimate_relative_depth
  result = estimate_relative_depth(image, bbox_a=..., bbox_b=..., label_a="person", label_b="bin")

## Decision Rules
| Relationship | Method | Criterion |
| Left / Right | Compare x-center | Lower x = left (viewer's perspective) |
| Above / Below | Compare y-center | Lower y = above (y-axis points DOWN) |
| In front / Behind | Depth heuristics | Lower in frame + larger = closer to camera |
| Near / Far | Visual size + y-position | Larger = nearer; lower in frame = nearer |

## Watch Out For
- Left/right is from the VIEWER's perspective, not the object's.
- "In front of" means closer to the camera, NOT "to the left of".
- y-axis points DOWN: smaller y = higher in image = "above".
- If you crop each object separately, you lose the spatial context between them.
\end{lstlisting}
\end{promptbox}

\begin{promptbox}{Component Implementation 6: spatial\_reasoning/coordinate\_compare.py}
\begin{lstlisting}[style=promptstyle]
"""Compare spatial positions of two regions in an image.
All coordinates use the 0-1000 normalized coordinate convention.
"""

from PIL import Image, ImageDraw
from typing import Dict, List, Optional, Tuple
import matplotlib.pyplot as plt

__all__ = ["crop_relation_region", "compare_positions", "estimate_relative_size"]


def _show(img, title=""):
    if img.width * img.height > 2_000_000:
        scale = (2_000_000 / (img.width * img.height)) ** 0.5
        img = img.resize((max(1, int(img.width*scale)), max(1, int(img.height*scale))), Image.LANCZOS)
    plt.figure(figsize=(min(20, max(4, img.width/100)), min(20, max(3, img.height/100))))
    plt.imshow(img); plt.axis('off')
    if title:
        plt.title(title, fontsize=10)
    plt.tight_layout(); plt.show(); plt.close()


def _to_pixels(image, x1, y1, x2, y2):
    w, h = image.size
    return int(x1/1000*w), int(y1/1000*h), int(x2/1000*w), int(y2/1000*h)


def _clamp(value, lo=0, hi=1000):
    return max(lo, min(hi, value))


def _expand_bbox(bbox, margin):
    x1, y1, x2, y2 = bbox
    mx, my = (x2-x1)*margin, (y2-y1)*margin
    return (_clamp(x1-mx), _clamp(y1-my), _clamp(x2+mx), _clamp(y2+my))


def crop_relation_region(image, region_bbox=None, bbox_a=None, bbox_b=None,
                         label_a="A", label_b="B", margin=0.08, title="Relation region"):
    """Crop/display a region that preserves both targets for spatial comparison.
    Provide region_bbox directly, or both bbox_a and bbox_b (union is cropped)."""
    if region_bbox is None:
        if bbox_a is None or bbox_b is None:
            raise ValueError("Provide region_bbox, or both bbox_a and bbox_b")
        region_bbox = (min(bbox_a[0], bbox_b[0]), min(bbox_a[1], bbox_b[1]),
                       max(bbox_a[2], bbox_b[2]), max(bbox_a[3], bbox_b[3]))
    rx1, ry1, rx2, ry2 = _expand_bbox(region_bbox, margin)
    px1, py1, px2, py2 = _to_pixels(image, rx1, ry1, rx2, ry2)
    crop = image.crop((px1, py1, px2, py2))
    draw = ImageDraw.Draw(crop)
    for color, label, bbox in (("red", label_a, bbox_a), ("blue", label_b, bbox_b)):
        if bbox is None:
            continue
        bx1, by1, bx2, by2 = _to_pixels(image, *bbox)
        local = (max(0, bx1-px1), max(0, by1-py1),
                 min(crop.width, bx2-px1), min(crop.height, by2-py1))
        if local[2] > local[0] and local[3] > local[1]:
            draw.rectangle(local, outline=color, width=3)
            draw.text((local[0], max(0, local[1]-16)), label, fill=color)
        print(f"{label}: bbox_1000={tuple(round(v) for v in bbox)}")
    region = tuple(round(v) for v in (rx1, ry1, rx2, ry2))
    print(f"Relation region: bbox_1000={region}, pixels={crop.size}")
    _show(crop, f"{title} {region}")
    return crop


def get_center(bbox):
    return (bbox[0]+bbox[2])/2, (bbox[1]+bbox[3])/2


def compare_positions(image, bbox_a, bbox_b, label_a="A", label_b="B", candidate_relations=None):
    """Compare spatial relationship between two bounding boxes and visualize."""
    ca, cb = get_center(bbox_a), get_center(bbox_b)
    dx, dy = ca[0]-cb[0], ca[1]-cb[1]
    h_rel = "aligned horizontally" if abs(dx) < 20 else ("to the left of" if dx < 0 else "to the right of")
    v_rel = "at the same height as" if abs(dy) < 20 else ("above" if dy < 0 else "below")
    summary = f"{label_a} is {h_rel} {label_b} and {v_rel} {label_b}"
    area_a = (bbox_a[2]-bbox_a[0])*(bbox_a[3]-bbox_a[1])
    area_b = (bbox_b[2]-bbox_b[0])*(bbox_b[3]-bbox_b[1])
    da, db = 0.0, 0.0
    if bbox_a[3] > bbox_b[3] + 30:   da += 1.0
    elif bbox_b[3] > bbox_a[3] + 30: db += 1.0
    if area_a > area_b * 1.5:   da += 0.5
    elif area_b > area_a * 1.5: db += 0.5
    d_rel = ("in front of (closer to camera than)" if da > db + 0.3
             else "behind (farther from camera than)" if db > da + 0.3
             else "at similar depth as")
    summary += f" and {d_rel} {label_b}"
    print(f"Result: {summary}")
    result = {"horizontal": h_rel, "vertical": v_rel, "depth": d_rel, "summary": summary}
    if candidate_relations:
        result["best_relation"] = match_relation_to_options(result, candidate_relations)
    return result


def match_relation_to_options(comparison, options):
    """Choose the option text that best matches compare_positions output."""
    if not options:
        return ""
    h = comparison.get("horizontal", "").lower()
    v = comparison.get("vertical", "").lower()
    d = comparison.get("depth", "").lower()
    scores = []
    for option in options:
        opt = option.lower(); score = 0
        if "left" in opt and "left" in h:   score += 2
        if "right" in opt and "right" in h:  score += 2
        if "above" in opt and "above" in v:  score += 2
        if "below" in opt and "below" in v:  score += 2
        if "front" in opt and "front" in d:  score += 3
        if "behind" in opt and "behind" in d: score += 3
        if ("near" in opt or "closer" in opt) and "front" in d: score += 2
        if ("far" in opt or "away" in opt) and "behind" in d:   score += 2
        scores.append((score, option))
    scores.sort(reverse=True, key=lambda x: x[0])
    best_score, best_option = scores[0]
    return "indeterminate" if best_score <= 0 else best_option


def estimate_relative_size(bbox_a, bbox_b, label_a="A", label_b="B"):
    """Compare apparent sizes as a proxy for relative distance. Coords 0-1000."""
    area_a = (bbox_a[2]-bbox_a[0])*(bbox_a[3]-bbox_a[1])
    area_b = (bbox_b[2]-bbox_b[0])*(bbox_b[3]-bbox_b[1])
    if area_a < 1 or area_b < 1:      result = "indeterminate"
    elif area_a > area_b * 1.5:       result = f"{label_a} appears closer (larger area)"
    elif area_b > area_a * 1.5:       result = f"{label_b} appears closer (larger area)"
    else:                             result = "similar apparent size"
    print(result)
    return result
\end{lstlisting}
\end{promptbox}

\begin{promptbox}{Component Implementation 7: spatial\_reasoning/depth\_analysis.py}
\begin{lstlisting}[style=promptstyle]
"""Estimate relative depth between objects using visual heuristics.
All coordinates use the 0-1000 normalized coordinate convention.
"""

from PIL import Image, ImageDraw
from typing import Tuple, Dict
import matplotlib.pyplot as plt


def _show(img, title=""):
    if img.width * img.height > 2_000_000:
        scale = (2_000_000 / (img.width * img.height)) ** 0.5
        img = img.resize((max(1, int(img.width*scale)), max(1, int(img.height*scale))), Image.LANCZOS)
    plt.figure(figsize=(min(20, max(4, img.width/100)), min(20, max(3, img.height/100))))
    plt.imshow(img); plt.axis('off')
    if title:
        plt.title(title, fontsize=10)
    plt.tight_layout(); plt.show(); plt.close()


def _to_pixels(image, x1, y1, x2, y2):
    w, h = image.size
    return int(x1/1000*w), int(y1/1000*h), int(x2/1000*w), int(y2/1000*h)


def estimate_relative_depth(image, bbox_a, bbox_b, label_a="A", label_b="B"):
    """Estimate which object is closer to the camera using visual heuristics."""
    score_a, score_b = 0.0, 0.0
    reasons = []
    if bbox_a[3] > bbox_b[3] + 30:
        score_a += 1.0; reasons.append(f"{label_a} is lower in frame (closer)")
    elif bbox_b[3] > bbox_a[3] + 30:
        score_b += 1.0; reasons.append(f"{label_b} is lower in frame (closer)")
    area_a = (bbox_a[2]-bbox_a[0])*(bbox_a[3]-bbox_a[1])
    area_b = (bbox_b[2]-bbox_b[0])*(bbox_b[3]-bbox_b[1])
    if area_a > area_b * 1.5:
        score_a += 0.5; reasons.append(f"{label_a} has larger apparent size")
    elif area_b > area_a * 1.5:
        score_b += 0.5; reasons.append(f"{label_b} has larger apparent size")
    edge_margin = 20
    if bbox_a[3] >= 1000-edge_margin and bbox_b[3] < 1000-edge_margin:
        score_a += 2.0; reasons.append(f"{label_a} touches bottom edge (edge-anchored)")
    elif bbox_b[3] >= 1000-edge_margin and bbox_a[3] < 1000-edge_margin:
        score_b += 2.0; reasons.append(f"{label_b} touches bottom edge (edge-anchored)")
    if score_a > score_b + 0.3:   closer = f"{label_a} is closer"
    elif score_b > score_a + 0.3: closer = f"{label_b} is closer"
    else:                         closer = "indeterminate (similar depth)"
    reasoning = "; ".join(reasons) if reasons else "no strong depth cues"
    print(f"Depth analysis: {closer}")
    print(f"Reasoning: {reasoning}")
    pa, pb = _to_pixels(image, *bbox_a), _to_pixels(image, *bbox_b)
    vis = image.copy()
    draw = ImageDraw.Draw(vis)
    draw.rectangle(pa, outline="red", width=3)
    draw.rectangle(pb, outline="blue", width=3)
    draw.text((pa[0], pa[1]-15), f"{label_a} ({score_a:.1f})", fill="red")
    draw.text((pb[0], pb[1]-15), f"{label_b} ({score_b:.1f})", fill="blue")
    _show(vis, closer)
    return {"closer": closer, "reasoning": reasoning}
\end{lstlisting}
\end{promptbox}

\subsubsection{Selected Additional End-to-End Trajectories}

The following eight representative trajectories complement the six workflow examples presented in
the main paper. Together, they cover hidden-pattern
recovery, patch-level verification, grid localization, local-attribute
extraction, spatial relations, instrument reading, map measurement, and chart
trend analysis. They are compressed from the archived execution traces: we
retain the task, routing decision, decisive tool observations, structured
subagent reports, orchestrator review, and final decision, while omitting
repetitive internal reasoning, tool diagnostics, and redundant intermediate
crops. Text marked \emph{abridged} or \emph{summary} is an editorial
condensation rather than a verbatim model message. The image panels are
unmodified archived inputs or tool outputs.

\paragraph{Recovery from an \textsc{Uncertain} Report}

This hidden-pattern trajectory shows why a non-committal report is not treated as a
negative answer. The first narrow crops discard too much global structure; the
orchestrator therefore requests a wider, shape-focused inspection rather than
guessing from the weak evidence.

\begin{center}
\captionsetup{type=figure}
\begin{minipage}[t]{0.31\linewidth}
  \centering
  \includegraphics[width=\linewidth]{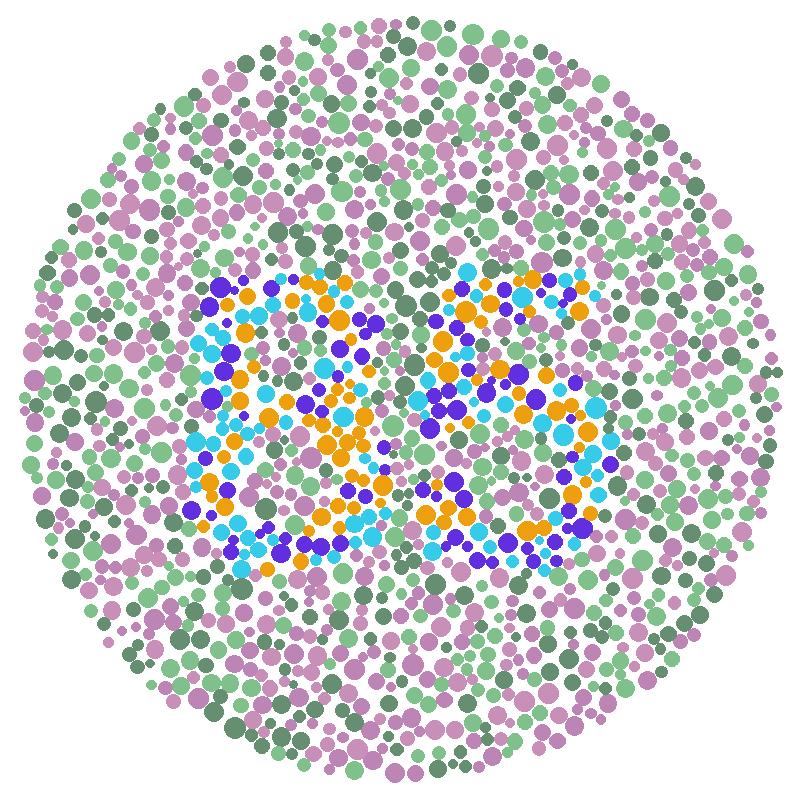}
  {\small (a) Original hidden-pattern image.}
\end{minipage}\hfill
\begin{minipage}[t]{0.31\linewidth}
  \centering
  \includegraphics[width=\linewidth]{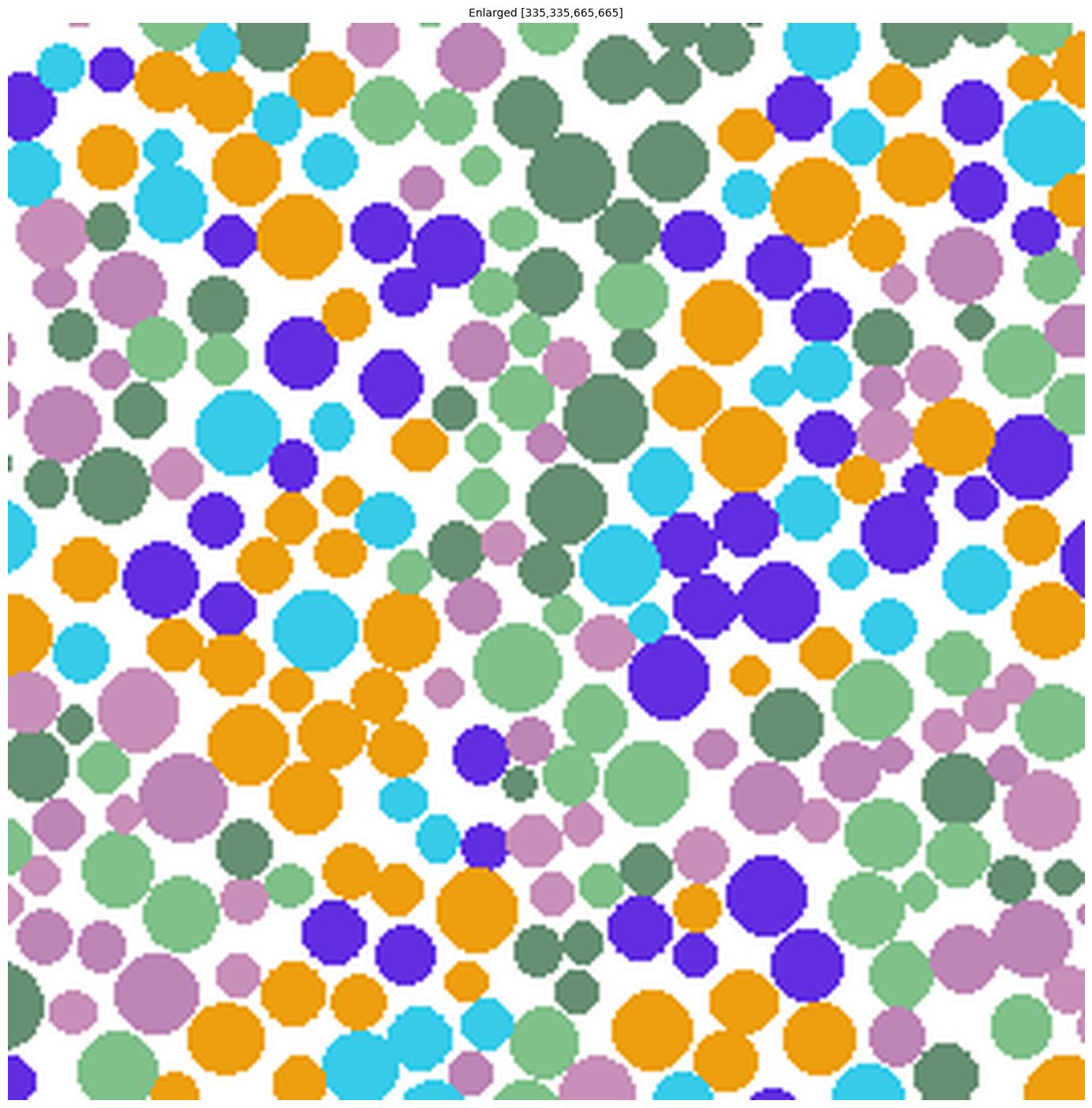}
  {\small (b) Narrow crop yielding \textsc{Uncertain}.}
\end{minipage}\hfill
\begin{minipage}[t]{0.31\linewidth}
  \centering
  \includegraphics[width=\linewidth]{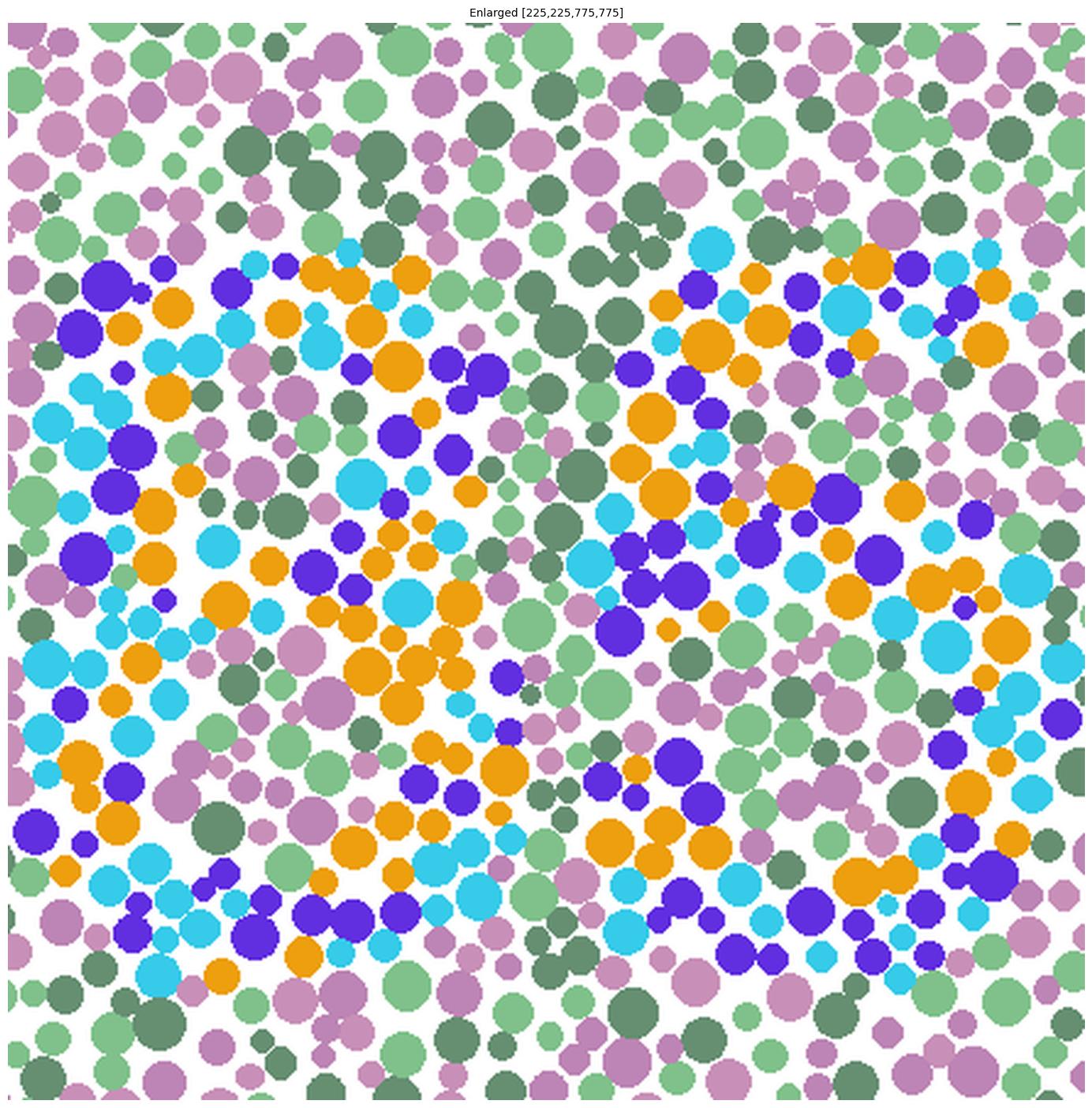}
  {\small (c) Wider crop preserving both digits.}
\end{minipage}
\captionof{figure}{Recovery trace for \texttt{tirbench\_1189\_r6}. A narrow
crop exposes colored dots but loses the two-digit gestalt; the revised crop
retains enough context to identify 85.}
\label{fig:case-uncertain-recovery}
\end{center}

\begin{promptbox}{Trajectory 1: Hidden Pattern---\textsc{Uncertain} to \textsc{Found}}
\begin{lstlisting}[style=promptstyle]
Query: What is the number in the center? (A) 85 (B) 86 (C) 89 (D) 91

Orchestrator route (summary): delegate the center reading to
  region_crop_read; require visible digit-shape evidence.

Delegate 1 instruction (abridged): enlarge the colored-dot cluster and
  read the two-digit number.
Decisive calls (abridged):
  zoom_and_show(image, (300,300,700,700))
  zoom_and_show(image, (400,400,600,600))
  zoom_and_show(image, (350,350,650,650))
Subagent 1 report:
  final: UNCERTAIN | answer: cannot clearly read the number |
  evidence: multiple zoom attempts on central region show scattered
  colored dots that do not form a clearly readable numerical pattern

Orchestrator review (summary): UNCERTAIN is weak evidence, not a
  negative answer. Retry with a wider crop and explicit left/right
  digit-shape verification.

Delegate 2 instruction (abridged): preserve the wider center context and
  describe the two visible digit shapes separately.
Decisive call: zoom_and_show(image, (250,250,750,750))
Subagent 2 report:
  final: FOUND | answer: 85 | evidence: the left digit has two distinct
  loops (8), and the right digit has a horizontal top bar and curved
  lower section (5)

Orchestrator verification (summary): both digits have explicit shape
  evidence and map consistently to option A.
Final: 85    Ground truth: A
\end{lstlisting}
\end{promptbox}

\paragraph{A Separate Patch-Level Verification Pass}

In this spot-difference example, a first subagent identifies three changed
patches. Because exact grid indexing is central to the requested output, the
orchestrator launches a second pass with the same subagent model and asks for
an exhaustive comparison of all nine corresponding patch pairs. The second
pass reproduces the same set and supplies a clean check of the unchanged
patches.

\begin{center}
\captionsetup{type=figure}
\begin{minipage}[t]{0.265\linewidth}
  \centering
  \includegraphics[width=\linewidth]{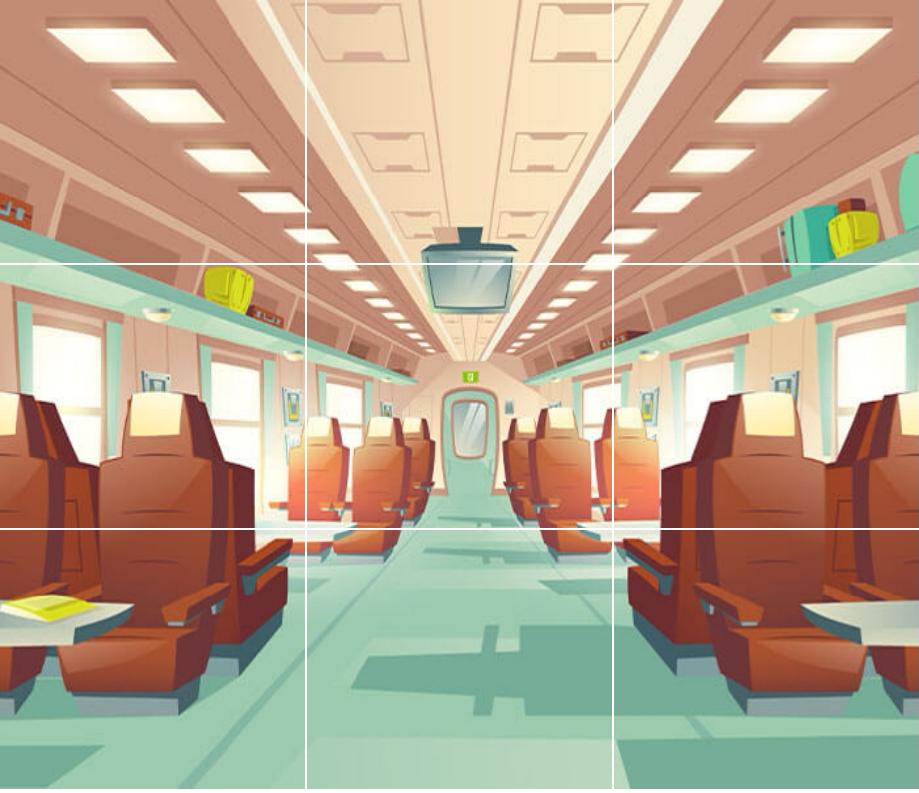}
  {\small (a) Left image and $3\!\times\!3$ grid.}
\end{minipage}\hfill
\begin{minipage}[t]{0.265\linewidth}
  \centering
  \includegraphics[width=\linewidth]{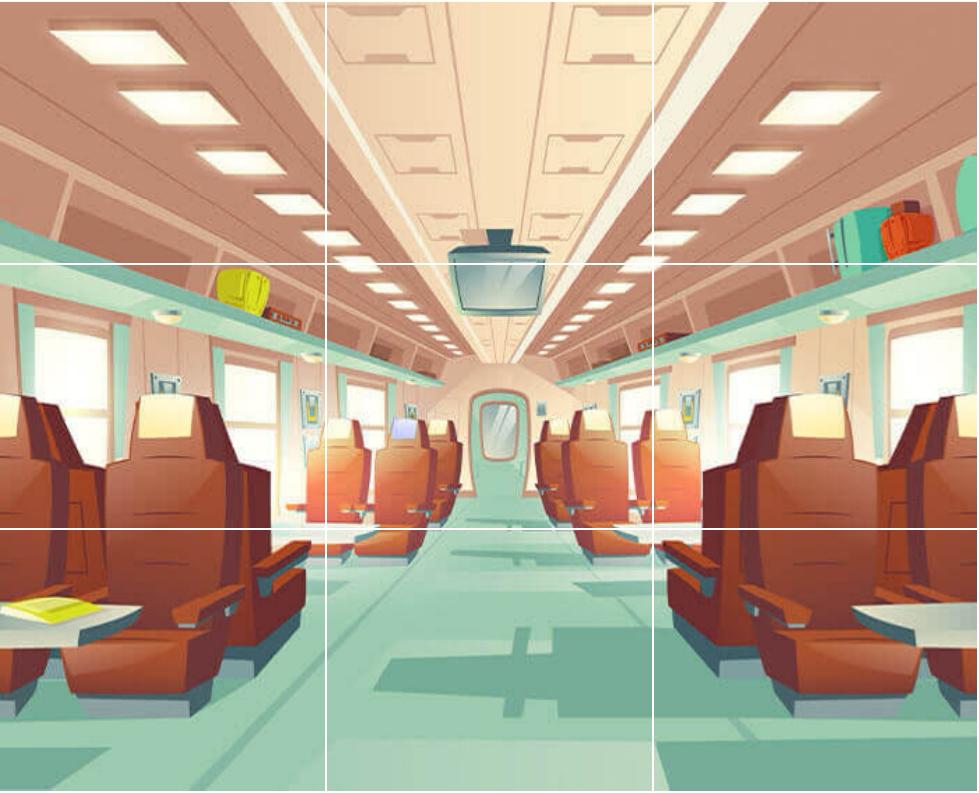}
  {\small (b) Right image and $3\!\times\!3$ grid.}
\end{minipage}\hfill
\begin{minipage}[t]{0.44\linewidth}
  \centering
  \includegraphics[width=\linewidth]{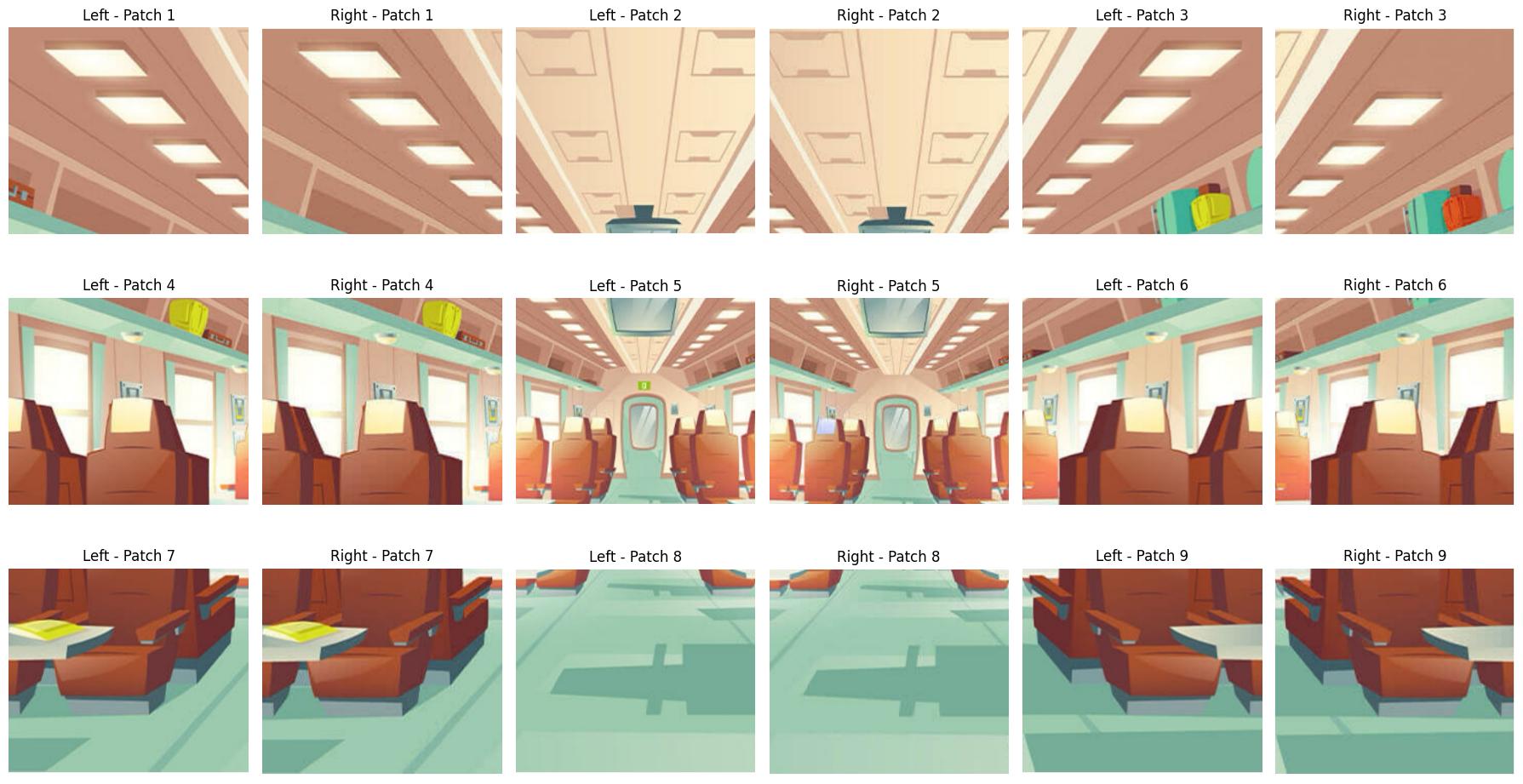}
  {\small (c) Exhaustive paired-patch verification.}
\end{minipage}
\captionof{figure}{Two-stage difference localization for
\texttt{tirbench\_285\_r5}. The semantic changes occur in patches 1, 3,
and 5; the remaining six pairs are visually unchanged.}
\label{fig:case-spot-verification}
\end{center}

\begin{promptbox}{Trajectory 2: Spot Difference---Detection and Verification}
\begin{lstlisting}[style=promptstyle]
Query (abridged): Compare two images divided into a 3x3 grid. Return a
  deduplicated, sorted JSON list of every patch containing a difference.

Orchestrator route (summary): use spot_difference for semantic patch-pair
  comparison; exact row-major indices must be verified.

Delegate 1 objective (abridged): inspect corresponding patch pairs and
  identify every changed index.
Decisive observations:
  patch 1: a small luggage-rack object appears only on the left;
  patch 3: the suitcase changes from yellow to orange;
  patch 5: a blue seat-back screen appears only on the right.
Subagent 1 report:
  final: FOUND | answer: [1, 3, 5] | evidence: object removal in patch 1,
  suitcase-color change in patch 3, and added screen in patch 5

Orchestrator review (summary): the candidate differences are plausible,
  but the exact patch mapping warrants a separate exhaustive check.

Delegate 2 objective (abridged): compare patches 1--9 one by one and mark
  each pair as identical or different.
Decisive observation: the paired-patch panel confirms 1, 3, and 5 as
  different, while 2, 4, 6, 7, 8, and 9 are unchanged.
Subagent 2 report:
  final: FOUND | answer: patches 1, 3, 5 differ | evidence: the same three
  semantic changes are visible in their corresponding patch pairs

Orchestrator verification (summary): both passes agree and the exhaustive
  panel excludes the other six indices.
Final: {"different_patches": [1, 3, 5]}    Ground truth: 1, 3, 5
\end{lstlisting}
\end{promptbox}

\paragraph{Hierarchical Grid Localization}

This trajectory demonstrates hierarchical evidence acquisition within one delegated
subtask: a global scan localizes the anomalous tile, and a tight crop verifies
the target before mapping it back to a 1-based global row and column.

\begin{center}
\captionsetup{type=figure}
\begin{minipage}[t]{0.22\linewidth}
  \centering
  \includegraphics[width=\linewidth]{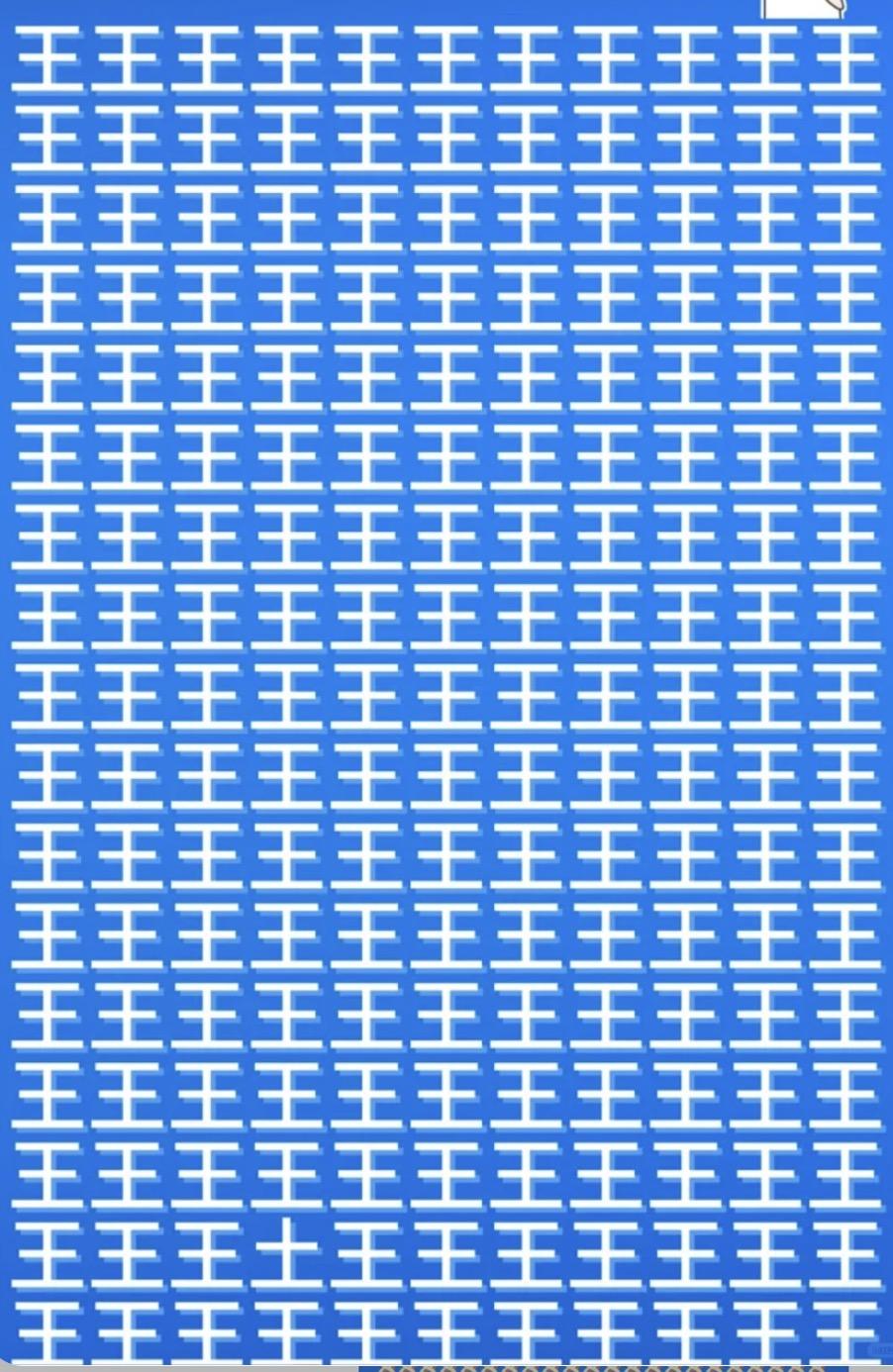}
  {\small (a) Full character grid.}
\end{minipage}\hfill
\begin{minipage}[t]{0.46\linewidth}
  \centering
  \includegraphics[width=\linewidth]{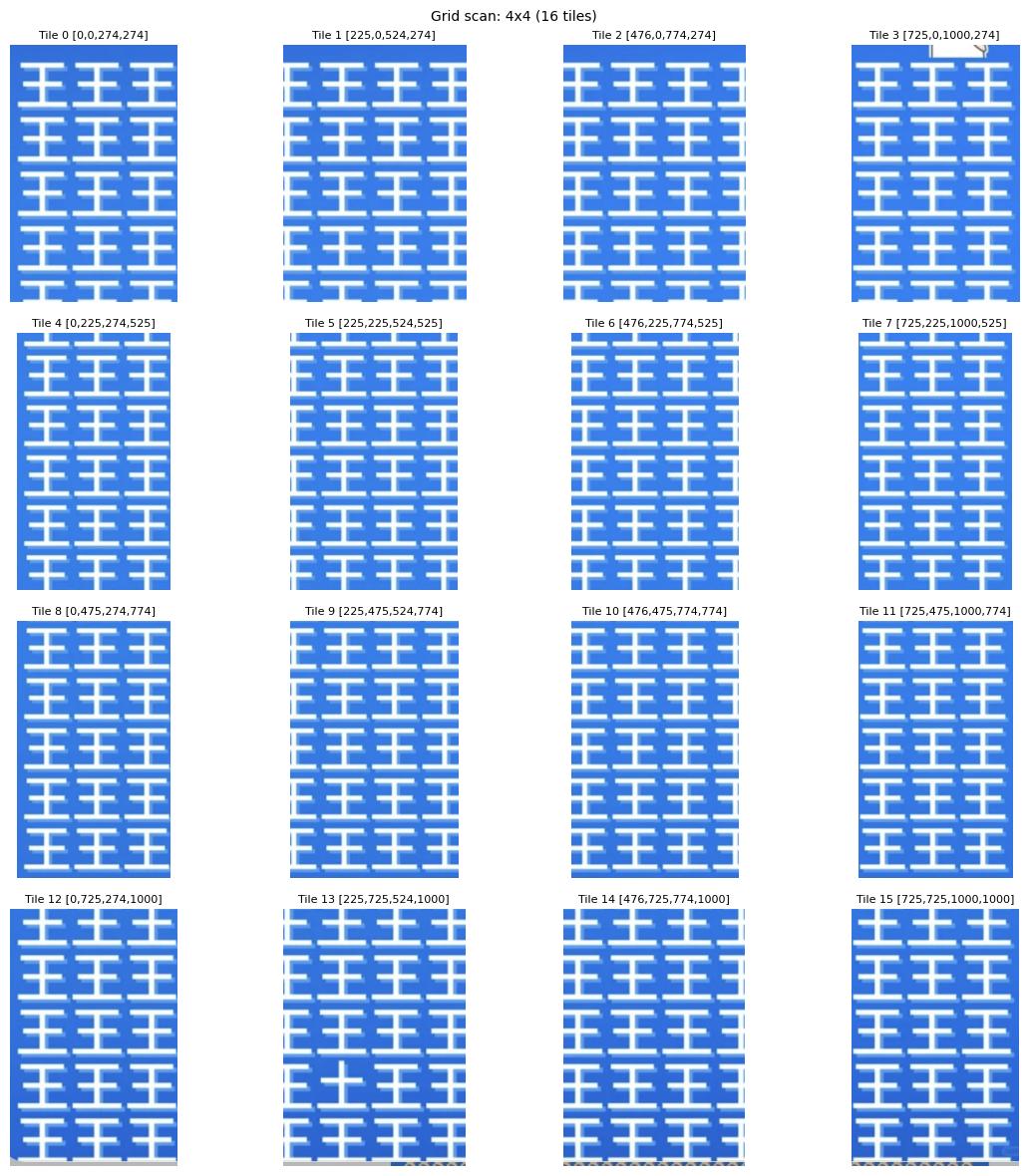}
  {\small (b) $4\!\times\!4$ scan localizes Tile 13.}
\end{minipage}\hfill
\begin{minipage}[t]{0.22\linewidth}
  \centering
  \includegraphics[width=\linewidth]{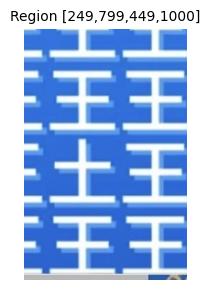}
  {\small (c) Tight verification crop.}
\end{minipage}
\captionof{figure}{Hierarchical localization for
\texttt{tirbench\_762\_r1}. The target \emph{tu} character is distinguished
from the surrounding \emph{wang} characters by its missing middle horizontal
stroke and maps to row 16, column 4.}
\label{fig:case-grid-localization}
\end{center}

\begin{promptbox}{Trajectory 3: Grid Localization---Global Scan to Local Evidence}
\begin{lstlisting}[style=promptstyle]
Query (translated): In a grid of "wang" characters, at which 1-based row
  and column does "tu" appear? Return [row, col].
Route (summary): object_locator for dense-grid search and local verification.
Delegate (abridged): find the unique "tu" among "wang"; return [row, col].
Decisive calls (abridged):
  grid_scan_with_bboxes(image, grid_size=4, overlap=0.1)
  crop_region(image, cx=350, cy=900, size=200)
Observation: Tile 13 contains the anomaly; the tight crop shows one fewer
  horizontal stroke than in neighboring characters.
Subagent report:
  final: FOUND | answer: [16, 4] | evidence: the unique target is visible
  in the lower-left crop at row 16 and column 4
Verification (summary): global location, glyph distinction, 1-based count,
  and the requested output format are consistent.
Final: [16, 4]    Ground truth: [16, 4]
\end{lstlisting}
\end{promptbox}

\paragraph{Local Attribute Extraction after Broad Search}

This trajectory separates localization from attribute reading. The first crop checks
the visually salient police car but does not contain the requested text. A
broader search then locates ``2017'' on a distant stop sign, and a tight crop
verifies its color against the red background.

\begin{center}
\captionsetup{type=figure}
\begin{minipage}[t]{0.62\linewidth}
  \centering
  \includegraphics[width=\linewidth]{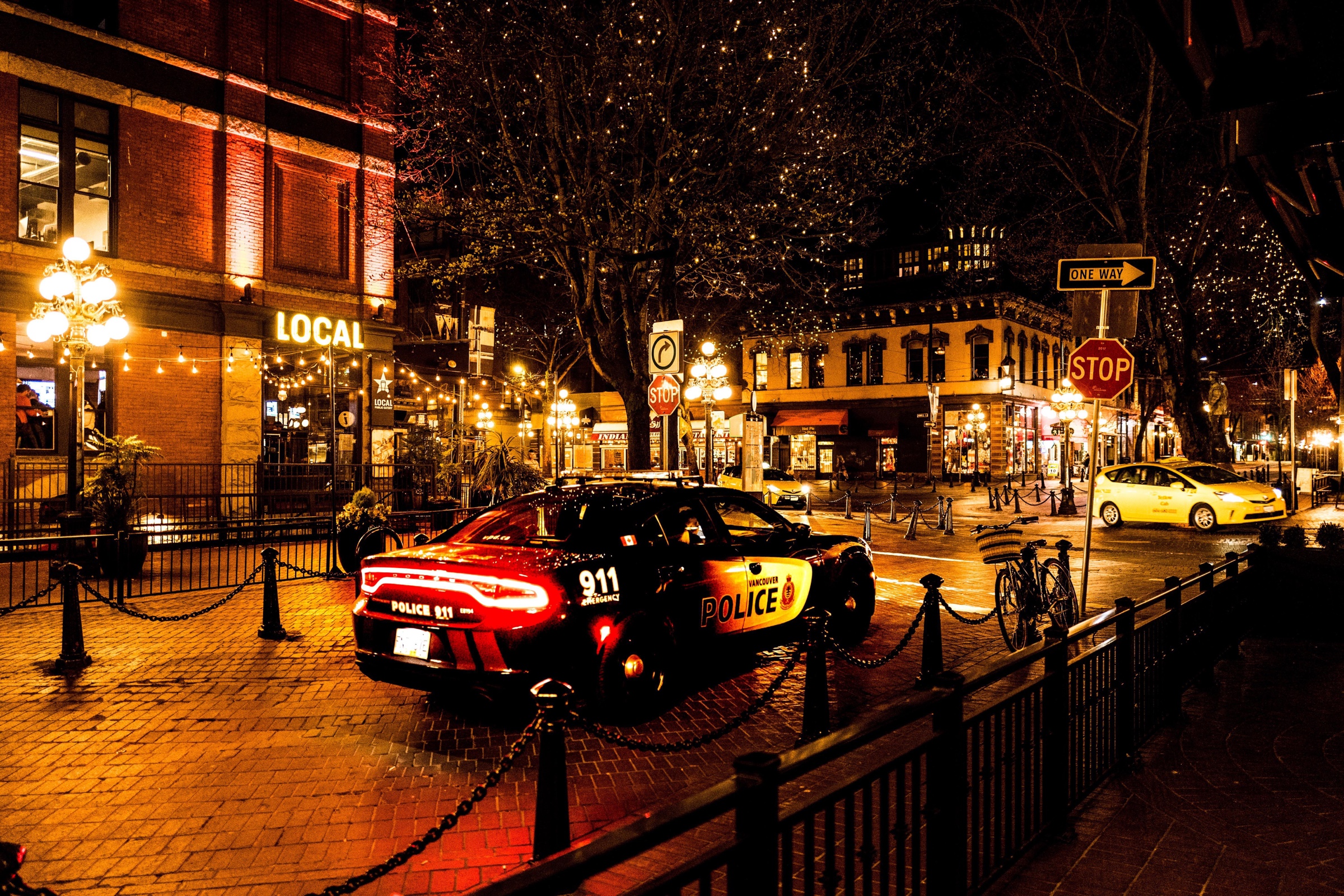}
  {\small (a) Original street scene.}
\end{minipage}\hfill
\begin{minipage}[t]{0.30\linewidth}
  \centering
  \includegraphics[width=\linewidth]{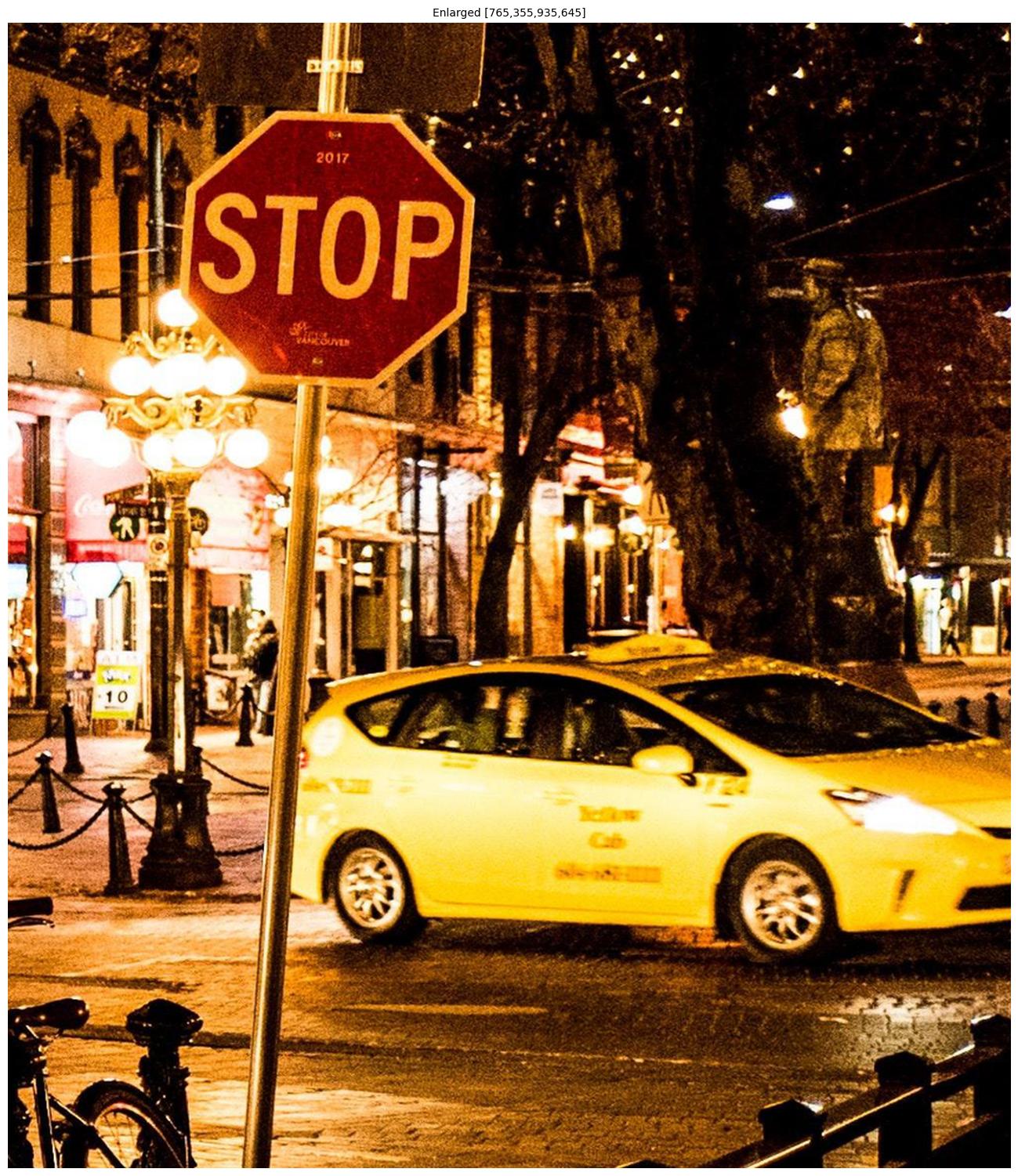}
  {\small (b) Tight stop-sign evidence.}
\end{minipage}
\captionof{figure}{Local-attribute extraction for
\texttt{visual\_probe\_hard\_92\_r5}. The final crop makes both the target
text and its white-on-red appearance visible.}
\label{fig:case-local-attribute}
\end{center}

\begin{promptbox}{Trajectory 4: Local Attribute---Search, Localize, Verify}
\begin{lstlisting}[style=promptstyle]
Query: What is the color of "2017"?

Orchestrator route (summary): use region_crop_read to search signs,
  vehicles, and storefronts; verify both the digits and their color.
Delegate instruction (abridged): find "2017", crop its location, and
  report the visible text color.
Decisive calls (abridged):
  zoom_and_show(image, (300,500,700,800))  # police car: no target
  zoom_and_show(image, (500,200,900,600))  # broader sign search
  zoom_and_show(image, (773,368,927,632))  # tight verification
Observation: the tight crop shows "2017" near the top of a red stop sign.
Subagent report:
  final: FOUND | answer: white | evidence: the text "2017" appears in
  white on the top portion of the red stop sign
Orchestrator verification (summary): the crop contains the requested
  digits and directly supports the reported color.
Final: white    Ground truth: White
\end{lstlisting}
\end{promptbox}

\paragraph{Spatial Relation from a Shared Crop}

This example shows a compact relation check in a cluttered multi-character
image. The delegated subtask jointly marks both named characters rather than
cropping them independently, so their vertical ordering remains directly
comparable in one visual observation.

\begin{center}
\captionsetup{type=figure}
\begin{minipage}[t]{0.47\linewidth}
  \centering
  \includegraphics[width=\linewidth]{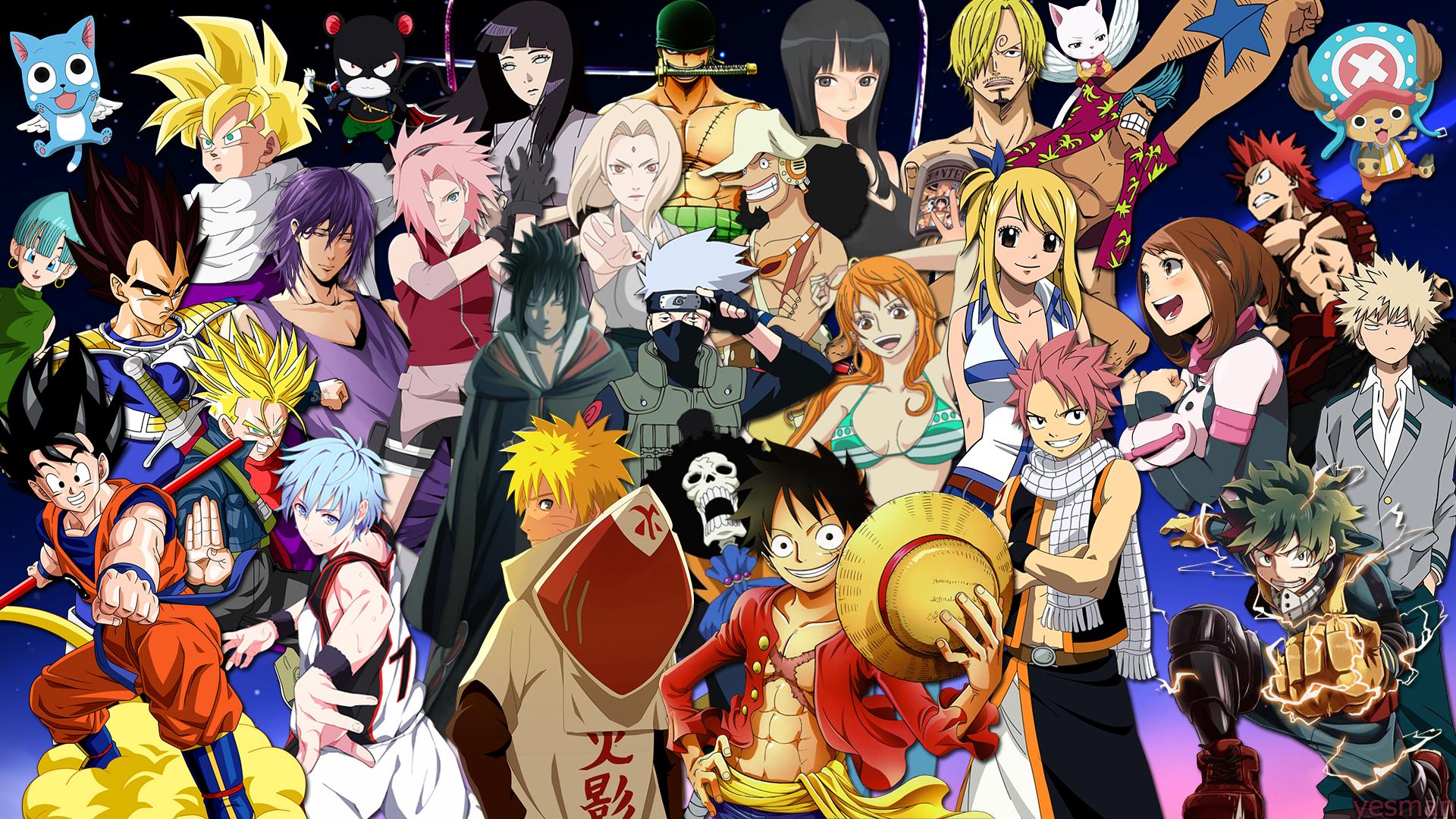}
  {\small (a) Original character collage.}
\end{minipage}\hfill
\begin{minipage}[t]{0.47\linewidth}
  \centering
  \includegraphics[width=\linewidth]{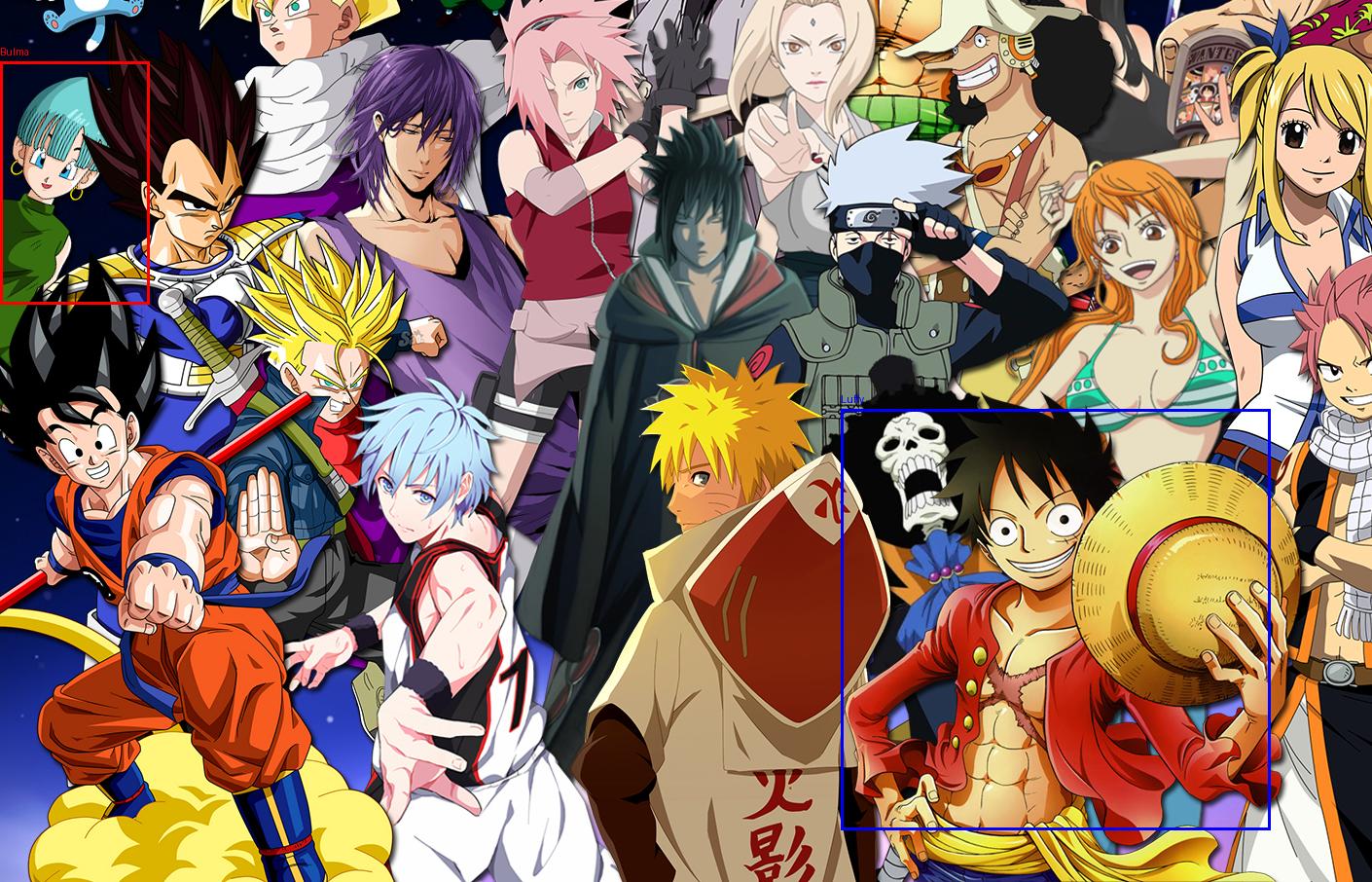}
  {\small (b) Shared crop with both target boxes.}
\end{minipage}
\captionof{figure}{Shared-crop verification for
\texttt{tirbench\_834\_r5}. Bulma is marked in the upper-left and Luffy in
the lower-right, preserving the queried vertical relation.}
\label{fig:case-spatial-relation}
\end{center}

\begin{promptbox}{Trajectory 5: Spatial Relation---Shared-Crop Verification}
\begin{lstlisting}[style=promptstyle]
Query: Is Bulma above or below Luffy? (A) above (B) below

Orchestrator route (summary): use spatial_reasoning and retain both
  targets in one relation crop.
Delegate instruction (abridged): identify Bulma by teal/blue hair and a
  green top, identify Luffy by a straw hat and red vest, and determine
  their vertical relationship.
Decisive call (abridged):
  crop_relation_region(image,
    bbox_a=(0,220,80,450), bbox_b=(450,550,680,950),
    label_a="Bulma", label_b="Luffy")
Observation: Bulma occupies the upper-left box, whereas Luffy occupies
  the lower-right box; their vertical ranges are clearly separated.
Subagent report:
  final: FOUND | answer: above | evidence: Bulma is in the upper-left
  while Luffy is in the lower-right, making Bulma vertically above Luffy
Orchestrator verification (summary): both character identities and the
  vertical relation are supported by the shared crop; above maps to A.
Final: A    Ground truth: A
\end{lstlisting}
\end{promptbox}

\paragraph{Instrument Reading by Scale Interpolation}

The original image contains four visually similar thermometers. The delegated
subtask first isolates the third one and then tightens the crop around the
liquid endpoint, enabling an interpolation between adjacent labeled marks.

\begin{center}
\captionsetup{type=figure}
\begin{minipage}[t]{0.52\linewidth}
  \centering
  \includegraphics[width=\linewidth]{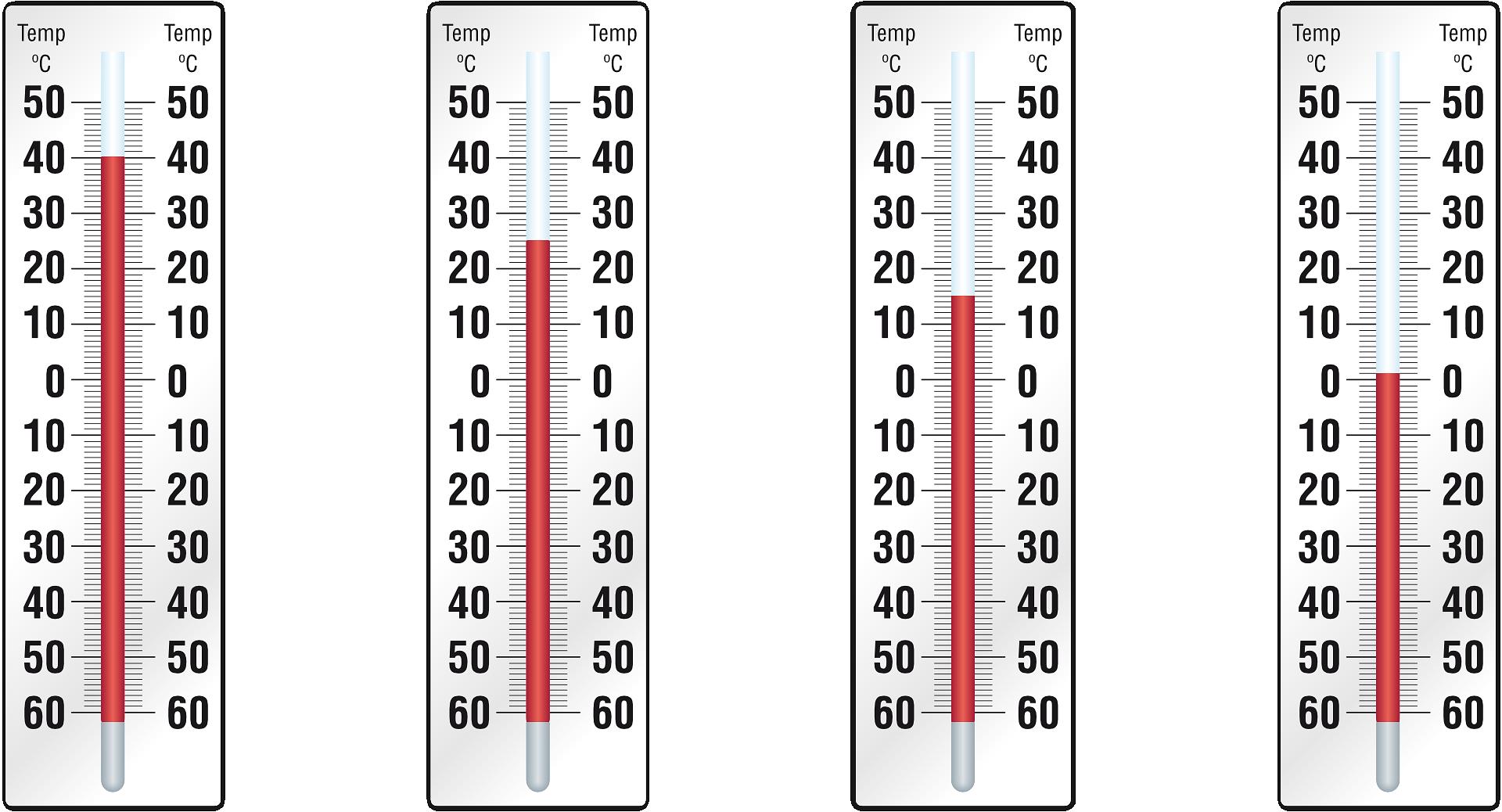}
  {\small (a) Four thermometers in the original image.}
\end{minipage}\hfill
\begin{minipage}[t]{0.21\linewidth}
  \centering
  \includegraphics[width=\linewidth]{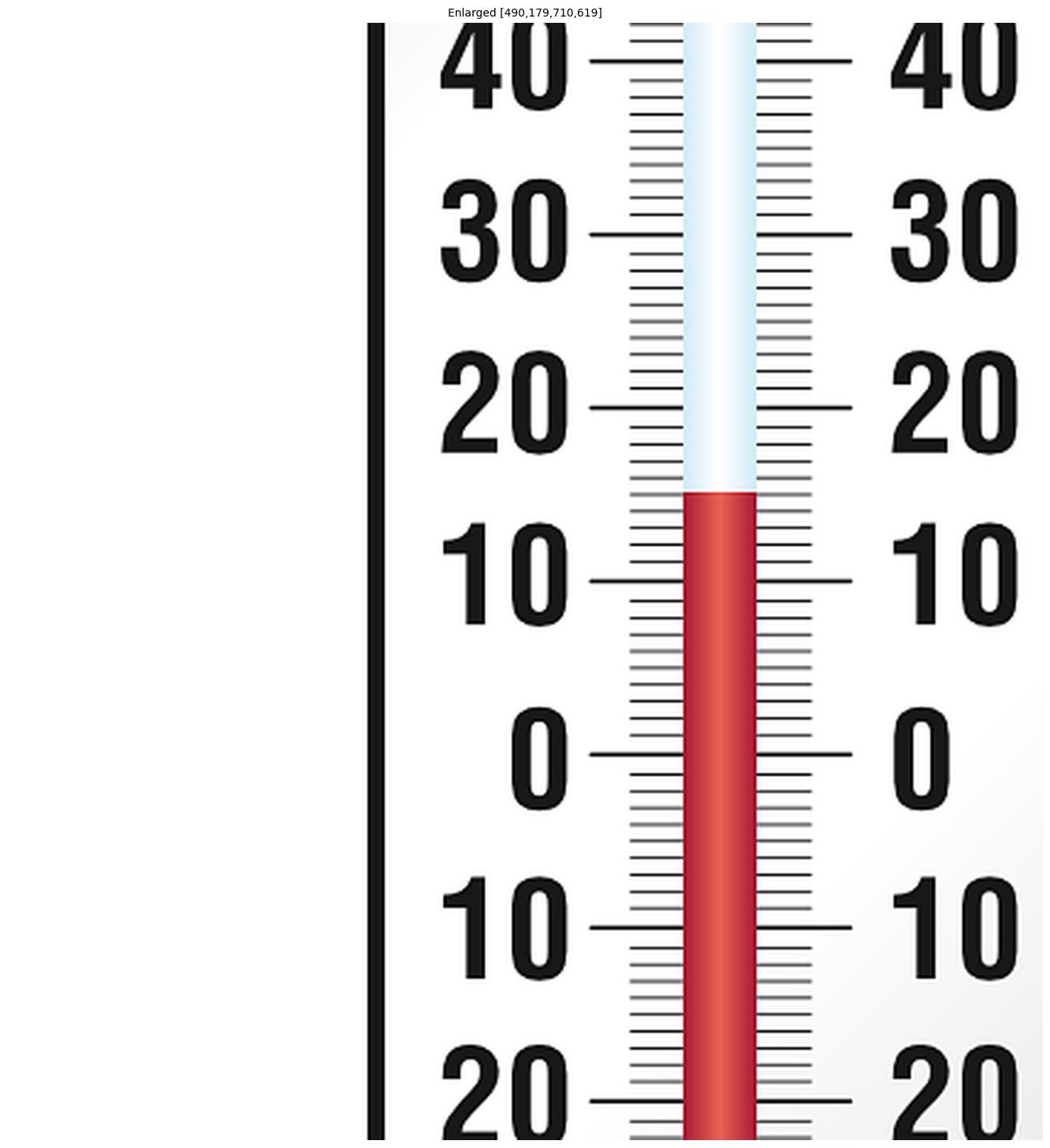}
  {\small (b) Third thermometer and liquid endpoint.}
\end{minipage}
\captionof{figure}{Instrument reading for \texttt{tirbench\_836\_r4}. The
red liquid ends midway between the labeled 10 and 20 degree marks.}
\label{fig:case-instrument-reading}
\end{center}

\begin{promptbox}{Trajectory 6: Instrument Reading---Crop and Interpolate}
\begin{lstlisting}[style=promptstyle]
Query: What is the Celsius reading of the third thermometer from the
  left? Answer as an integer.

Orchestrator route (summary): use region_crop_read to isolate the third
  thermometer and inspect the scale near the red liquid endpoint.
Delegate instruction (abridged): determine whether the endpoint lies on
  a labeled mark or between the 10 and 20 degree marks.
Decisive calls:
  zoom_and_show(image, (500,0,700,400))
  zoom_and_show(image, (500,200,700,600))
Observation: the second crop places the endpoint halfway between 10 and 20.
Subagent report:
  final: FOUND | answer: 15 | evidence: the red liquid column reaches
  the midpoint between the 10 and 20 degree marks, indicating 15 C
Orchestrator verification (summary): the selected thermometer is third
  from the left and the midpoint interpolation yields the requested integer.
Final: 15    Ground truth: 15
\end{lstlisting}
\end{promptbox}

\paragraph{Map Measurement with Scale-Grounded Correction}

This trace includes a useful self-correction. An initial coordinate-based
estimate is inconsistent with the visible scale, so it is discarded. The
subagent returns to the image, jointly isolates point C, Beijing, and the
800-km scale bar, and bases the final estimate on their direct visual ratio.

\begin{center}
\captionsetup{type=figure}
\begin{minipage}[t]{0.47\linewidth}
  \centering
  \includegraphics[width=\linewidth]{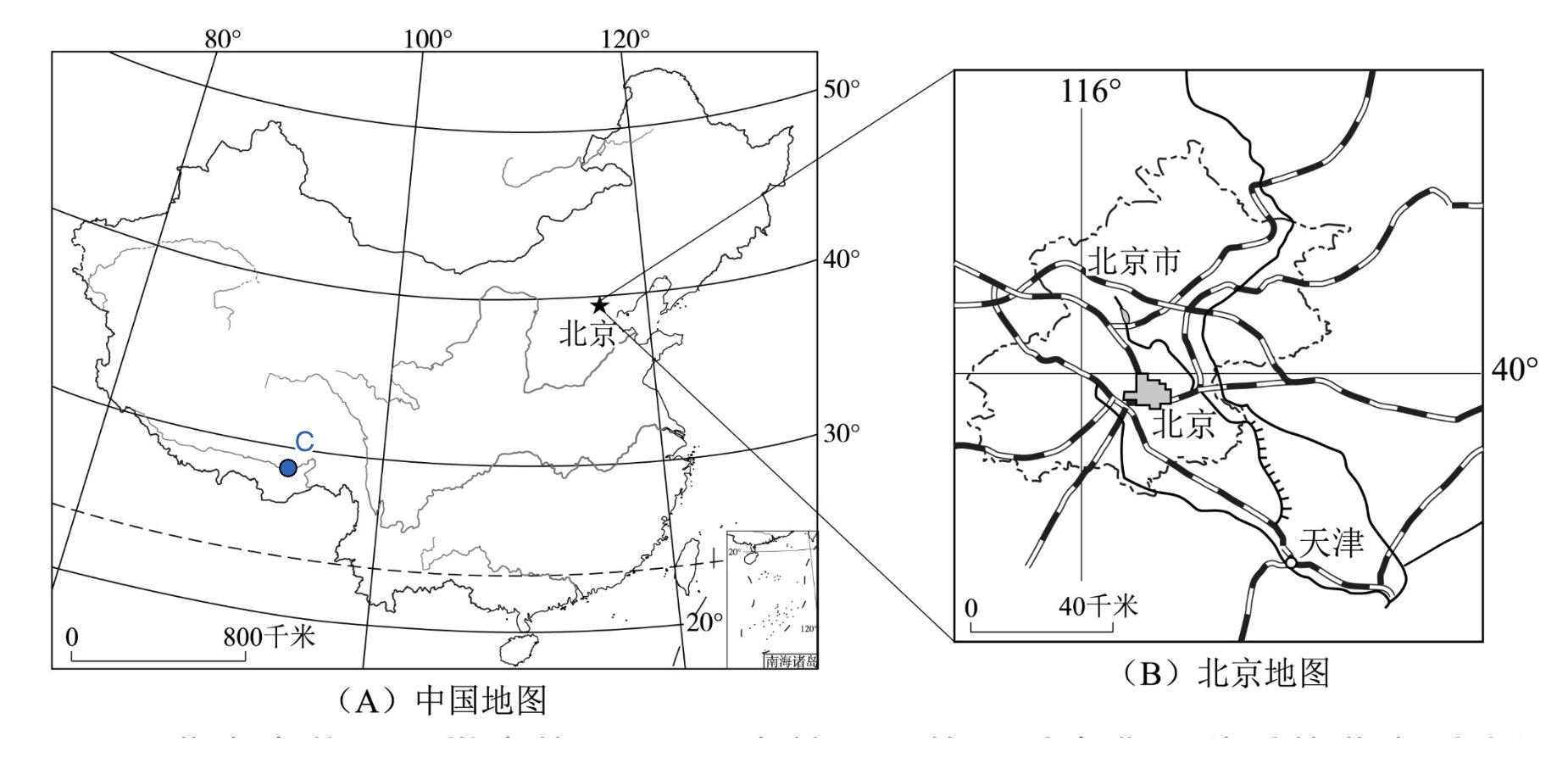}
  {\small (a) Original map with point C, Beijing, and scale bar.}
\end{minipage}\hfill
\begin{minipage}[t]{0.47\linewidth}
  \centering
  \includegraphics[width=\linewidth]{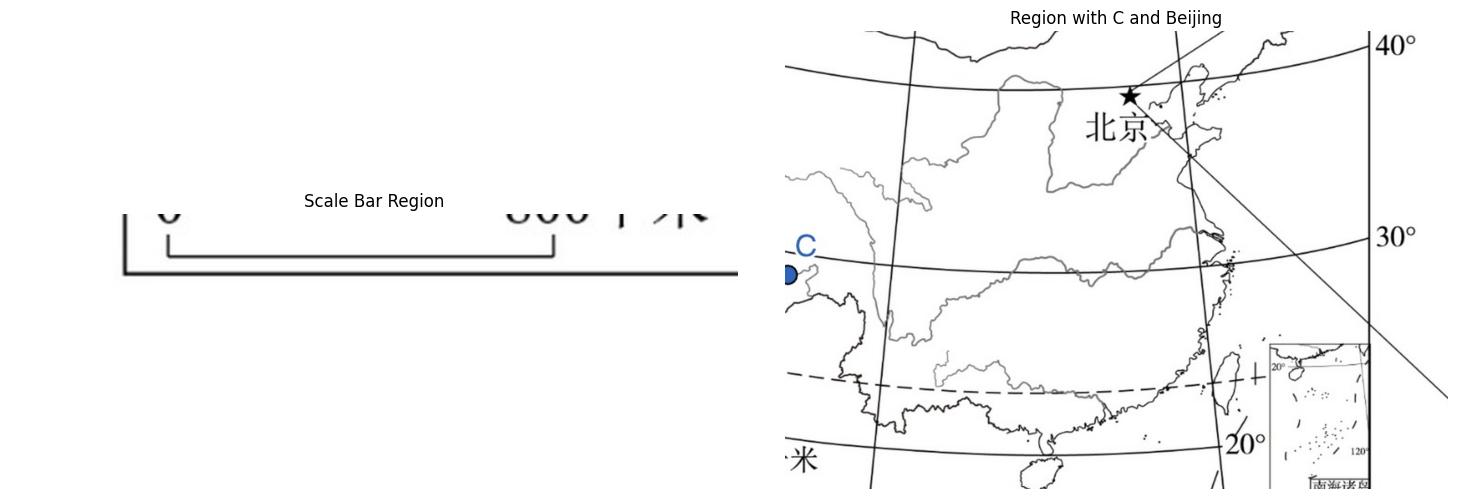}
  {\small (b) Scale and endpoint evidence retained together.}
\end{minipage}
\captionof{figure}{Scale-grounded map measurement for
\texttt{tirbench\_443\_r2}. The accepted estimate compares the C--Beijing
segment directly with the 800-km scale bar after rejecting an inconsistent
intermediate coordinate estimate.}
\label{fig:case-map-measurement}
\end{center}

\begin{promptbox}{Trajectory 7: Map Measurement---Reject and Re-estimate}
\begin{lstlisting}[style=promptstyle]
Query (abridged): Estimate the straight-line distance from location C to
  Beijing: 1400 / 1500 / 1600 / 1700 / 1800 / 1900 km.

Orchestrator route (summary): use math_reasoning to compare the map
  segment against the 0--800 km scale bar and select the closest option.
Delegate instruction (abridged): identify C, Beijing, and the scale bar;
  express the straight-line distance as a multiple of 800 km.
Trace summary:
  1. An initial coordinate estimate conflicts with the visible scale and
     is discarded rather than used as evidence.
  2. A revised crop retains C, Beijing, and the scale reference.
  3. Direct visual comparison gives approximately 2 x 800 km.
Subagent report:
  final: FOUND | answer: 1600 | evidence: the C--Beijing distance is
  approximately twice the length of the 800 km scale bar
Orchestrator verification (summary): 1600 is the closest listed value
  and maps to option C.
Final: C    Ground truth: C
\end{lstlisting}
\end{promptbox}

\paragraph{Chart Trend after Focused Interval Review}

Unlike the chart-value example presented in the main paper, this
trajectory asks for a temporal trend rather than a numeric extraction. The subagent
compares several downward segments, then enlarges the late portion of the
curve together with its time-axis labels before selecting the interval.

\begin{center}
\captionsetup{type=figure}
\begin{minipage}[t]{0.42\linewidth}
  \centering
  \includegraphics[width=\linewidth]{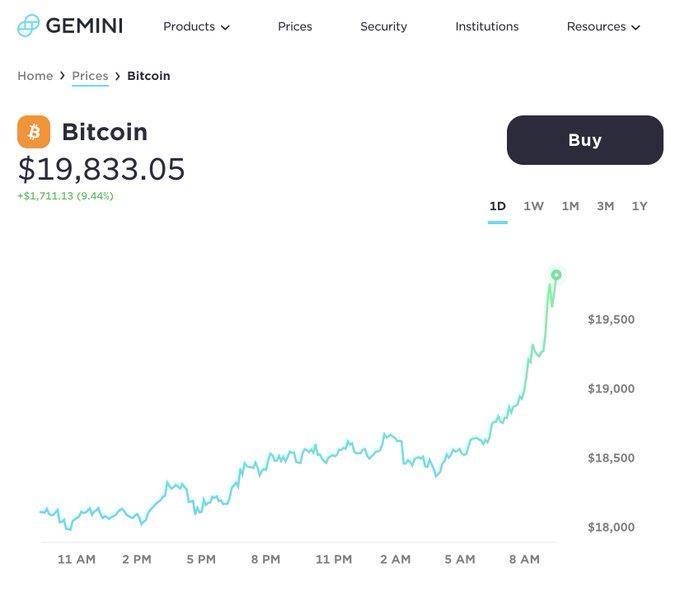}
  {\small (a) Original Bitcoin price chart.}
\end{minipage}\hfill
\begin{minipage}[t]{0.52\linewidth}
  \centering
  \includegraphics[width=\linewidth]{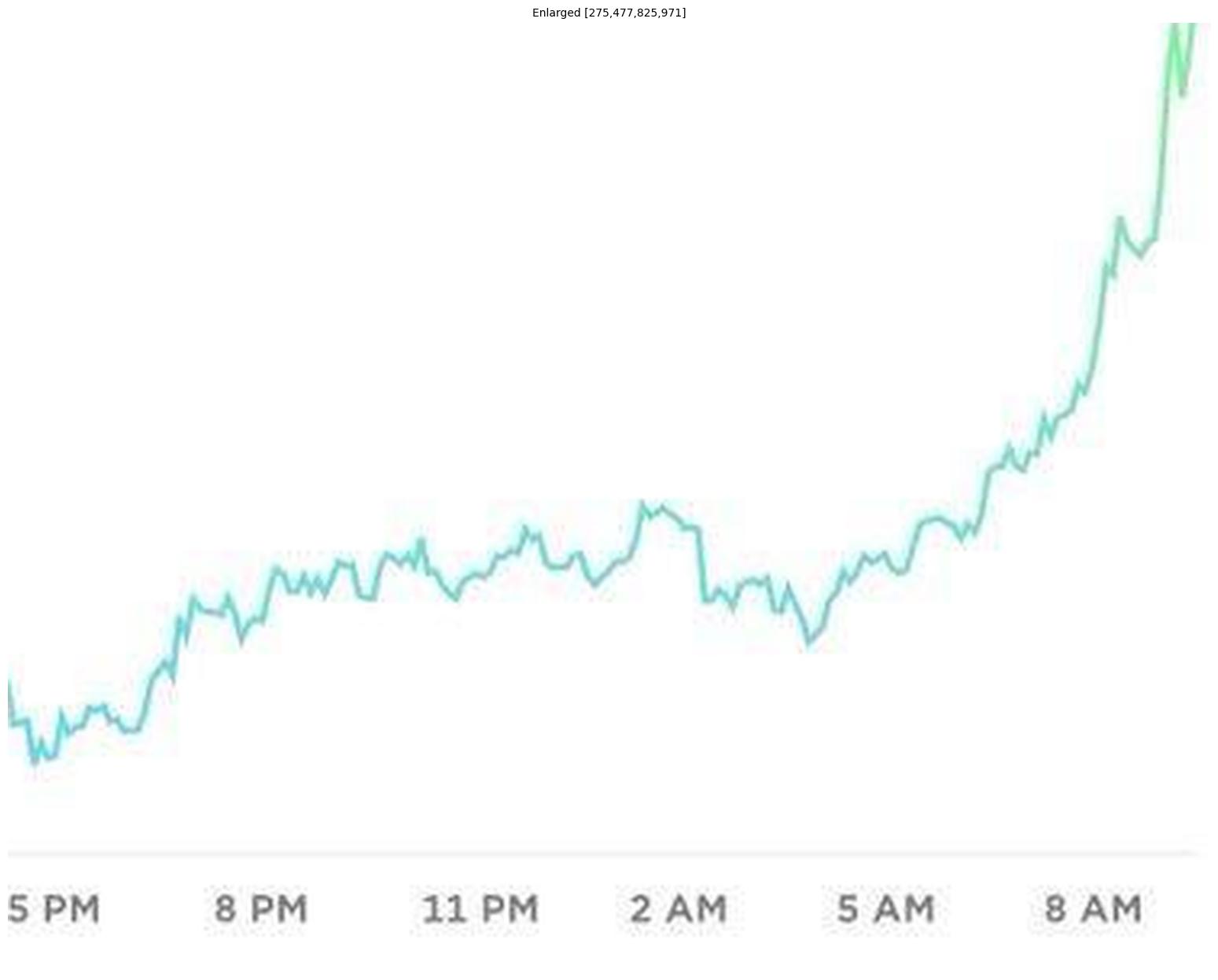}
  {\small (b) Enlarged curve with the relevant time labels.}
\end{minipage}
\captionof{figure}{Focused trend review for
\texttt{chartqapro\_test\_1195\_2\_r3}. The retained crop preserves the
curve and the labeled 2--5 AM interval used in the final decision.}
\label{fig:case-chart-trend}
\end{center}

\begin{promptbox}{Trajectory 8: Chart Trend---Compare Candidate Intervals}
\begin{lstlisting}[style=promptstyle]
Query: Roughly when did the most noticeable drop occur? Give the interval.
Route (summary): region_crop_read; compare downward slopes with their
  x-axis labels.
Delegate (abridged): locate the steepest visible decline and report its
  time interval.
Decisive call: zoom_and_show(image, (300,500,800,950))
Observation (summary): the enlarged curve supports 2--5 AM over the
  other candidate intervals.
Subagent report:
  final: FOUND | answer: 2 AM to 5 AM | evidence: this interval shows a
  more noticeable downward trend than the other inspected segments
Verification (summary): the crop retains the curve and time labels.
Final: 2 AM to 5 AM    Ground truth: [2 AM, 5 AM]
\end{lstlisting}
\end{promptbox}

\raggedbottom
\section{Context-Rot Failure and Recovery Case Studies}
\label{app:context_rot_cases}

We use \emph{context rot} as an operational diagnosis for single-agent A1
runs in which accumulated tool traces and stale self-corrections displace
useful visual evidence. We select HR-Bench 8K runs that remain incorrect after
the maximum eight-turn budget and exhibit repeated localization or terminal
response failures. Under the final-answer accuracy criterion, context-isolated
B1 recovers 77.3\% of these failures, while skill-routed B2 recovers 90.9\%.
These conditional recovery rates characterize the selected A1 failures rather
than overall benchmark accuracy. The examples below span distinct observable
trace signatures and include both recoveries and a non-recovery; their text
traces are abridged editorial summaries, and their image panels are unmodified
inputs or tool outputs.

Because this diagnostic is run-level rather than image-unique, repeated inputs
may occur. We exclude label-correct outputs whose retained evidence does not
support the ground truth from the mechanistic recovery examples below.

\subsection{A Persistent Coordinate Error Across Turns}

In this case, the A1 model initially suspects that the distant person is
wearing dark blue, but its manual crop code swaps the width and height returned
by PIL. Each subsequent turn describes the preceding crop as incorrect yet
reuses the same faulty coordinate convention. The growing history therefore
reinforces an off-target search instead of correcting it. B2 instead delegates
a location-anchored crop in normalized coordinates and preserves the useful
evidence in a compact report.

\begin{center}
\captionsetup{type=figure}
\begin{minipage}[t]{0.34\linewidth}
  \centering
  \includegraphics[width=\linewidth]{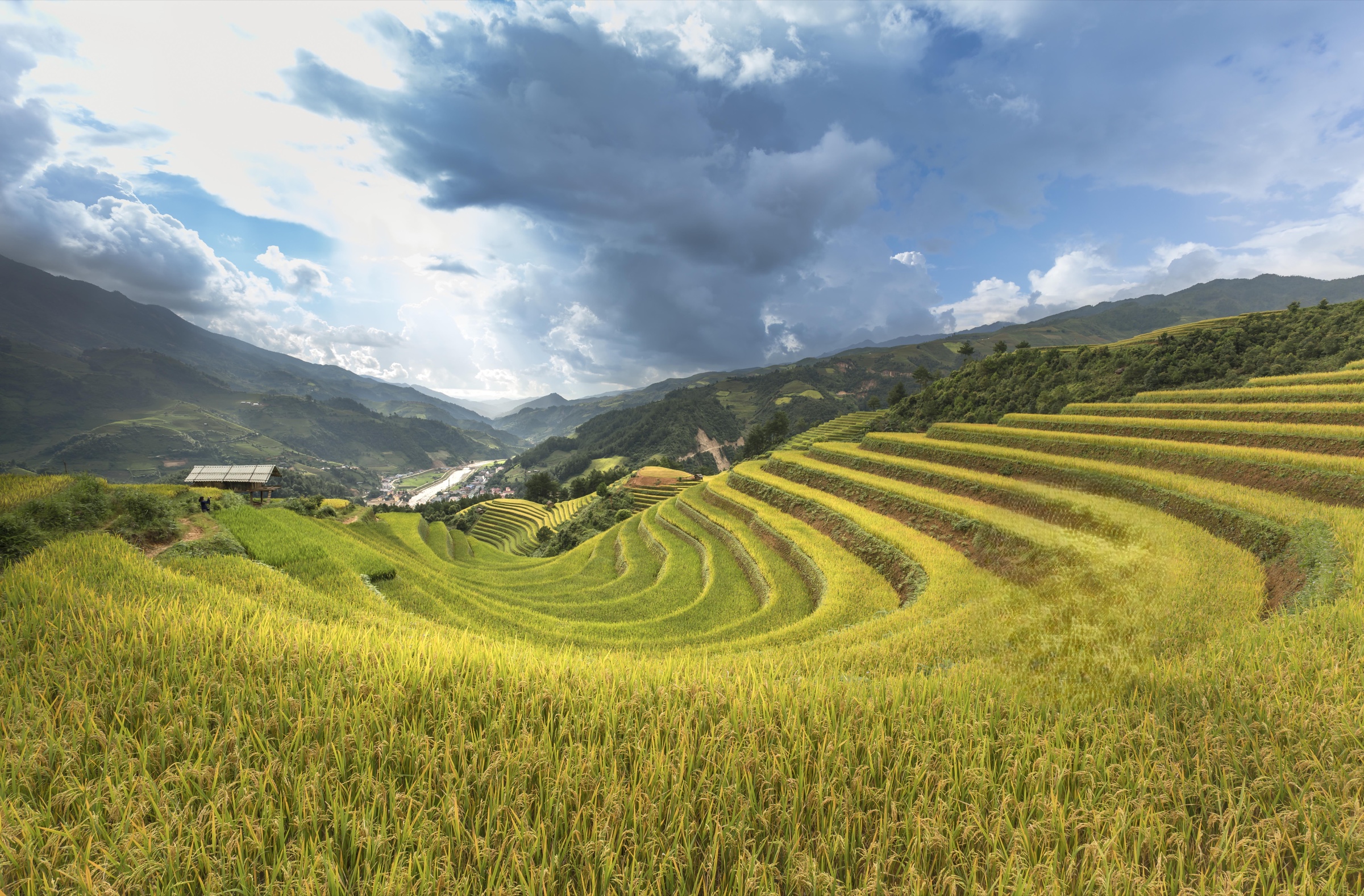}
  {\small (a) Original terraced-field scene.}
\end{minipage}\hfill
\begin{minipage}[t]{0.18\linewidth}
  \centering
  \includegraphics[width=\linewidth]{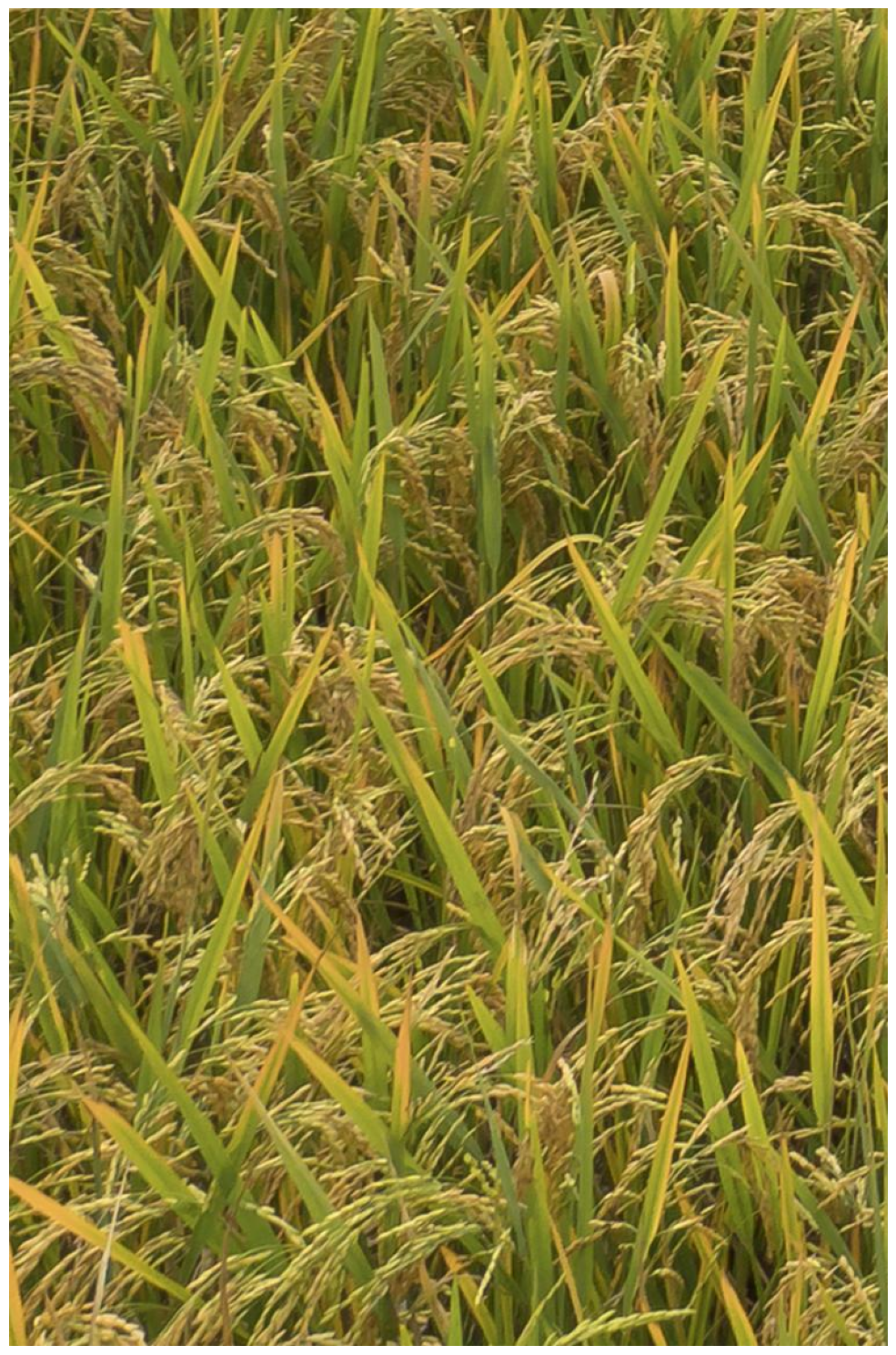}
  {\small (b) Representative A1 miss.}
\end{minipage}\hfill
\begin{minipage}[t]{0.40\linewidth}
  \centering
  \includegraphics[width=\linewidth]{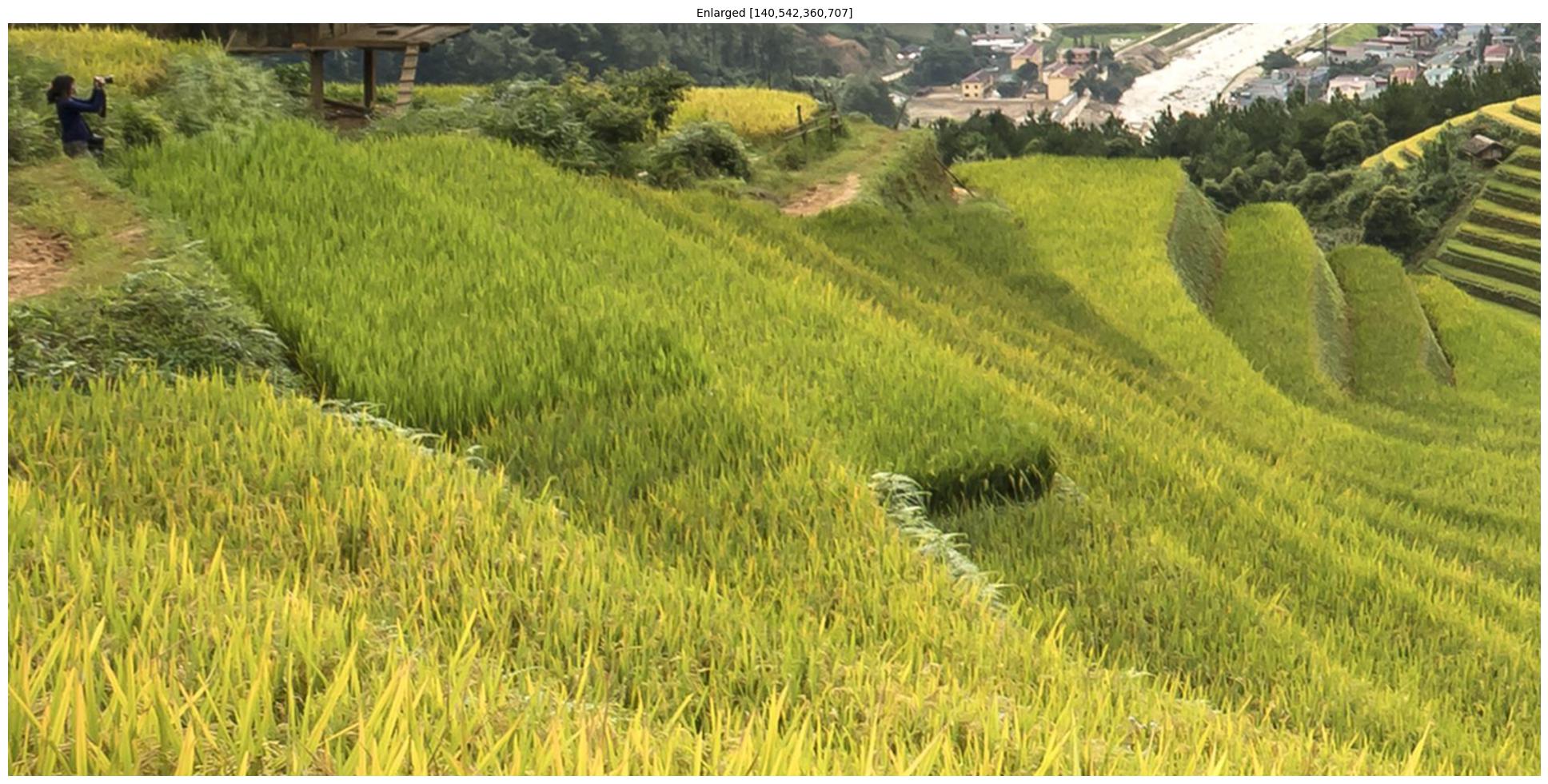}
  {\small (c) B2 evidence retaining the person.}
\end{minipage}
\captionof{figure}{Context-rot recovery for
\texttt{hr\_bench\_8k\_single\_171\_r1}. Panel (b) is representative of
seven A1 crop outputs that remain on the foreground rice after repeated
self-correction. The B2 evidence crop keeps the person visible at upper left
and supports the dark-blue clothing judgment.}
\label{fig:case-context-rot-coordinate-loop}
\end{center}

\begin{promptbox}{Context-Rot Case Study 1: Repeated Off-Target Cropping}
\begin{lstlisting}[style=promptstyle]
Query: What is the primary color of the person's clothing?
  A. Yellow  B. Green  C. White  D. Blue

A1 single-agent trace (abridged):
  Early observation: a distant person near the left-side hut appears to
    wear dark clothing, possibly dark blue.
  Crop loop: calls 1--7 reuse `h, w = image.size` as if PIL returned
    height before width. Each crop lands on foreground rice; each next
    turn restates that the crop was wrong but preserves the same error.
  Final: B (Green) after eight turns.

B2 trace (abridged):
  Route: delegate one focused region_crop_read task for the person near
    the left middle-ground hut.
  Decisive crop: normalized box [140,542,360,707] retains the person.
  Subagent report: final: FOUND | answer: Blue | evidence: the person at
    upper left wears a dark blue or navy top.
  Orchestrator review: target, location, color, and option mapping agree.
  Final: D. Blue

Ground truth: D. Blue
\end{lstlisting}
\end{promptbox}

\subsection{Correct Early Evidence Lost to a Tool Loop}

The second case is more direct: A1 correctly counts two chairs from the full
image and maps the count to option A before invoking any tool. It nevertheless
continues with two off-target ceiling crops, then produces increasingly
duplicated crop code and ends with three failed responses and no answer. B1
confines the local inspection to one transient subtask, while B2 simply keeps
the already sufficient full-image evidence and answers directly.

\begin{center}
\captionsetup{type=figure}
\begin{minipage}[t]{0.25\linewidth}
  \centering
  \includegraphics[width=\linewidth]{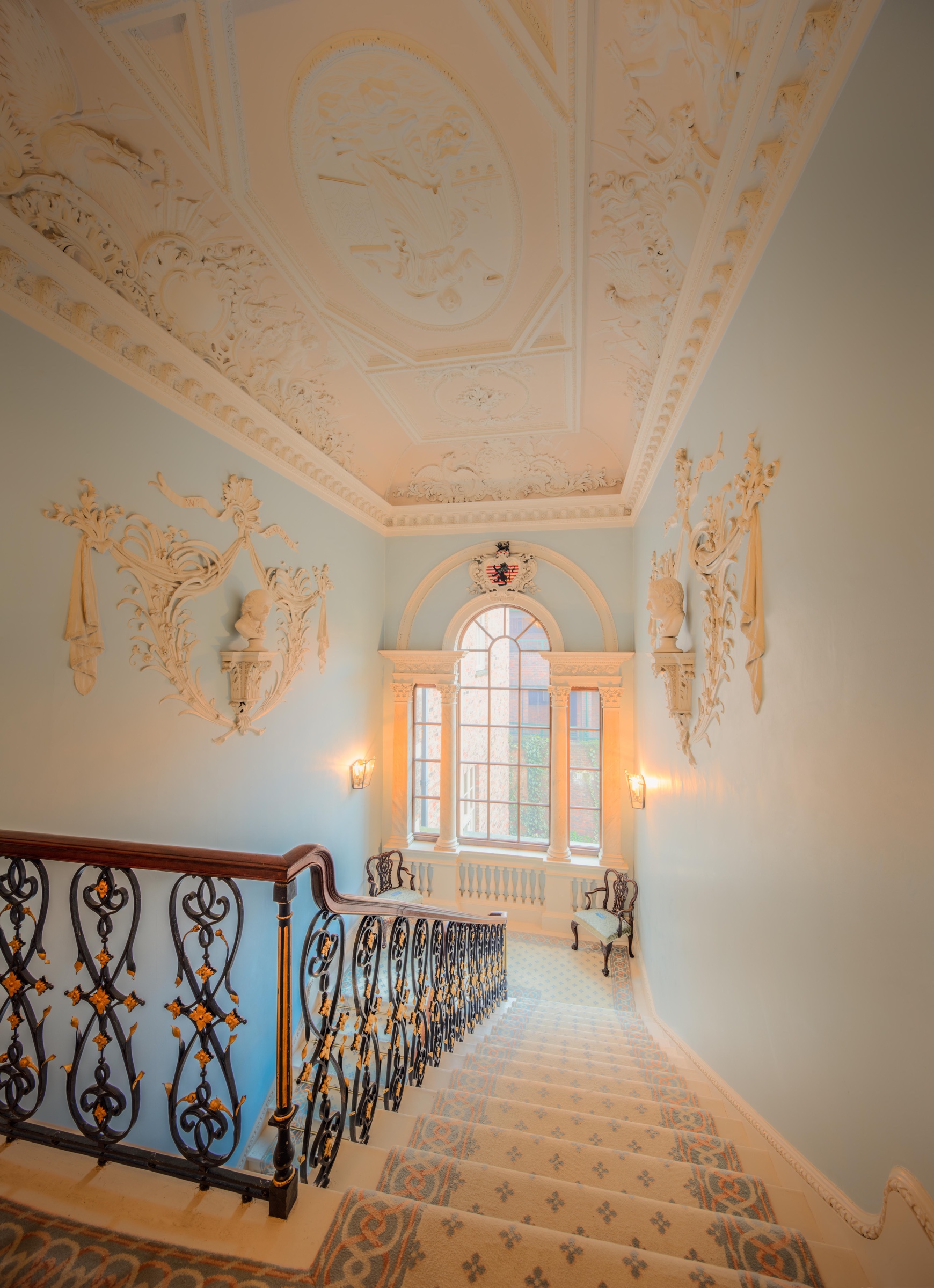}
  {\small (a) Original staircase scene.}
\end{minipage}\hfill
\begin{minipage}[t]{0.42\linewidth}
  \centering
  \includegraphics[width=\linewidth]{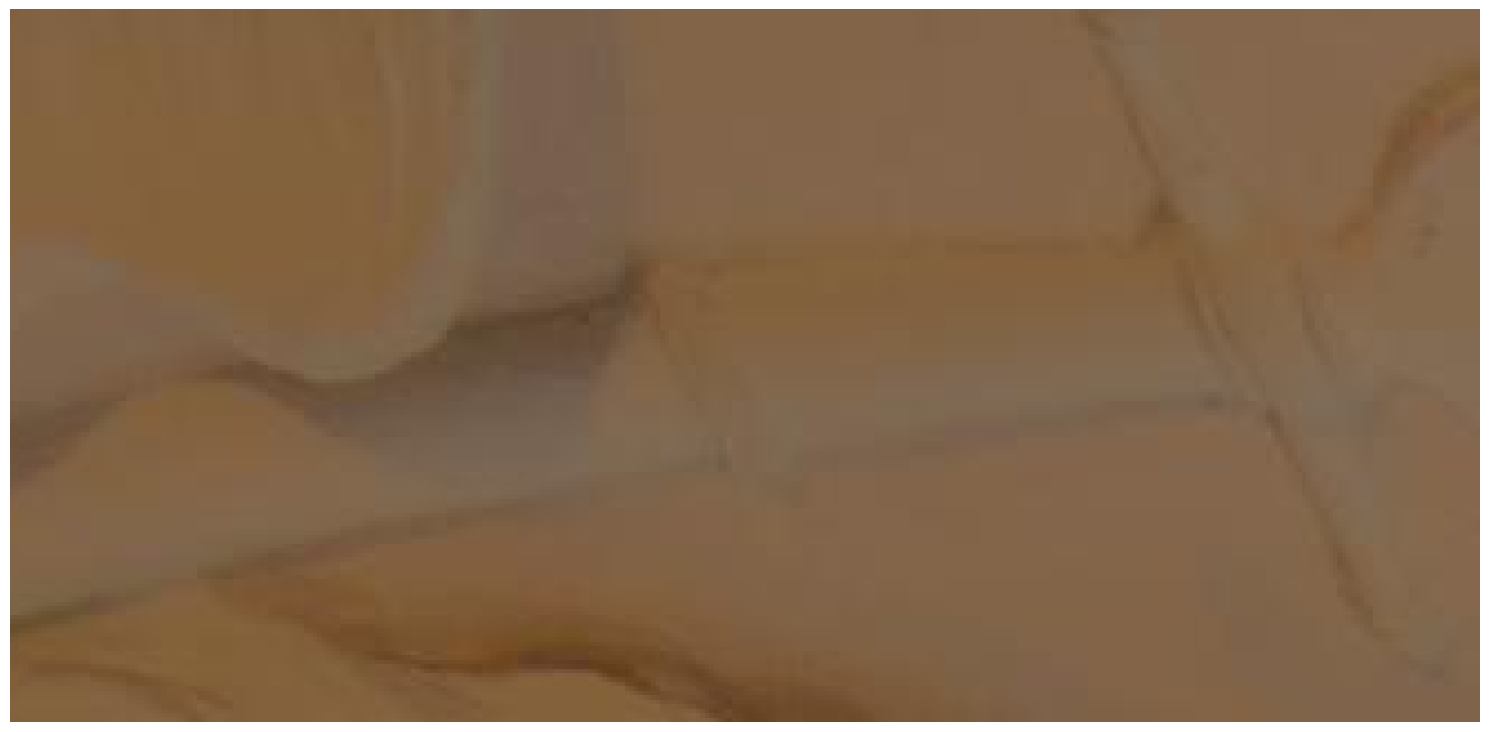}
  {\small (b) A1 crop misses both chairs.}
\end{minipage}\hfill
\begin{minipage}[t]{0.25\linewidth}
  \centering
  \includegraphics[width=\linewidth]{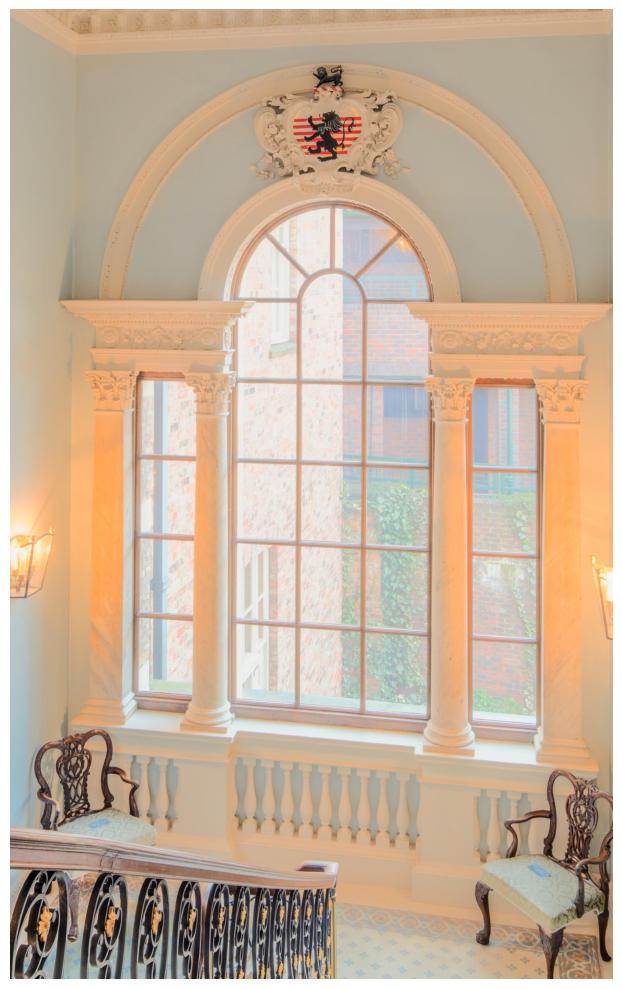}
  {\small (c) B1 retains the complete landing.}
\end{minipage}
\captionof{figure}{Early-evidence preservation for
\texttt{hr\_bench\_8k\_cross\_768\_r2}. A1's full-image analysis already
identifies both chairs, but its saved crops show only ceiling detail and the
run terminates without an answer. The focused B1 evidence image jointly
preserves the two chairs and their common landing.}
\label{fig:case-context-rot-tool-loop}
\end{center}

\begin{promptbox}{Context-Rot Case Study 2: Correct Count Overwritten by Tool Churn}
\begin{lstlisting}[style=promptstyle]
Query: How many chairs are there in the image?
  A. Two  B. One  C. Three  D. Four

A1 single-agent trace (abridged):
  Early full-image analysis: one chair is left of the window and one is
    right of it; total = 2, which maps to A.
  Tool loop: two raw-pixel crops miss the landing and show ceiling detail.
    Later responses expand into duplicated crop code without new evidence;
    the final three API attempts fail.
  Final: empty after eight turns.

B1 trace (abridged):
  Route: inspect only the upper landing near the window.
  Subagent report: final: FOUND | answer: Two | evidence: two ornate
    wooden chairs with light cushions are visible, one on each side.
  Orchestrator review: the count and location map cleanly to option A.
  Final: A. Two

B2 trace (summary): the orchestrator treats the full-image count as
  sufficient and directly returns A. Two in one turn.

Ground truth: A. Two
\end{lstlisting}
\end{promptbox}

\subsection{Target Definition Drifts from Signboard to Logo}

The first case isolates a coordinate-state error; this one shows the semantic
drift it can induce. A1 initially describes the candidate signboard as a
horizontal rectangle. Seven off-target crops then move attention among water,
sky, and different facades. By the final turn, the model answers with the shape
of a circular logo inside a rectangular plaque rather than the shape of the
plaque itself. B1 retains the complete sign boundary and the embedded logo in
one evidence image, keeping the requested object and attribute distinct.

\begin{center}
\captionsetup{type=figure}
\begin{minipage}[t]{0.38\linewidth}
  \centering
  \includegraphics[width=\linewidth]{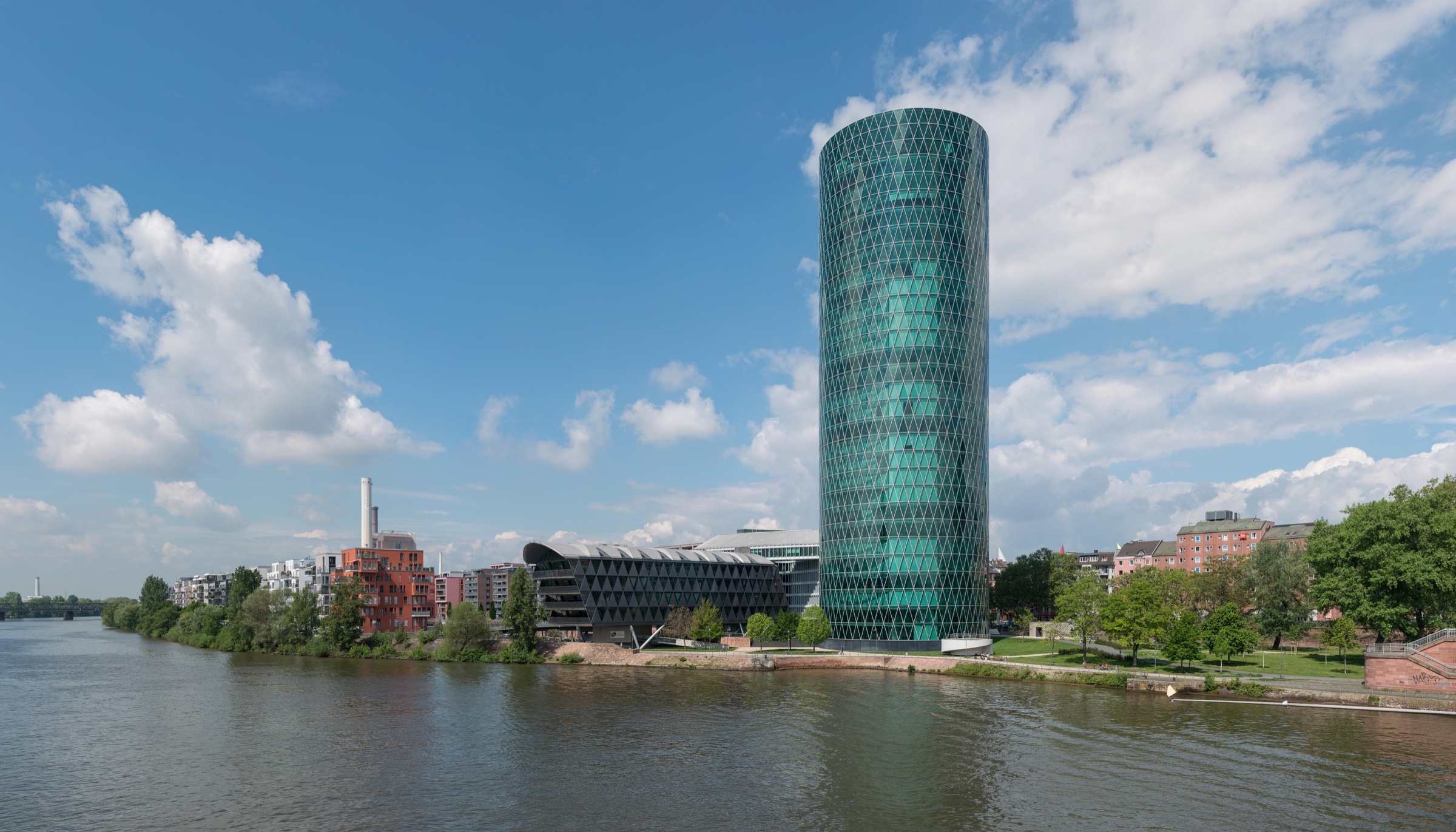}
  {\small (a) Original riverfront scene.}
\end{minipage}\hfill
\begin{minipage}[t]{0.18\linewidth}
  \centering
  \includegraphics[width=\linewidth]{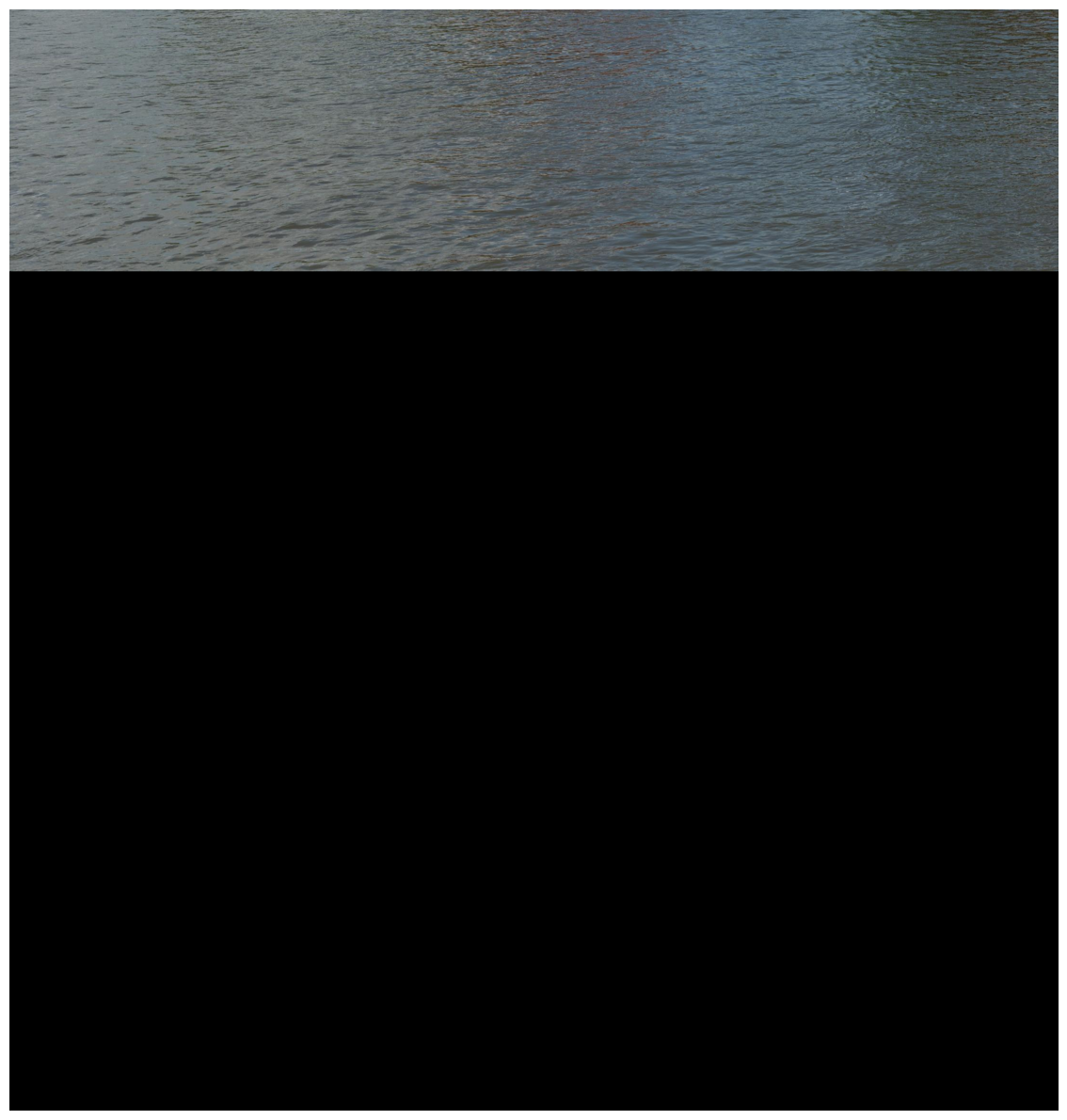}
  {\small (b) A1 off-target crop.}
\end{minipage}\hfill
\begin{minipage}[t]{0.38\linewidth}
  \centering
  \includegraphics[width=\linewidth]{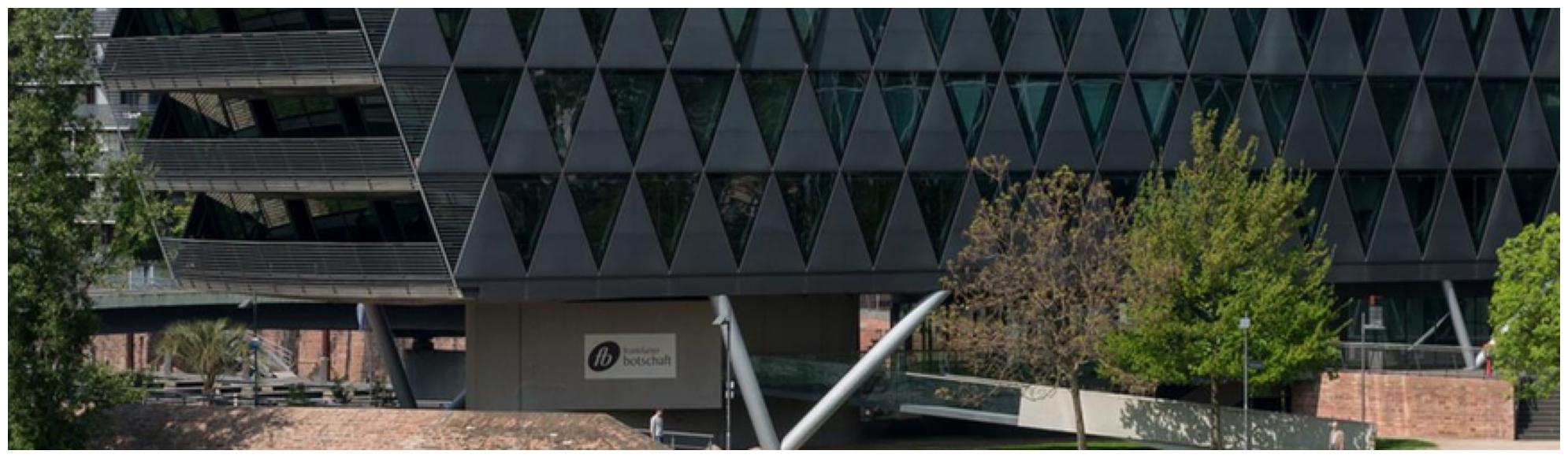}
  {\small (c) B1 retains plaque and logo.}
\end{minipage}
\captionof{figure}{Target-definition recovery for
\texttt{hr\_bench\_8k\_single\_95\_r2}. The B1 crop shows a rectangular
signboard containing a circular logo; A1 ultimately reports the inner logo's
shape instead of the board's outer shape.}
\label{fig:case-context-rot-target-drift}
\end{center}

\begin{promptbox}{Context-Rot Case Study 3: Target and Attribute Drift}
\begin{lstlisting}[style=promptstyle]
Query: What is the shape of the signboard attached to the building?
  A. Oval  B. Circular  C. Triangular  D. Rectangular

A1 single-agent trace (abridged):
  Early observation: the candidate signboard appears to be a horizontal
    rectangle.
  Crop loop: calls 1--7 continue to interpret `image.size` in reversed
    order. The saved views show water, sky, or black/off-target regions.
  Late drift: attention moves from the complete signboard to a circular
    logo within one plaque.
  Final: B. Circular after eight turns.

B1 trace (abridged):
  Route: inspect the sign attached to the dark riverfront building while
    preserving its complete outer boundary.
  Evidence: a rectangular `botschaft` plaque contains a circular logo.
  Orchestrator review: the query asks for the board, not its inner logo.
  Final: D. Rectangular

Ground truth: D. Rectangular
\end{lstlisting}
\end{promptbox}

\subsection{Incomplete Evidence Triggers a Second Verification}

Here, A1 again accumulates off-target crops, but the recovery comparison adds
another failure mode. B1 reaches the sign yet misclassifies its yellow text as
green. B2's first subtask reports only the white background, which cannot map
to any complete answer choice. Rather than forcing an option, the orchestrator
issues a second, narrower color request and obtains the missing yellow/gold
marking. Thus, isolation helps only when incomplete evidence remains
reviewable and can trigger a targeted follow-up.

\begin{center}
\captionsetup{type=figure}
\begin{minipage}[t]{0.29\linewidth}
  \centering
  \includegraphics[width=\linewidth]{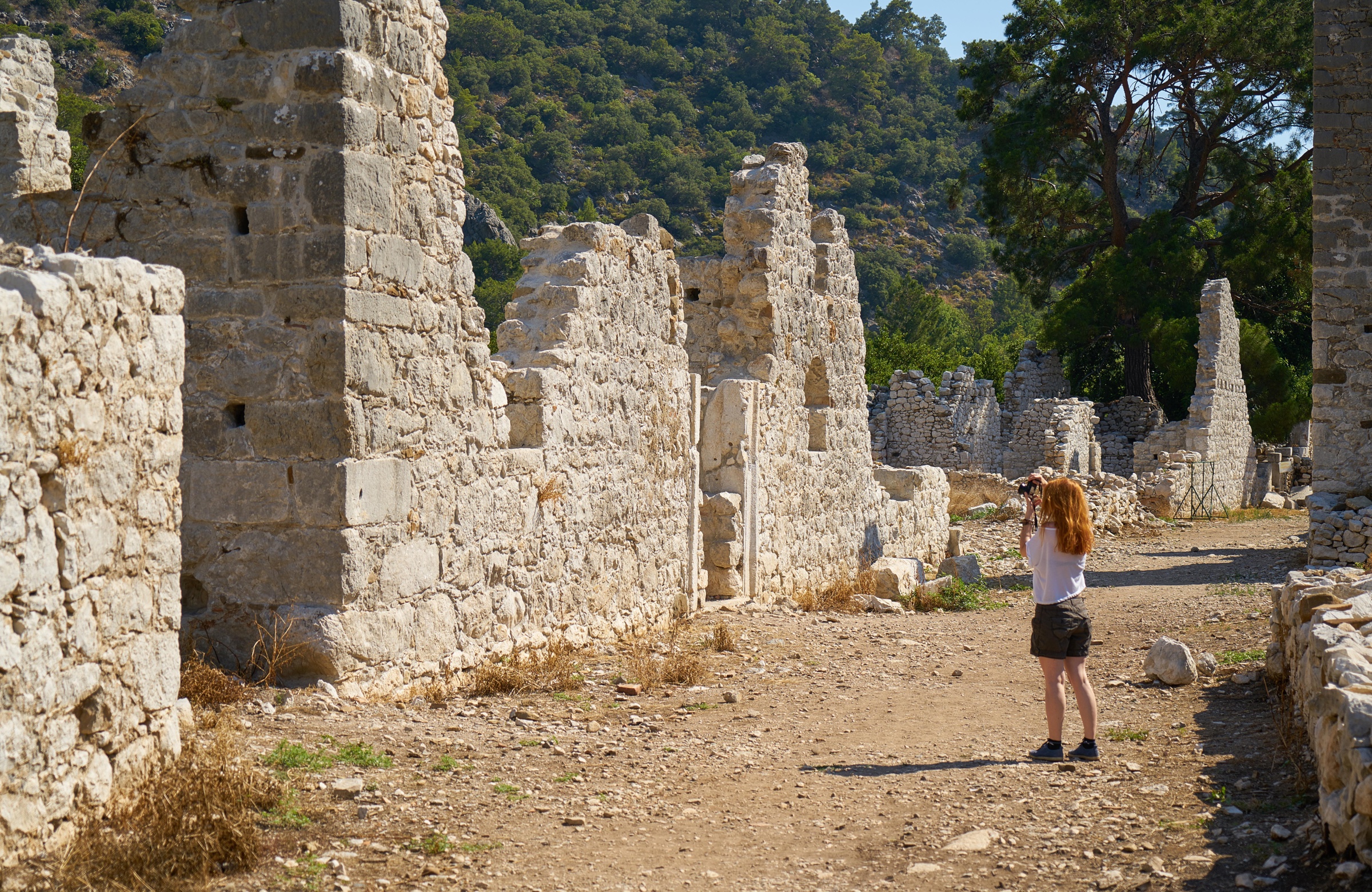}
  {\small (a) Original ruins scene.}
\end{minipage}\hfill
\begin{minipage}[t]{0.15\linewidth}
  \centering
  \includegraphics[width=\linewidth]{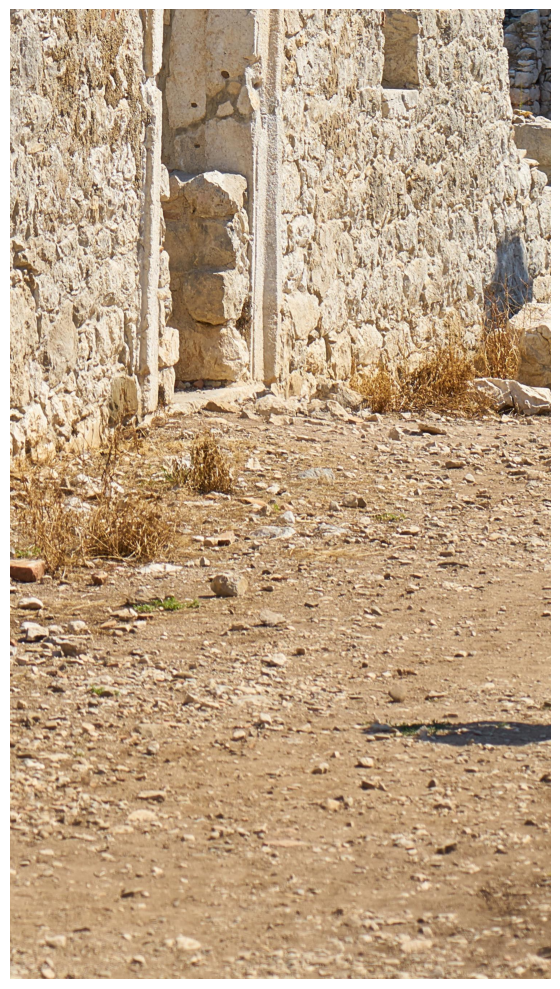}
  {\small (b) A1 misses the sign.}
\end{minipage}\hfill
\begin{minipage}[t]{0.25\linewidth}
  \centering
  \includegraphics[width=\linewidth]{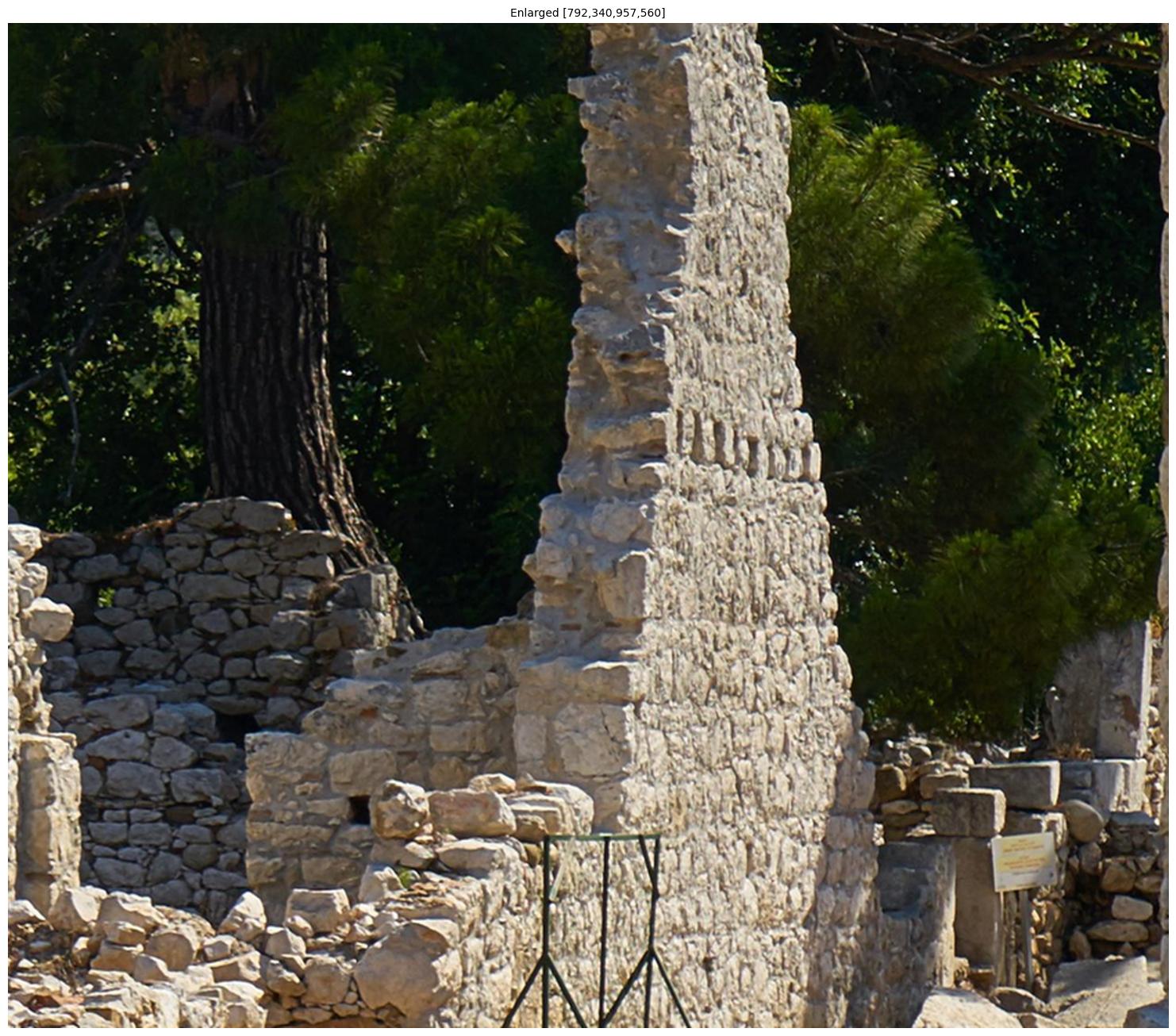}
  {\small (c) B2 first finds a white sign.}
\end{minipage}\hfill
\begin{minipage}[t]{0.25\linewidth}
  \centering
  \includegraphics[width=\linewidth]{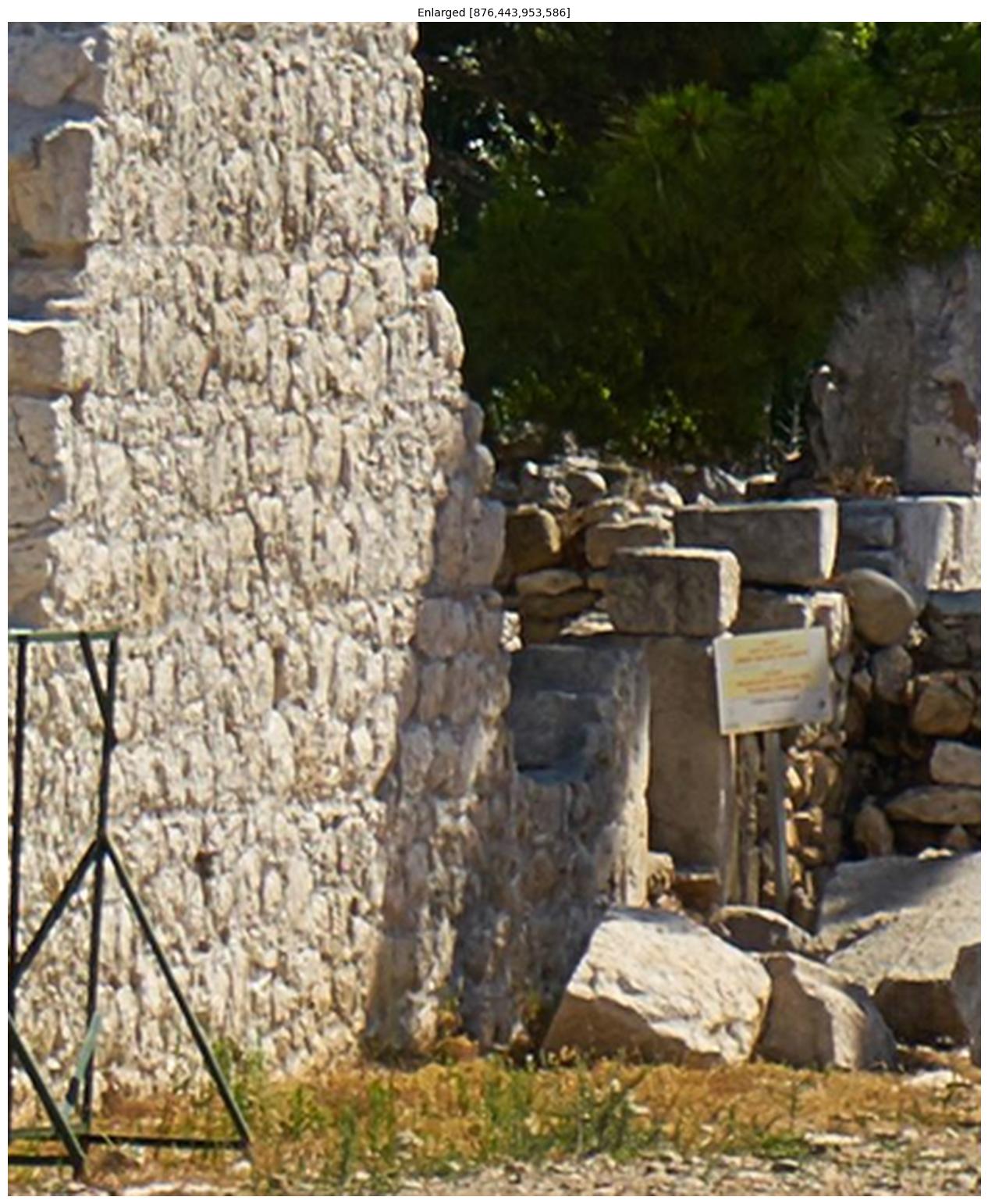}
  {\small (d) Follow-up retains yellow text.}
\end{minipage}
\captionof{figure}{Adaptive verification for
\texttt{hr\_bench\_8k\_single\_59\_r2}. The first B2 report identifies only
the white background, while the second, tighter inspection supplies the
yellow/gold marking needed to select the complete answer.}
\label{fig:case-context-rot-adaptive-verification}
\end{center}

\begin{promptbox}{Context-Rot Case Study 4: Reject Incomplete Color Evidence}
\begin{lstlisting}[style=promptstyle]
Query: What is the color of the sign?
  A. Green and white  B. Yellow and green
  C. White and red    D. Yellow and white

A1 single-agent trace (abridged):
  Seven crops repeatedly miss the right-background sign and retain stone
    walls or ground instead.
  Final: A. Green and white after eight turns.

B1 trace (summary): one focused subtask reaches the sign but interprets
  the yellow lettering as green; final B. Yellow and green (incorrect).

B2 trace (abridged):
  Subtask 1: FOUND | answer: White | evidence: a small white sign near
    the stone wall.
  Review: `White` alone does not match any complete answer option.
  Subtask 2: inspect that same sign and report all visible colors.
  Report: FOUND | answer: White and yellow | evidence: white background
    with yellow/gold text or markings.
  Final: D. Yellow and white

Ground truth: D. Yellow and white
\end{lstlisting}
\end{promptbox}

\subsection{Markup Repetition Prevents Tool Execution}

Not every trace contains successful crops. In this example, each of A1's first
three responses begins with a plausible localization plan but expands into an
unclosed tool call with thousands of repeated closing-code tags. No code
execution or tool image is registered, and the remaining five turns contain
only generic API-failure messages. This is an observable serialization failure;
the logs do not expose a more specific service-side cause. B2 keeps the crop
request short, executes it once, and reads the word from the sail.

\begin{center}
\captionsetup{type=figure}
\begin{minipage}[t]{0.60\linewidth}
  \centering
  \includegraphics[width=\linewidth]{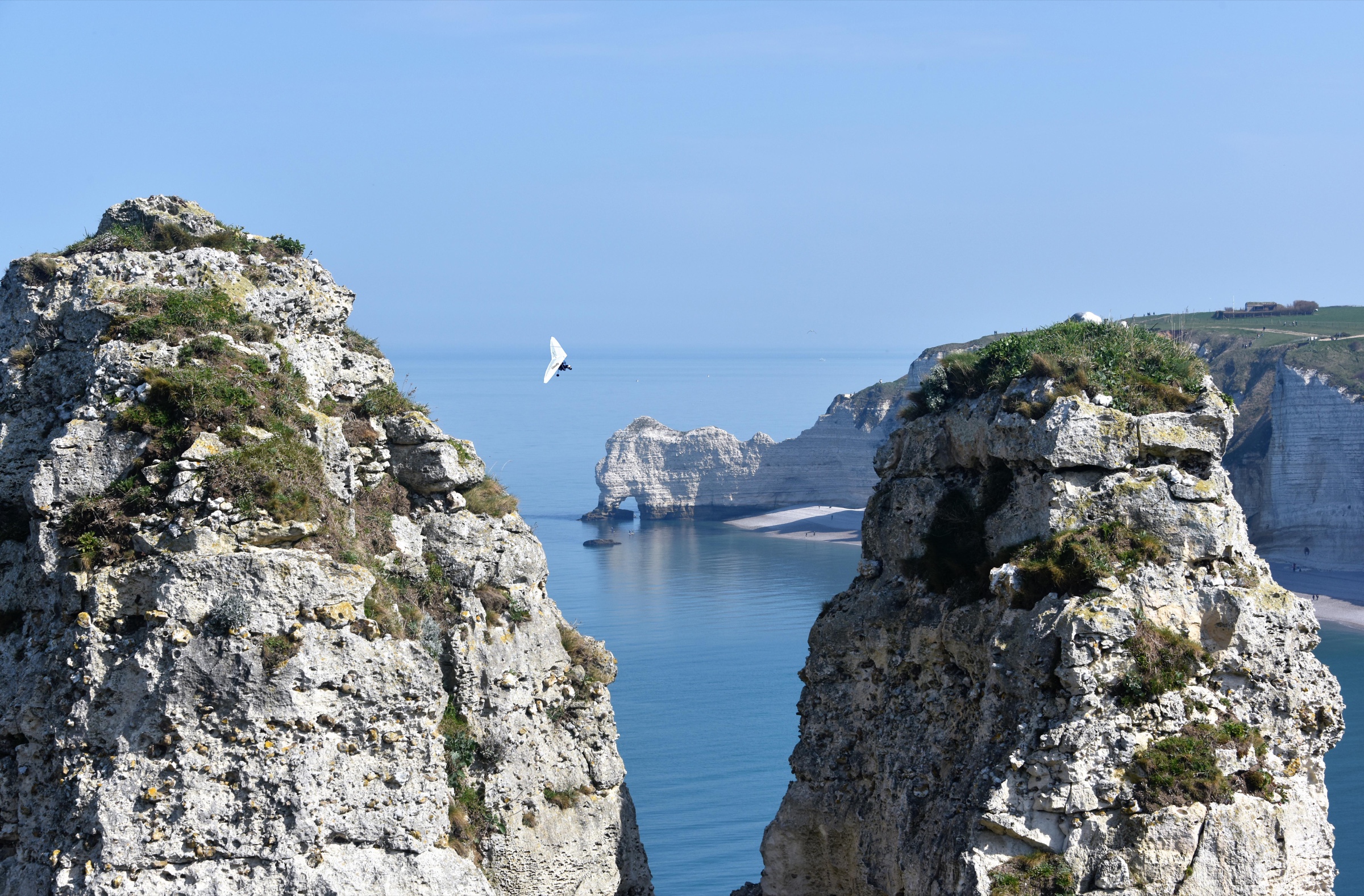}
  {\small (a) Original coastal scene with a distant hang glider.}
\end{minipage}\hfill
\begin{minipage}[t]{0.34\linewidth}
  \centering
  \includegraphics[width=\linewidth]{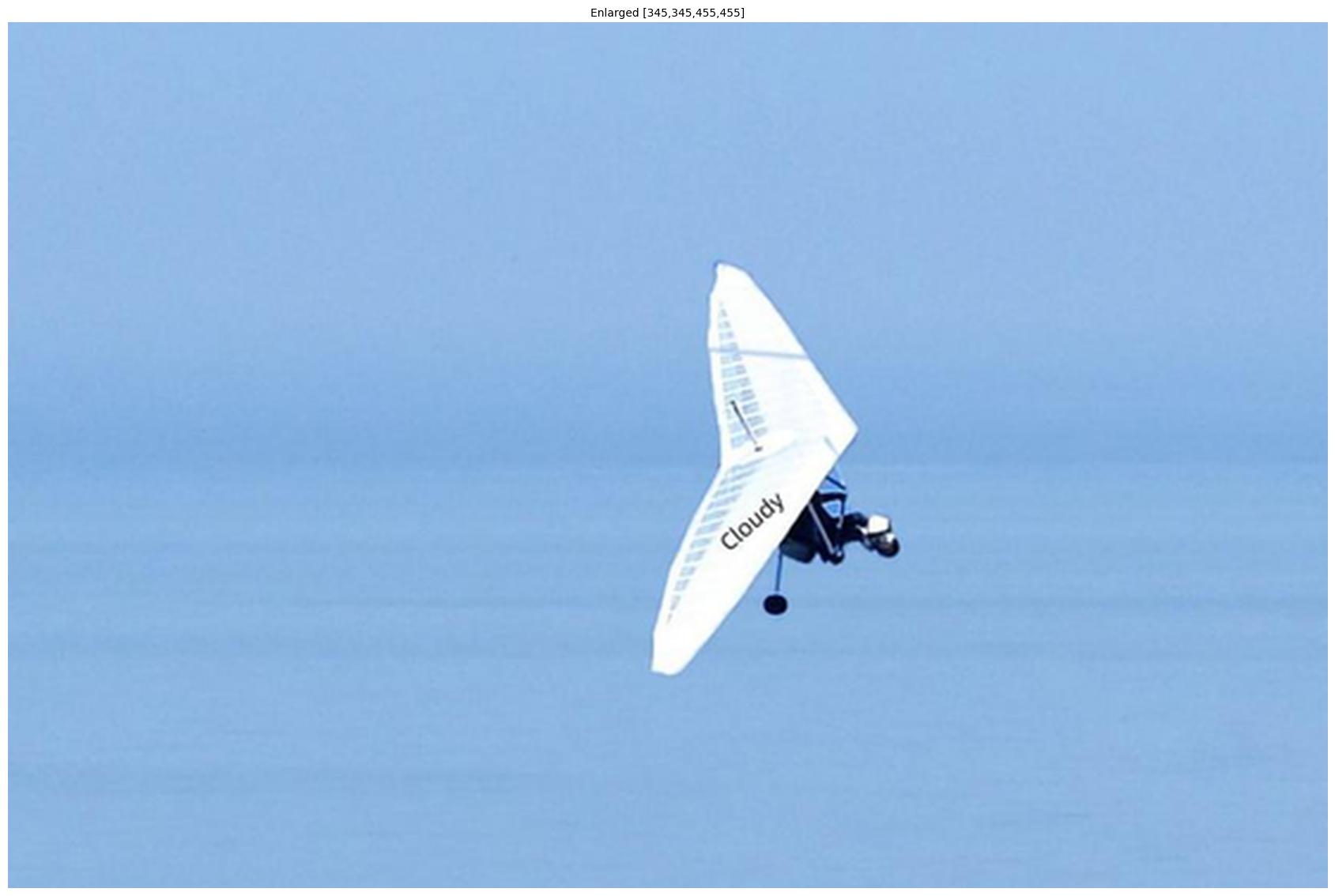}
  {\small (b) B2 crop makes the sail text readable.}
\end{minipage}
\captionof{figure}{Successful bounded inspection for
\texttt{hr\_bench\_8k\_single\_505\_r1}. A1 records no executed tool image;
the B2 evidence crop directly exposes the word \emph{Cloudy}.}
\label{fig:case-context-rot-markup-loop}
\end{center}

\begin{promptbox}{Context-Rot Case Study 5: Tool-Call Serialization Degeneration}
\begin{lstlisting}[style=promptstyle]
Query: What word is written on the hang glider?
  A. Sunny  B. Cloudy  C. Windy  D. Stormy

A1 single-agent trace (abridged):
  Turns 1--3: each response proposes a center-image crop but grows to
    about 28.5k characters. Its tool call remains unclosed and repeats
    the `</code>` tag more than 3,800 times.
  Registered executions: 0; registered tool images: 0.
  Turns 4--8: generic `All API attempts failed` responses.
  Final: empty.

B2 trace (abridged):
  Route: one region_crop_read task centered on the distant white sail.
  Subagent report: final: FOUND | answer: Cloudy | evidence: `Cloudy`
    is readable on the enlarged sail.
  Orchestrator review: the text maps directly to option B.
  Final: B. Cloudy

Ground truth: B. Cloudy
\end{lstlisting}
\end{promptbox}

\subsection{A Shared Indexing Error Survives Context Isolation}

The final example is deliberately a non-recovery. A1 receives seven generic
API failures before producing one long, unsupported manual count and a wrong
guess. Context isolation removes that history in B1 and B2, but it does not
solve the dense chart's bar-to-item correspondence. B1 obtains mutually
inconsistent value pairs from three subtasks; B2 obtains agreement on a
misindexed pair. Both orchestrators still choose wrong options. The case marks
a boundary of the intervention: compact context cannot repair a shared
localization or indexing bias by itself.

\begin{center}
\captionsetup{type=figure}
\begin{minipage}[t]{0.32\linewidth}
  \centering
  \includegraphics[width=\linewidth]{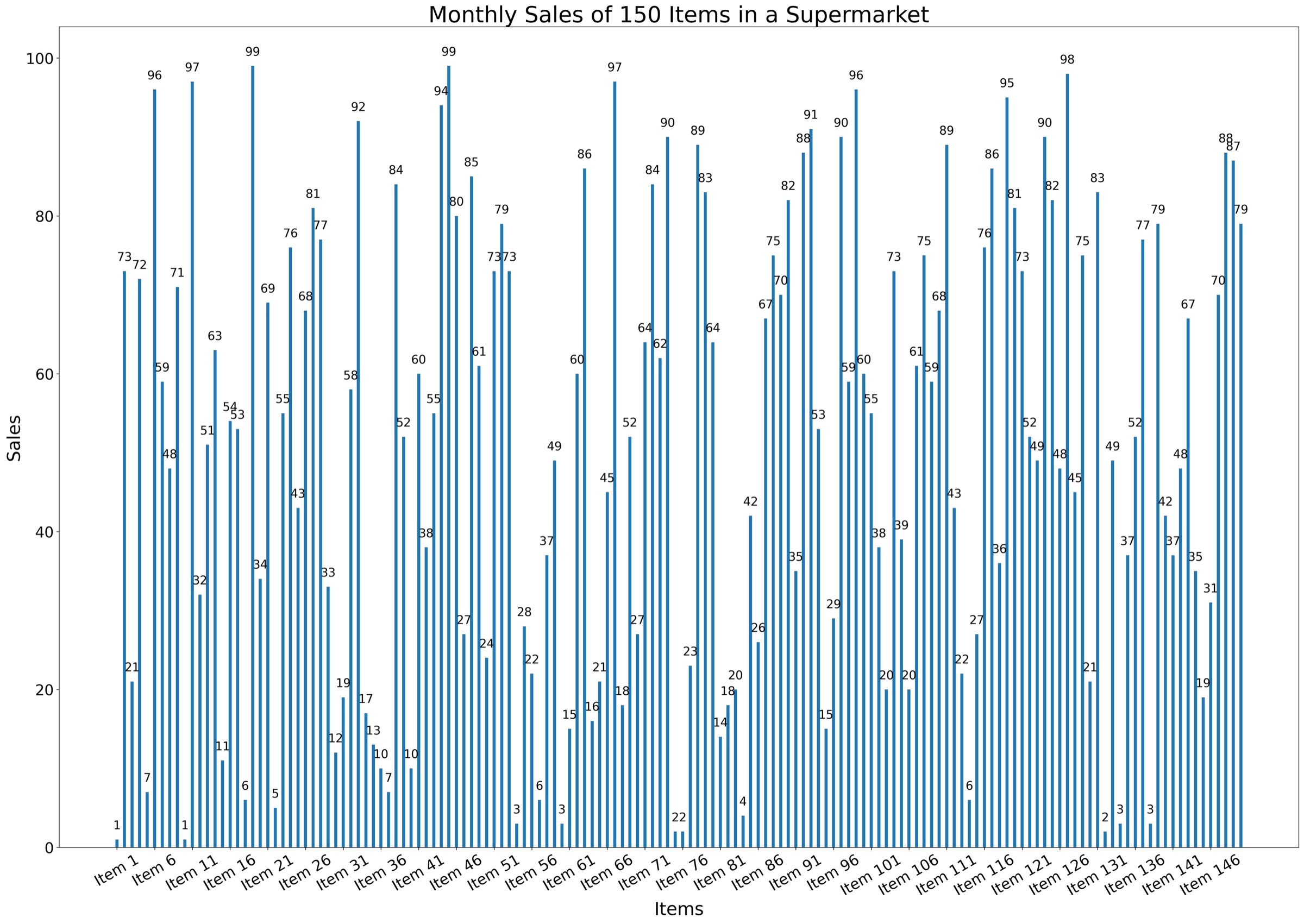}
  {\small (a) Original 150-item chart.}
\end{minipage}\hfill
\begin{minipage}[t]{0.30\linewidth}
  \centering
  \includegraphics[width=\linewidth]{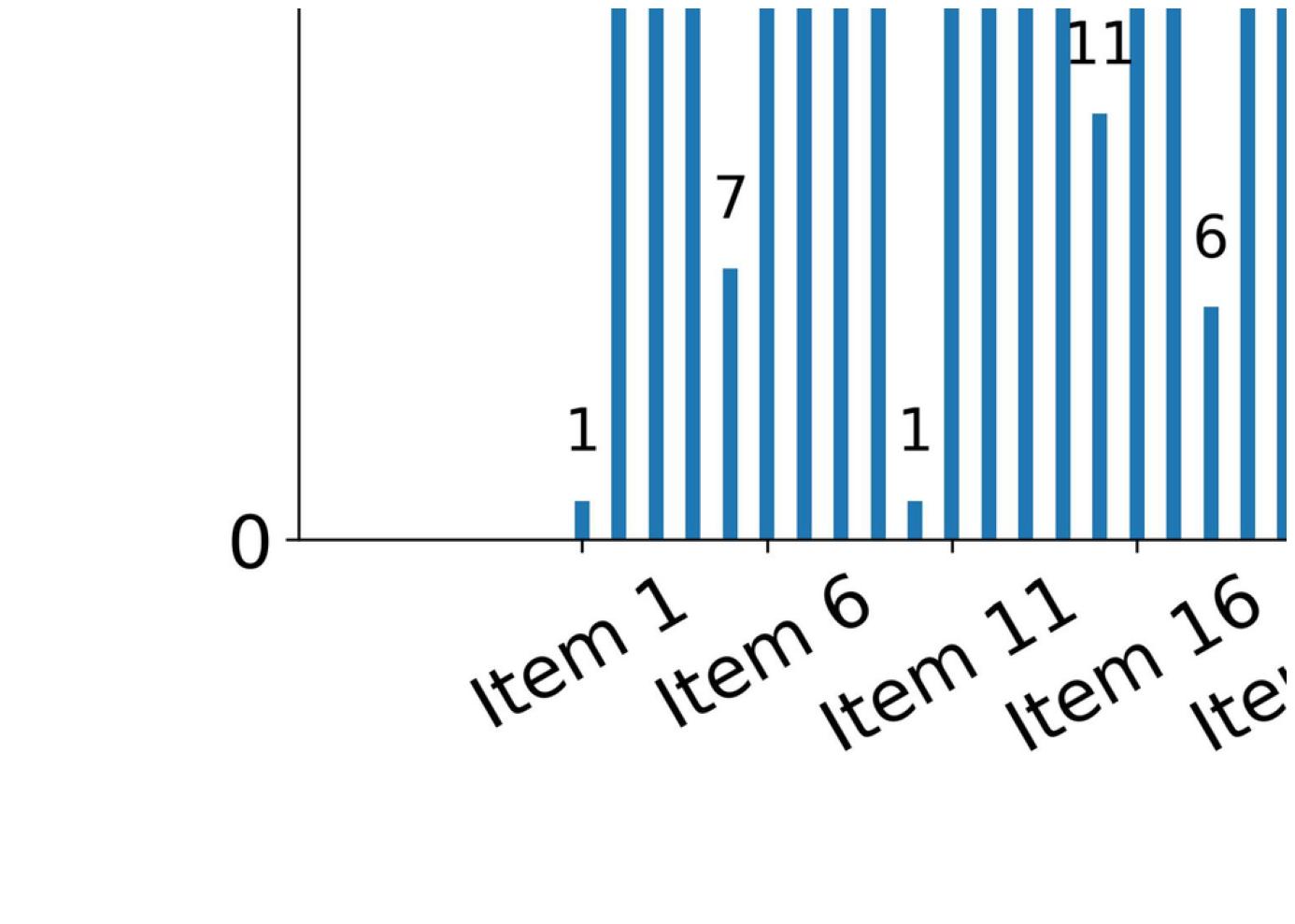}
  {\small (b) One B1 candidate crop.}
\end{minipage}\hfill
\begin{minipage}[t]{0.32\linewidth}
  \centering
  \includegraphics[width=\linewidth]{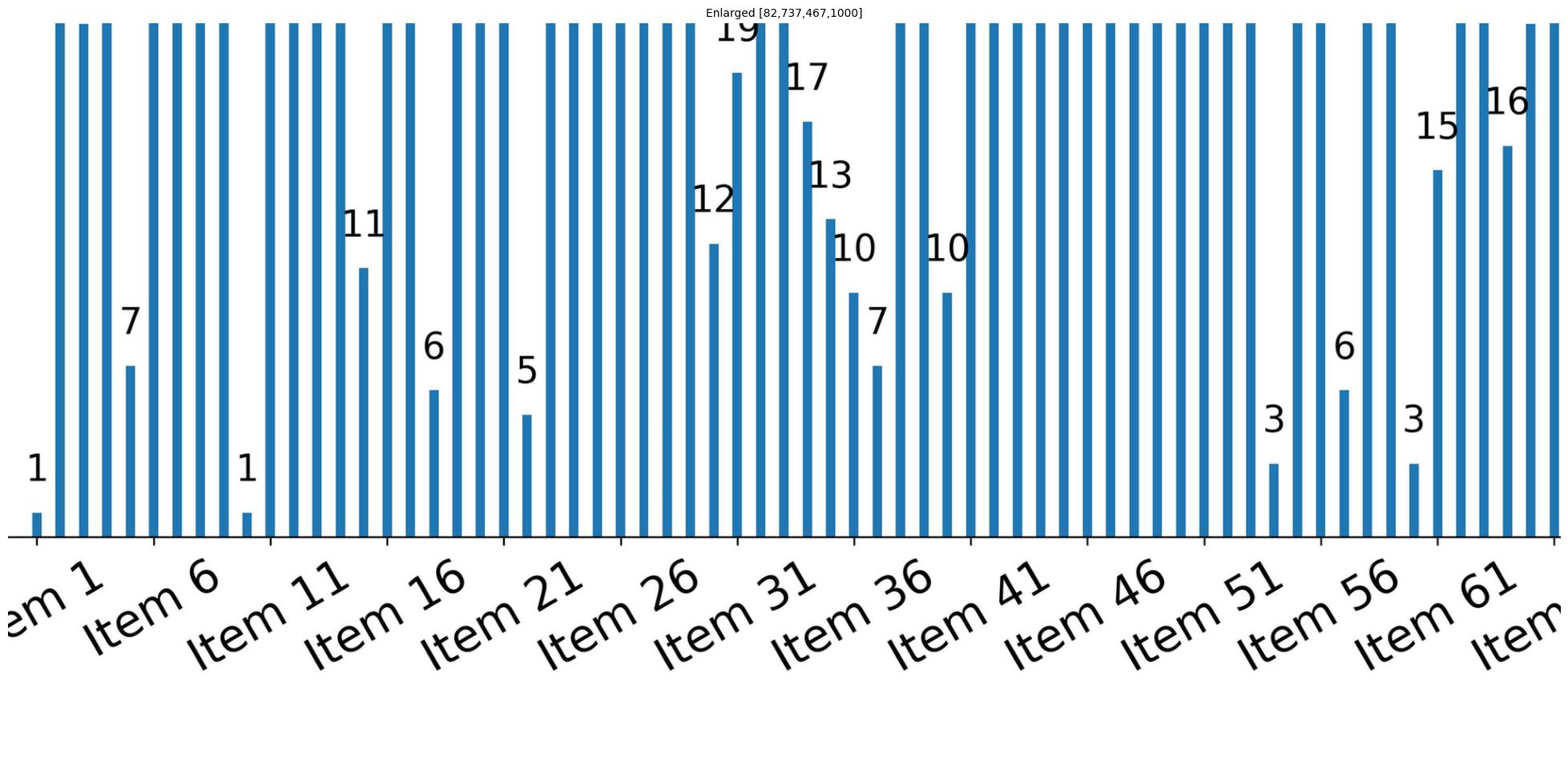}
  {\small (c) One B2 candidate crop.}
\end{minipage}
\captionof{figure}{Non-recovery for
\texttt{hr\_bench\_8k\_cross\_697\_r3}. The crops enlarge portions of the
chart, but neither variant reliably binds the tenth and fifteenth bars to their
printed values. Agreement after isolation is therefore not sufficient
evidence of a correct answer.}
\label{fig:case-context-rot-nonrecovery}
\end{center}

\begin{promptbox}{Context-Rot Case Study 6: Conflicting and False-Consensus Evidence}
\begin{lstlisting}[style=promptstyle]
Query: What is the average sales of Item 10 and Item 15?
  A. 12  B. 6  C. 15  D. 9
A1 (abridged): Turns 1--7 return API failures with no tool output;
  Turn 8 performs an unsupported recount and guesses C.
B1: three isolated subtasks return incompatible pairs---(55,53),
  (53,33), and (1,53)---and the orchestrator selects C.
B2: two subtasks agree on the incorrect pair (10,15), average it
  to 12.5, and the orchestrator selects the nearest option A.
Ground truth: B. 6
\end{lstlisting}
\end{promptbox}

\end{document}